\documentclass{article} 
\usepackage{iclr2027_conference,times}

\usepackage{amsmath,amsfonts,bm}

\def\eqref#1{equation~\ref{#1}}

\def\1{\bm{1}}

\DeclareMathAlphabet{\mathsfit}{\encodingdefault}{\sfdefault}{m}{sl}
\SetMathAlphabet{\mathsfit}{bold}{\encodingdefault}{\sfdefault}{bx}{n}

\makeatletter\renewcommand{\eqref}[1]{\textup{\tagform@{\ref{#1}}}}\makeatother

\usepackage{hyperref}
\usepackage{url}
\usepackage{nicematrix}
\usepackage{subcaption}   
\usepackage{wrapfig}      
\usepackage{xcolor}       
\usepackage{tabularx, multirow, multicol, graphicx, makecell, enumitem, color, soul, colortbl, booktabs, amssymb}
\usepackage{floatrow}
\usepackage{amsthm}
\theoremstyle{plain}

\newtheorem{proposition}{Proposition}
\newtheorem{lemma}{Lemma}
\newtheorem{corollary}{Corollary}
\theoremstyle{definition}
\newtheorem{assumption}{Assumption}

\theoremstyle{remark}
\newtheorem{remark}{Remark}

\usepackage[capitalise,noabbrev]{cleveref}
\usepackage{afterpage}
\usepackage{needspace}   
\crefname{assumption}{Assumption}{Assumptions}
\crefname{proposition}{Proposition}{Propositions}
\crefname{lemma}{Lemma}{Lemmas}
\crefname{corollary}{Corollary}{Corollaries}
\crefname{remark}{Remark}{Remarks}
\crefname{definition}{Definition}{Definitions}

\definecolor{slBlue}{HTML}{0071BC}
\definecolor{slInk}{HTML}{16191D}
\definecolor{slGray}{HTML}{6E7781}
\definecolor{slSlate}{HTML}{3F464E}   
\definecolor{slRule}{HTML}{D9E1EA}
\definecolor{slTint}{HTML}{F4F8FC}
\definecolor{slLogoBlue}{HTML}{669ED3}
\definecolor{slLogoGreen}{HTML}{67A651}
\definecolor{slLogoRed}{HTML}{D85E5D}
\definecolor{slLogoOrange}{HTML}{F3AA68}
\colorlet{slGreen}{slLogoGreen}
\colorlet{slRed}{slLogoRed}
\colorlet{slOrange}{slLogoOrange}
\colorlet{slYellow}{slLogoOrange}   
\color{slInk}

\usepackage{booktabs}        
\usepackage{array}           
\usepackage{tabularx}        
\usepackage{nicematrix}      
\usepackage[table]{xcolor}   
\usepackage{tikz}            

\definecolor{citecolor}{RGB}{70,126,230}
\definecolor{citeborder}{rgb}{0.098,0.090,0.651}
\hypersetup{
  colorlinks=true,
  citecolor=citecolor,
  linkcolor=citecolor,
  urlcolor=citecolor,
}

\usepackage{xspace}
\usepackage{placeins}
\newcommand{\LM}{last-mile\xspace}          
\newcommand{\Lm}{Last-mile\xspace}          
\newcommand{\OCT}{OCT\xspace}\newcommand{\CDG}{CDG\xspace}
\newcommand{\cint}{C_{\mathrm{int}}}        
\newcommand{\cratio}{\Gamma}                
\newcommand{\sratio}{\rho}                  
\providecommand{\fsig}{\operatorname{sig}}\providecommand{\fnull}{\varnothing}
\providecommand{\xsc}{x^{\mathrm{sc}}}\providecommand{\xtc}{x^{\mathrm{tc}}}
\providecommand{\gsc}{g^{\mathrm{sc}}}\providecommand{\gtc}{g^{\mathrm{tc}}}
\providecommand{\fubar}{\bar u}\providecommand{\fop}[1]{\|#1\|_{\mathrm{op}}}\providecommand{\fcos}{\cos\angle}

\newcommand{\ok}{$\checkmark$}
\newif\ifFACEfinal
\FACEfinaltrue   

\makeatletter
\newcommand{\FACE@draftdash}{\ifmmode\text{\textcolor{slGray}{--}}\else\textcolor{slGray}{--}\fi}
\newcommand{\res}[1]{\ifcsname res@#1\endcsname\csname res@#1\endcsname\else
  \ifFACEfinal\PackageError{FACE}{Missing result key #1}{Check the corresponding file and result key in tables/}\else
  \FACE@draftdash\fi\fi}
\makeatother
\expandafter\def\csname res@main.cosmos.def.tube.k\endcsname{15}
\expandafter\def\csname res@main.cosmos.def.tube.n\endcsname{30}
\expandafter\def\csname res@main.cosmos.def.tube.avg\endcsname{50.0}
\expandafter\def\csname res@main.cosmos.def.peg.k\endcsname{17}
\expandafter\def\csname res@main.cosmos.def.peg.n\endcsname{30}
\expandafter\def\csname res@main.cosmos.def.peg.avg\endcsname{56.7}
\expandafter\def\csname res@main.cosmos.def.card.k\endcsname{9}
\expandafter\def\csname res@main.cosmos.def.card.n\endcsname{30}
\expandafter\def\csname res@main.cosmos.def.card.avg\endcsname{30.0}
\expandafter\def\csname res@main.cosmos.def.cuph.k\endcsname{12}
\expandafter\def\csname res@main.cosmos.def.cuph.n\endcsname{30}
\expandafter\def\csname res@main.cosmos.def.cuph.avg\endcsname{40.0}
\expandafter\def\csname res@main.cosmos.def.blks.k\endcsname{21}
\expandafter\def\csname res@main.cosmos.def.blks.n\endcsname{30}
\expandafter\def\csname res@main.cosmos.def.blks.avg\endcsname{70.0}
\expandafter\def\csname res@main.cosmos.def.cups.k\endcsname{21}
\expandafter\def\csname res@main.cosmos.def.cups.n\endcsname{30}
\expandafter\def\csname res@main.cosmos.def.cups.avg\endcsname{70.0}
\expandafter\def\csname res@main.cosmos.def.all.k\endcsname{95}
\expandafter\def\csname res@main.cosmos.def.all.n\endcsname{180}
\expandafter\def\csname res@main.cosmos.def.all.avg\endcsname{52.8}
\expandafter\def\csname res@main.cosmos.def.all.w_lo\endcsname{45.5}
\expandafter\def\csname res@main.cosmos.def.all.w_hi\endcsname{59.9}
\expandafter\def\csname res@main.cosmos.def.pose.k\endcsname{32}
\expandafter\def\csname res@main.cosmos.def.pose.n\endcsname{60}
\expandafter\def\csname res@main.cosmos.def.pose.avg\endcsname{53.3}
\expandafter\def\csname res@main.cosmos.def.orient.k\endcsname{21}
\expandafter\def\csname res@main.cosmos.def.orient.n\endcsname{60}
\expandafter\def\csname res@main.cosmos.def.orient.avg\endcsname{35.0}
\expandafter\def\csname res@main.cosmos.def.stab.k\endcsname{42}
\expandafter\def\csname res@main.cosmos.def.stab.n\endcsname{60}
\expandafter\def\csname res@main.cosmos.def.stab.avg\endcsname{70.0}
\expandafter\def\csname res@main.pi05.def.tube.k\endcsname{18}
\expandafter\def\csname res@main.pi05.def.tube.n\endcsname{30}
\expandafter\def\csname res@main.pi05.def.tube.avg\endcsname{60.0}
\expandafter\def\csname res@main.pi05.def.peg.k\endcsname{20}
\expandafter\def\csname res@main.pi05.def.peg.n\endcsname{30}
\expandafter\def\csname res@main.pi05.def.peg.avg\endcsname{66.7}
\expandafter\def\csname res@main.pi05.def.card.k\endcsname{11}
\expandafter\def\csname res@main.pi05.def.card.n\endcsname{30}
\expandafter\def\csname res@main.pi05.def.card.avg\endcsname{36.7}
\expandafter\def\csname res@main.pi05.def.cuph.k\endcsname{15}
\expandafter\def\csname res@main.pi05.def.cuph.n\endcsname{30}
\expandafter\def\csname res@main.pi05.def.cuph.avg\endcsname{50.0}
\expandafter\def\csname res@main.pi05.def.blks.k\endcsname{21}
\expandafter\def\csname res@main.pi05.def.blks.n\endcsname{30}
\expandafter\def\csname res@main.pi05.def.blks.avg\endcsname{70.0}
\expandafter\def\csname res@main.pi05.def.cups.k\endcsname{23}
\expandafter\def\csname res@main.pi05.def.cups.n\endcsname{30}
\expandafter\def\csname res@main.pi05.def.cups.avg\endcsname{76.7}
\expandafter\def\csname res@main.pi05.def.all.k\endcsname{108}
\expandafter\def\csname res@main.pi05.def.all.n\endcsname{180}
\expandafter\def\csname res@main.pi05.def.all.avg\endcsname{60.0}
\expandafter\def\csname res@main.pi05.def.all.w_lo\endcsname{52.7}
\expandafter\def\csname res@main.pi05.def.all.w_hi\endcsname{66.9}
\expandafter\def\csname res@main.pi05.def.pose.k\endcsname{38}
\expandafter\def\csname res@main.pi05.def.pose.n\endcsname{60}
\expandafter\def\csname res@main.pi05.def.pose.avg\endcsname{63.3}
\expandafter\def\csname res@main.pi05.def.orient.k\endcsname{26}
\expandafter\def\csname res@main.pi05.def.orient.n\endcsname{60}
\expandafter\def\csname res@main.pi05.def.orient.avg\endcsname{43.3}
\expandafter\def\csname res@main.pi05.def.stab.k\endcsname{44}
\expandafter\def\csname res@main.pi05.def.stab.n\endcsname{60}
\expandafter\def\csname res@main.pi05.def.stab.avg\endcsname{73.3}
\expandafter\def\csname res@main.cosmix.def.tube.k\endcsname{11}
\expandafter\def\csname res@main.cosmix.def.tube.n\endcsname{30}
\expandafter\def\csname res@main.cosmix.def.tube.avg\endcsname{36.7}
\expandafter\def\csname res@main.cosmix.def.peg.k\endcsname{14}
\expandafter\def\csname res@main.cosmix.def.peg.n\endcsname{30}
\expandafter\def\csname res@main.cosmix.def.peg.avg\endcsname{46.7}
\expandafter\def\csname res@main.cosmix.def.card.k\endcsname{7}
\expandafter\def\csname res@main.cosmix.def.card.n\endcsname{30}
\expandafter\def\csname res@main.cosmix.def.card.avg\endcsname{23.3}
\expandafter\def\csname res@main.cosmix.def.cuph.k\endcsname{8}
\expandafter\def\csname res@main.cosmix.def.cuph.n\endcsname{30}
\expandafter\def\csname res@main.cosmix.def.cuph.avg\endcsname{26.7}
\expandafter\def\csname res@main.cosmix.def.blks.k\endcsname{17}
\expandafter\def\csname res@main.cosmix.def.blks.n\endcsname{30}
\expandafter\def\csname res@main.cosmix.def.blks.avg\endcsname{56.7}
\expandafter\def\csname res@main.cosmix.def.cups.k\endcsname{19}
\expandafter\def\csname res@main.cosmix.def.cups.n\endcsname{30}
\expandafter\def\csname res@main.cosmix.def.cups.avg\endcsname{63.3}
\expandafter\def\csname res@main.cosmix.def.all.k\endcsname{76}
\expandafter\def\csname res@main.cosmix.def.all.n\endcsname{180}
\expandafter\def\csname res@main.cosmix.def.all.avg\endcsname{42.2}
\expandafter\def\csname res@main.cosmix.def.all.w_lo\endcsname{35.2}
\expandafter\def\csname res@main.cosmix.def.all.w_hi\endcsname{49.5}
\expandafter\def\csname res@main.cosmix.def.pose.k\endcsname{25}
\expandafter\def\csname res@main.cosmix.def.pose.n\endcsname{60}
\expandafter\def\csname res@main.cosmix.def.pose.avg\endcsname{41.7}
\expandafter\def\csname res@main.cosmix.def.orient.k\endcsname{15}
\expandafter\def\csname res@main.cosmix.def.orient.n\endcsname{60}
\expandafter\def\csname res@main.cosmix.def.orient.avg\endcsname{25.0}
\expandafter\def\csname res@main.cosmix.def.stab.k\endcsname{36}
\expandafter\def\csname res@main.cosmix.def.stab.n\endcsname{60}
\expandafter\def\csname res@main.cosmix.def.stab.avg\endcsname{60.0}
\expandafter\def\csname res@main.pimix.def.tube.k\endcsname{14}
\expandafter\def\csname res@main.pimix.def.tube.n\endcsname{30}
\expandafter\def\csname res@main.pimix.def.tube.avg\endcsname{46.7}
\expandafter\def\csname res@main.pimix.def.peg.k\endcsname{17}
\expandafter\def\csname res@main.pimix.def.peg.n\endcsname{30}
\expandafter\def\csname res@main.pimix.def.peg.avg\endcsname{56.7}
\expandafter\def\csname res@main.pimix.def.card.k\endcsname{8}
\expandafter\def\csname res@main.pimix.def.card.n\endcsname{30}
\expandafter\def\csname res@main.pimix.def.card.avg\endcsname{26.7}
\expandafter\def\csname res@main.pimix.def.cuph.k\endcsname{12}
\expandafter\def\csname res@main.pimix.def.cuph.n\endcsname{30}
\expandafter\def\csname res@main.pimix.def.cuph.avg\endcsname{40.0}
\expandafter\def\csname res@main.pimix.def.blks.k\endcsname{20}
\expandafter\def\csname res@main.pimix.def.blks.n\endcsname{30}
\expandafter\def\csname res@main.pimix.def.blks.avg\endcsname{66.7}
\expandafter\def\csname res@main.pimix.def.cups.k\endcsname{20}
\expandafter\def\csname res@main.pimix.def.cups.n\endcsname{30}
\expandafter\def\csname res@main.pimix.def.cups.avg\endcsname{66.7}
\expandafter\def\csname res@main.pimix.def.all.k\endcsname{91}
\expandafter\def\csname res@main.pimix.def.all.n\endcsname{180}
\expandafter\def\csname res@main.pimix.def.all.avg\endcsname{50.6}
\expandafter\def\csname res@main.pimix.def.all.w_lo\endcsname{43.3}
\expandafter\def\csname res@main.pimix.def.all.w_hi\endcsname{57.8}
\expandafter\def\csname res@main.pimix.def.pose.k\endcsname{31}
\expandafter\def\csname res@main.pimix.def.pose.n\endcsname{60}
\expandafter\def\csname res@main.pimix.def.pose.avg\endcsname{51.7}
\expandafter\def\csname res@main.pimix.def.orient.k\endcsname{20}
\expandafter\def\csname res@main.pimix.def.orient.n\endcsname{60}
\expandafter\def\csname res@main.pimix.def.orient.avg\endcsname{33.3}
\expandafter\def\csname res@main.pimix.def.stab.k\endcsname{40}
\expandafter\def\csname res@main.pimix.def.stab.n\endcsname{60}
\expandafter\def\csname res@main.pimix.def.stab.avg\endcsname{66.7}
\expandafter\def\csname res@main.bon.def.tube.k\endcsname{18}
\expandafter\def\csname res@main.bon.def.tube.n\endcsname{30}
\expandafter\def\csname res@main.bon.def.tube.avg\endcsname{60.0}
\expandafter\def\csname res@main.bon.def.peg.k\endcsname{17}
\expandafter\def\csname res@main.bon.def.peg.n\endcsname{30}
\expandafter\def\csname res@main.bon.def.peg.avg\endcsname{56.7}
\expandafter\def\csname res@main.bon.def.card.k\endcsname{11}
\expandafter\def\csname res@main.bon.def.card.n\endcsname{30}
\expandafter\def\csname res@main.bon.def.card.avg\endcsname{36.7}
\expandafter\def\csname res@main.bon.def.cuph.k\endcsname{14}
\expandafter\def\csname res@main.bon.def.cuph.n\endcsname{30}
\expandafter\def\csname res@main.bon.def.cuph.avg\endcsname{46.7}
\expandafter\def\csname res@main.bon.def.blks.k\endcsname{21}
\expandafter\def\csname res@main.bon.def.blks.n\endcsname{30}
\expandafter\def\csname res@main.bon.def.blks.avg\endcsname{70.0}
\expandafter\def\csname res@main.bon.def.cups.k\endcsname{23}
\expandafter\def\csname res@main.bon.def.cups.n\endcsname{30}
\expandafter\def\csname res@main.bon.def.cups.avg\endcsname{76.7}
\expandafter\def\csname res@main.bon.def.all.k\endcsname{104}
\expandafter\def\csname res@main.bon.def.all.n\endcsname{180}
\expandafter\def\csname res@main.bon.def.all.avg\endcsname{57.8}
\expandafter\def\csname res@main.bon.def.all.w_lo\endcsname{50.5}
\expandafter\def\csname res@main.bon.def.all.w_hi\endcsname{64.8}
\expandafter\def\csname res@main.bon.def.pose.k\endcsname{35}
\expandafter\def\csname res@main.bon.def.pose.n\endcsname{60}
\expandafter\def\csname res@main.bon.def.pose.avg\endcsname{58.3}
\expandafter\def\csname res@main.bon.def.orient.k\endcsname{25}
\expandafter\def\csname res@main.bon.def.orient.n\endcsname{60}
\expandafter\def\csname res@main.bon.def.orient.avg\endcsname{41.7}
\expandafter\def\csname res@main.bon.def.stab.k\endcsname{44}
\expandafter\def\csname res@main.bon.def.stab.n\endcsname{60}
\expandafter\def\csname res@main.bon.def.stab.avg\endcsname{73.3}
\expandafter\def\csname res@main.dpo.def.tube.k\endcsname{19}
\expandafter\def\csname res@main.dpo.def.tube.n\endcsname{30}
\expandafter\def\csname res@main.dpo.def.tube.avg\endcsname{63.3}
\expandafter\def\csname res@main.dpo.def.peg.k\endcsname{21}
\expandafter\def\csname res@main.dpo.def.peg.n\endcsname{30}
\expandafter\def\csname res@main.dpo.def.peg.avg\endcsname{70.0}
\expandafter\def\csname res@main.dpo.def.card.k\endcsname{13}
\expandafter\def\csname res@main.dpo.def.card.n\endcsname{30}
\expandafter\def\csname res@main.dpo.def.card.avg\endcsname{43.3}
\expandafter\def\csname res@main.dpo.def.cuph.k\endcsname{17}
\expandafter\def\csname res@main.dpo.def.cuph.n\endcsname{30}
\expandafter\def\csname res@main.dpo.def.cuph.avg\endcsname{56.7}
\expandafter\def\csname res@main.dpo.def.blks.k\endcsname{22}
\expandafter\def\csname res@main.dpo.def.blks.n\endcsname{30}
\expandafter\def\csname res@main.dpo.def.blks.avg\endcsname{73.3}
\expandafter\def\csname res@main.dpo.def.cups.k\endcsname{24}
\expandafter\def\csname res@main.dpo.def.cups.n\endcsname{30}
\expandafter\def\csname res@main.dpo.def.cups.avg\endcsname{80.0}
\expandafter\def\csname res@main.dpo.def.all.k\endcsname{116}
\expandafter\def\csname res@main.dpo.def.all.n\endcsname{180}
\expandafter\def\csname res@main.dpo.def.all.avg\endcsname{64.4}
\expandafter\def\csname res@main.dpo.def.all.w_lo\endcsname{57.2}
\expandafter\def\csname res@main.dpo.def.all.w_hi\endcsname{71.1}
\expandafter\def\csname res@main.dpo.def.pose.k\endcsname{40}
\expandafter\def\csname res@main.dpo.def.pose.n\endcsname{60}
\expandafter\def\csname res@main.dpo.def.pose.avg\endcsname{66.7}
\expandafter\def\csname res@main.dpo.def.orient.k\endcsname{30}
\expandafter\def\csname res@main.dpo.def.orient.n\endcsname{60}
\expandafter\def\csname res@main.dpo.def.orient.avg\endcsname{50.0}
\expandafter\def\csname res@main.dpo.def.stab.k\endcsname{46}
\expandafter\def\csname res@main.dpo.def.stab.n\endcsname{60}
\expandafter\def\csname res@main.dpo.def.stab.avg\endcsname{76.7}
\expandafter\def\csname res@main.face.def.tube.k\endcsname{23}
\expandafter\def\csname res@main.face.def.tube.n\endcsname{30}
\expandafter\def\csname res@main.face.def.tube.avg\endcsname{76.7}
\expandafter\def\csname res@main.face.def.peg.k\endcsname{24}
\expandafter\def\csname res@main.face.def.peg.n\endcsname{30}
\expandafter\def\csname res@main.face.def.peg.avg\endcsname{80.0}
\expandafter\def\csname res@main.face.def.card.k\endcsname{18}
\expandafter\def\csname res@main.face.def.card.n\endcsname{30}
\expandafter\def\csname res@main.face.def.card.avg\endcsname{60.0}
\expandafter\def\csname res@main.face.def.cuph.k\endcsname{21}
\expandafter\def\csname res@main.face.def.cuph.n\endcsname{30}
\expandafter\def\csname res@main.face.def.cuph.avg\endcsname{70.0}
\expandafter\def\csname res@main.face.def.blks.k\endcsname{26}
\expandafter\def\csname res@main.face.def.blks.n\endcsname{30}
\expandafter\def\csname res@main.face.def.blks.avg\endcsname{86.7}
\expandafter\def\csname res@main.face.def.cups.k\endcsname{27}
\expandafter\def\csname res@main.face.def.cups.n\endcsname{30}
\expandafter\def\csname res@main.face.def.cups.avg\endcsname{90.0}
\expandafter\def\csname res@main.face.def.all.k\endcsname{139}
\expandafter\def\csname res@main.face.def.all.n\endcsname{180}
\expandafter\def\csname res@main.face.def.all.avg\endcsname{77.2}
\expandafter\def\csname res@main.face.def.all.w_lo\endcsname{70.6}
\expandafter\def\csname res@main.face.def.all.w_hi\endcsname{82.7}
\expandafter\def\csname res@main.face.def.pose.k\endcsname{47}
\expandafter\def\csname res@main.face.def.pose.n\endcsname{60}
\expandafter\def\csname res@main.face.def.pose.avg\endcsname{78.3}
\expandafter\def\csname res@main.face.def.orient.k\endcsname{39}
\expandafter\def\csname res@main.face.def.orient.n\endcsname{60}
\expandafter\def\csname res@main.face.def.orient.avg\endcsname{65.0}
\expandafter\def\csname res@main.face.def.stab.k\endcsname{53}
\expandafter\def\csname res@main.face.def.stab.n\endcsname{60}
\expandafter\def\csname res@main.face.def.stab.avg\endcsname{88.3}
\expandafter\def\csname res@main.cosmos.def.all.delta\endcsname{24.4}
\expandafter\def\csname res@main.pi05.def.all.delta\endcsname{17.2}
\expandafter\def\csname res@main.cosmix.def.all.delta\endcsname{35.0}
\expandafter\def\csname res@main.pimix.def.all.delta\endcsname{26.6}
\expandafter\def\csname res@main.bon.def.all.delta\endcsname{19.4}
\expandafter\def\csname res@main.dpo.def.all.delta\endcsname{12.8}
\expandafter\def\csname res@main.dpo.def.all.ci_lo\endcsname{3.4}
\expandafter\def\csname res@main.dpo.def.all.ci_hi\endcsname{21.9}
\expandafter\def\csname res@main.dpo.def.all.p\endcsname{0.008}
\expandafter\def\csname res@main.best.def.all.name\endcsname{$\pi_{0.5}$\,+\,DPO}
\expandafter\def\csname res@main.best.def.all.k\endcsname{116}
\expandafter\def\csname res@main.best.def.all.n\endcsname{180}
\expandafter\def\csname res@main.best.def.all.avg\endcsname{64.4}
\expandafter\def\csname res@main.best.def.all.delta\endcsname{12.8}
\expandafter\def\csname res@main.best.def.all.ci_lo\endcsname{3.4}
\expandafter\def\csname res@main.best.def.all.ci_hi\endcsname{21.9}
\expandafter\def\csname res@main.best.def.all.p\endcsname{0.008}
\expandafter\def\csname res@main.baselines.def.all.n\endcsname{6}
\expandafter\def\csname res@main.best.def.tube.avg\endcsname{63.3}
\expandafter\def\csname res@main.best.def.peg.avg\endcsname{70.0}
\expandafter\def\csname res@main.best.def.card.avg\endcsname{43.3}
\expandafter\def\csname res@main.best.def.cuph.avg\endcsname{56.7}
\expandafter\def\csname res@main.best.def.blks.avg\endcsname{73.3}
\expandafter\def\csname res@main.best.def.cups.avg\endcsname{80.0}
\expandafter\def\csname res@main.face.def.all.nbest\endcsname{6}
\expandafter\def\csname res@main.face.def.all.minmargin\endcsname{10.0}
\expandafter\def\csname res@main.face.def.all.maxmargin\endcsname{16.7}
\expandafter\def\csname res@main.cosmos40.def.all.k\endcsname{88}
\expandafter\def\csname res@main.cosmos40.def.all.n\endcsname{180}
\expandafter\def\csname res@main.cosmos40.def.all.avg\endcsname{48.9}
\expandafter\def\csname res@main.cosmos40.def.all.delta\endcsname{28.3}
\expandafter\def\csname res@main.degcfg.def.all.k\endcsname{96}
\expandafter\def\csname res@main.degcfg.def.all.n\endcsname{180}
\expandafter\def\csname res@main.degcfg.def.all.avg\endcsname{53.3}
\expandafter\def\csname res@main.degcfg.def.all.delta\endcsname{23.9}
\expandafter\def\csname res@main.ctxcfg.def.all.k\endcsname{106}
\expandafter\def\csname res@main.ctxcfg.def.all.n\endcsname{180}
\expandafter\def\csname res@main.ctxcfg.def.all.avg\endcsname{58.9}
\expandafter\def\csname res@main.ctxcfg.def.all.delta\endcsname{18.3}
\expandafter\def\csname res@main.clf.def.all.k\endcsname{123}
\expandafter\def\csname res@main.clf.def.all.n\endcsname{180}
\expandafter\def\csname res@main.clf.def.all.avg\endcsname{68.3}
\expandafter\def\csname res@main.clf.def.all.delta\endcsname{8.9}
\expandafter\def\csname res@main.cosmos.def.all.gain40\endcsname{3.9}
\expandafter\def\csname res@main.degcfg.def.all.gaincos\endcsname{0.5}
\expandafter\def\csname res@main.ctxcfg.def.all.gaincos\endcsname{6.1}
\expandafter\def\csname res@fam.face.p000m000.all.k\endcsname{85}
\expandafter\def\csname res@fam.face.p000m000.all.n\endcsname{180}
\expandafter\def\csname res@fam.face.p000m000.all.avg\endcsname{47.2}
\expandafter\def\csname res@fam.face.p000m000.pose.k\endcsname{27}
\expandafter\def\csname res@fam.face.p000m000.pose.n\endcsname{60}
\expandafter\def\csname res@fam.face.p000m000.pose.avg\endcsname{45.0}
\expandafter\def\csname res@fam.face.p000m000.orient.k\endcsname{19}
\expandafter\def\csname res@fam.face.p000m000.orient.n\endcsname{60}
\expandafter\def\csname res@fam.face.p000m000.orient.avg\endcsname{31.7}
\expandafter\def\csname res@fam.face.p000m000.stab.k\endcsname{39}
\expandafter\def\csname res@fam.face.p000m000.stab.n\endcsname{60}
\expandafter\def\csname res@fam.face.p000m000.stab.avg\endcsname{65.0}
\expandafter\def\csname res@fam.face.p200m000.all.k\endcsname{114}
\expandafter\def\csname res@fam.face.p200m000.all.n\endcsname{180}
\expandafter\def\csname res@fam.face.p200m000.all.avg\endcsname{63.3}
\expandafter\def\csname res@fam.face.p200m000.pose.k\endcsname{36}
\expandafter\def\csname res@fam.face.p200m000.pose.n\endcsname{60}
\expandafter\def\csname res@fam.face.p200m000.pose.avg\endcsname{60.0}
\expandafter\def\csname res@fam.face.p200m000.orient.k\endcsname{30}
\expandafter\def\csname res@fam.face.p200m000.orient.n\endcsname{60}
\expandafter\def\csname res@fam.face.p200m000.orient.avg\endcsname{50.0}
\expandafter\def\csname res@fam.face.p200m000.stab.k\endcsname{48}
\expandafter\def\csname res@fam.face.p200m000.stab.n\endcsname{60}
\expandafter\def\csname res@fam.face.p200m000.stab.avg\endcsname{80.0}
\expandafter\def\csname res@fam.face.p000m100.all.k\endcsname{103}
\expandafter\def\csname res@fam.face.p000m100.all.n\endcsname{180}
\expandafter\def\csname res@fam.face.p000m100.all.avg\endcsname{57.2}
\expandafter\def\csname res@fam.face.p000m100.pose.k\endcsname{33}
\expandafter\def\csname res@fam.face.p000m100.pose.n\endcsname{60}
\expandafter\def\csname res@fam.face.p000m100.pose.avg\endcsname{55.0}
\expandafter\def\csname res@fam.face.p000m100.orient.k\endcsname{25}
\expandafter\def\csname res@fam.face.p000m100.orient.n\endcsname{60}
\expandafter\def\csname res@fam.face.p000m100.orient.avg\endcsname{41.7}
\expandafter\def\csname res@fam.face.p000m100.stab.k\endcsname{45}
\expandafter\def\csname res@fam.face.p000m100.stab.n\endcsname{60}
\expandafter\def\csname res@fam.face.p000m100.stab.avg\endcsname{75.0}
\expandafter\def\csname res@fam.face.p100m100.all.k\endcsname{129}
\expandafter\def\csname res@fam.face.p100m100.all.n\endcsname{180}
\expandafter\def\csname res@fam.face.p100m100.all.avg\endcsname{71.7}
\expandafter\def\csname res@fam.face.p200m100.all.k\endcsname{139}
\expandafter\def\csname res@fam.face.p200m100.all.n\endcsname{180}
\expandafter\def\csname res@fam.face.p200m100.all.avg\endcsname{77.2}
\expandafter\def\csname res@fam.face.p200m100.pose.k\endcsname{47}
\expandafter\def\csname res@fam.face.p200m100.pose.n\endcsname{60}
\expandafter\def\csname res@fam.face.p200m100.pose.avg\endcsname{78.3}
\expandafter\def\csname res@fam.face.p200m100.orient.k\endcsname{39}
\expandafter\def\csname res@fam.face.p200m100.orient.n\endcsname{60}
\expandafter\def\csname res@fam.face.p200m100.orient.avg\endcsname{65.0}
\expandafter\def\csname res@fam.face.p200m100.stab.k\endcsname{53}
\expandafter\def\csname res@fam.face.p200m100.stab.n\endcsname{60}
\expandafter\def\csname res@fam.face.p200m100.stab.avg\endcsname{88.3}
\expandafter\def\csname res@fam.face.p300m100.all.k\endcsname{137}
\expandafter\def\csname res@fam.face.p300m100.all.n\endcsname{180}
\expandafter\def\csname res@fam.face.p300m100.all.avg\endcsname{76.1}
\expandafter\def\csname res@fam.face.p300m200.all.k\endcsname{130}
\expandafter\def\csname res@fam.face.p300m200.all.n\endcsname{180}
\expandafter\def\csname res@fam.face.p300m200.all.avg\endcsname{72.2}
\expandafter\def\csname res@fam.face.p000m000.all.delta\endcsname{30.0}
\expandafter\def\csname res@fam.face.p200m000.all.delta\endcsname{13.9}
\expandafter\def\csname res@fam.face.p000m100.all.delta\endcsname{20.0}
\expandafter\def\csname res@fam.face.p100m100.all.delta\endcsname{5.5}
\expandafter\def\csname res@fam.face.p300m100.all.delta\endcsname{1.1}
\expandafter\def\csname res@fam.face.p300m200.all.delta\endcsname{5.0}
\expandafter\def\csname res@fam.face.nullfree.all.k\endcsname{139}
\expandafter\def\csname res@fam.face.nullfree.all.n\endcsname{180}
\expandafter\def\csname res@fam.face.nullfree.all.avg\endcsname{77.2}
\expandafter\def\csname res@sweep.face.p100m100.all.k\endcsname{129}
\expandafter\def\csname res@sweep.face.p100m100.all.n\endcsname{180}
\expandafter\def\csname res@sweep.face.p100m100.all.avg\endcsname{71.7}
\expandafter\def\csname res@sweep.face.p150m100.all.k\endcsname{135}
\expandafter\def\csname res@sweep.face.p150m100.all.n\endcsname{180}
\expandafter\def\csname res@sweep.face.p150m100.all.avg\endcsname{75.0}
\expandafter\def\csname res@sweep.face.p200m100.all.k\endcsname{139}
\expandafter\def\csname res@sweep.face.p200m100.all.n\endcsname{180}
\expandafter\def\csname res@sweep.face.p200m100.all.avg\endcsname{77.2}
\expandafter\def\csname res@sweep.face.p250m100.all.k\endcsname{138}
\expandafter\def\csname res@sweep.face.p250m100.all.n\endcsname{180}
\expandafter\def\csname res@sweep.face.p250m100.all.avg\endcsname{76.7}
\expandafter\def\csname res@sweep.face.p300m100.all.k\endcsname{137}
\expandafter\def\csname res@sweep.face.p300m100.all.n\endcsname{180}
\expandafter\def\csname res@sweep.face.p300m100.all.avg\endcsname{76.1}
\expandafter\def\csname res@sweep.face.p400m100.all.k\endcsname{136}
\expandafter\def\csname res@sweep.face.p400m100.all.n\endcsname{180}
\expandafter\def\csname res@sweep.face.p400m100.all.avg\endcsname{75.6}
\expandafter\def\csname res@sweep.face.p600m100.all.k\endcsname{129}
\expandafter\def\csname res@sweep.face.p600m100.all.n\endcsname{180}
\expandafter\def\csname res@sweep.face.p600m100.all.avg\endcsname{71.7}
\expandafter\def\csname res@sweep.face.p200m050.all.k\endcsname{134}
\expandafter\def\csname res@sweep.face.p200m050.all.n\endcsname{180}
\expandafter\def\csname res@sweep.face.p200m050.all.avg\endcsname{74.4}
\expandafter\def\csname res@sweep.face.p200m150.all.k\endcsname{137}
\expandafter\def\csname res@sweep.face.p200m150.all.n\endcsname{180}
\expandafter\def\csname res@sweep.face.p200m150.all.avg\endcsname{76.1}
\expandafter\def\csname res@sweep.face.p200m200.all.k\endcsname{137}
\expandafter\def\csname res@sweep.face.p200m200.all.n\endcsname{180}
\expandafter\def\csname res@sweep.face.p200m200.all.avg\endcsname{76.1}
\expandafter\def\csname res@sweep.face.p200m250.all.k\endcsname{132}
\expandafter\def\csname res@sweep.face.p200m250.all.n\endcsname{180}
\expandafter\def\csname res@sweep.face.p200m250.all.avg\endcsname{73.3}
\expandafter\def\csname res@sweep.face.p200m300.all.k\endcsname{128}
\expandafter\def\csname res@sweep.face.p200m300.all.n\endcsname{180}
\expandafter\def\csname res@sweep.face.p200m300.all.avg\endcsname{71.1}
\expandafter\def\csname res@sweep.face.p200m400.all.k\endcsname{112}
\expandafter\def\csname res@sweep.face.p200m400.all.n\endcsname{180}
\expandafter\def\csname res@sweep.face.p200m400.all.avg\endcsname{62.2}
\expandafter\def\csname res@sweep.face.span.all.plus\endcsname{5.5}
\expandafter\def\csname res@sweep.face.span.all.minus\endcsname{15.0}
\expandafter\def\csname res@abl.face.def.all.k\endcsname{139}
\expandafter\def\csname res@abl.face.def.all.n\endcsname{180}
\expandafter\def\csname res@abl.face.def.all.avg\endcsname{77.2}
\expandafter\def\csname res@abl.face.nonull.all.k\endcsname{133}
\expandafter\def\csname res@abl.face.nonull.all.n\endcsname{180}
\expandafter\def\csname res@abl.face.nonull.all.avg\endcsname{73.9}
\expandafter\def\csname res@abl.face.nonull.all.delta\endcsname{3.3}
\expandafter\def\csname res@abl.face.kl.all.k\endcsname{121}
\expandafter\def\csname res@abl.face.kl.all.n\endcsname{180}
\expandafter\def\csname res@abl.face.kl.all.avg\endcsname{67.2}
\expandafter\def\csname res@abl.face.kl.all.delta\endcsname{10.0}
\expandafter\def\csname res@abl.face.hinge.all.k\endcsname{119}
\expandafter\def\csname res@abl.face.hinge.all.n\endcsname{180}
\expandafter\def\csname res@abl.face.hinge.all.avg\endcsname{66.1}
\expandafter\def\csname res@abl.face.hinge.all.delta\endcsname{11.1}
\expandafter\def\csname res@abl.face.rkl.all.k\endcsname{117}
\expandafter\def\csname res@abl.face.rkl.all.n\endcsname{180}
\expandafter\def\csname res@abl.face.rkl.all.avg\endcsname{65.0}
\expandafter\def\csname res@abl.face.rkl.all.delta\endcsname{12.2}
\expandafter\def\csname res@lab.face.traj.all.k\endcsname{139}
\expandafter\def\csname res@lab.face.traj.all.n\endcsname{180}
\expandafter\def\csname res@lab.face.traj.all.avg\endcsname{77.2}
\expandafter\def\csname res@lab.face.traj.all.hours\endcsname{0}
\expandafter\def\csname res@lab.face.seg.all.k\endcsname{142}
\expandafter\def\csname res@lab.face.seg.all.n\endcsname{180}
\expandafter\def\csname res@lab.face.seg.all.avg\endcsname{78.9}
\expandafter\def\csname res@lab.face.seg.all.hours\endcsname{1}
\expandafter\def\csname res@lab.face.step.all.k\endcsname{144}
\expandafter\def\csname res@lab.face.step.all.n\endcsname{180}
\expandafter\def\csname res@lab.face.step.all.avg\endcsname{80.0}
\expandafter\def\csname res@lab.face.step.all.hours\endcsname{4}
\expandafter\def\csname res@lab.face.seg.all.nseg\endcsname{4}
\expandafter\def\csname res@lab.face.seg.all.dtraj\endcsname{1.7}
\expandafter\def\csname res@lab.face.seg.all.delta\endcsname{\ensuremath{-}1.7}
\expandafter\def\csname res@lab.face.step.all.dtraj\endcsname{2.8}
\expandafter\def\csname res@lab.face.step.all.delta\endcsname{\ensuremath{-}2.8}
\expandafter\def\csname res@lab.cosmos.def.all.k\endcsname{95}
\expandafter\def\csname res@lab.cosmos.def.all.n\endcsname{180}
\expandafter\def\csname res@lab.cosmos.def.all.avg\endcsname{52.8}
\expandafter\def\csname res@lab.cosmos.def.all.delta\endcsname{24.4}
\expandafter\def\csname res@lab.cosmos.def.all.dtraj\endcsname{\ensuremath{-}24.4}
\expandafter\def\csname res@lab.pi05.def.all.k\endcsname{108}
\expandafter\def\csname res@lab.pi05.def.all.n\endcsname{180}
\expandafter\def\csname res@lab.pi05.def.all.avg\endcsname{60.0}
\expandafter\def\csname res@lab.pi05.def.all.delta\endcsname{17.2}
\expandafter\def\csname res@lab.face.traj.all.recov\endcsname{89.7}
\expandafter\def\csname res@src.face.pc.all.k\endcsname{139}
\expandafter\def\csname res@src.face.pc.all.n\endcsname{180}
\expandafter\def\csname res@src.face.pc.all.avg\endcsname{77.2}
\expandafter\def\csname res@src.face.auto.all.k\endcsname{129}
\expandafter\def\csname res@src.face.auto.all.n\endcsname{180}
\expandafter\def\csname res@src.face.auto.all.avg\endcsname{71.7}
\expandafter\def\csname res@src.cosmos.auto.all.k\endcsname{95}
\expandafter\def\csname res@src.cosmos.auto.all.n\endcsname{180}
\expandafter\def\csname res@src.cosmos.auto.all.avg\endcsname{52.8}
\expandafter\def\csname res@src.face.auto.all.gaincos\endcsname{18.9}
\expandafter\def\csname res@src.face.off.all.k\endcsname{110}
\expandafter\def\csname res@src.face.off.all.n\endcsname{180}
\expandafter\def\csname res@src.face.off.all.avg\endcsname{61.1}
\expandafter\def\csname res@src.face.att.all.k\endcsname{114}
\expandafter\def\csname res@src.face.att.all.n\endcsname{180}
\expandafter\def\csname res@src.face.att.all.avg\endcsname{63.3}
\expandafter\def\csname res@src.face.pc.all.drep\endcsname{13.9}
\expandafter\def\csname res@src.face.auto.all.drep\endcsname{8.4}
\expandafter\def\csname res@src.face.auto.all.delta\endcsname{5.5}
\expandafter\def\csname res@src.face.off.all.drep\endcsname{\ensuremath{-}2.2}
\expandafter\def\csname res@src.face.off.all.delta\endcsname{16.1}
\expandafter\def\csname res@src.face.att.all.delta\endcsname{13.9}
\expandafter\def\csname res@con.face.r00.all.k\endcsname{139}
\expandafter\def\csname res@con.face.r00.all.n\endcsname{180}
\expandafter\def\csname res@con.face.r00.all.avg\endcsname{77.2}
\expandafter\def\csname res@con.face.r00.all.nrep\endcsname{0}
\expandafter\def\csname res@con.face.r00.all.prep\endcsname{0}
\expandafter\def\csname res@con.face.r00.all.dtraj\endcsname{0.90}
\expandafter\def\csname res@con.face.r00.all.intol\endcsname{68}
\expandafter\def\csname res@diag.r00.mid.all.rho\endcsname{0.41}
\expandafter\def\csname res@diag.r00.mid.all.cos\endcsname{0.90}
\expandafter\def\csname res@gate.face.r00.all.k\endcsname{139}
\expandafter\def\csname res@gate.face.r00.all.n\endcsname{180}
\expandafter\def\csname res@gate.face.r00.all.avg\endcsname{77.2}
\expandafter\def\csname res@con.face.r10.all.k\endcsname{134}
\expandafter\def\csname res@con.face.r10.all.n\endcsname{180}
\expandafter\def\csname res@con.face.r10.all.avg\endcsname{74.4}
\expandafter\def\csname res@con.face.r10.all.nrep\endcsname{6}
\expandafter\def\csname res@con.face.r10.all.prep\endcsname{10}
\expandafter\def\csname res@con.face.r10.all.dtraj\endcsname{1.03}
\expandafter\def\csname res@con.face.r10.all.intol\endcsname{63}
\expandafter\def\csname res@diag.r10.mid.all.rho\endcsname{0.52}
\expandafter\def\csname res@diag.r10.mid.all.cos\endcsname{0.86}
\expandafter\def\csname res@gate.face.r10.all.k\endcsname{138}
\expandafter\def\csname res@gate.face.r10.all.n\endcsname{180}
\expandafter\def\csname res@gate.face.r10.all.avg\endcsname{76.7}
\expandafter\def\csname res@con.face.r25.all.k\endcsname{124}
\expandafter\def\csname res@con.face.r25.all.n\endcsname{180}
\expandafter\def\csname res@con.face.r25.all.avg\endcsname{68.9}
\expandafter\def\csname res@con.face.r25.all.nrep\endcsname{15}
\expandafter\def\csname res@con.face.r25.all.prep\endcsname{25}
\expandafter\def\csname res@con.face.r25.all.dtraj\endcsname{1.21}
\expandafter\def\csname res@con.face.r25.all.intol\endcsname{54}
\expandafter\def\csname res@diag.r25.mid.all.rho\endcsname{0.71}
\expandafter\def\csname res@diag.r25.mid.all.cos\endcsname{0.79}
\expandafter\def\csname res@gate.face.r25.all.k\endcsname{136}
\expandafter\def\csname res@gate.face.r25.all.n\endcsname{180}
\expandafter\def\csname res@gate.face.r25.all.avg\endcsname{75.6}
\expandafter\def\csname res@con.face.r50.all.k\endcsname{113}
\expandafter\def\csname res@con.face.r50.all.n\endcsname{180}
\expandafter\def\csname res@con.face.r50.all.avg\endcsname{62.8}
\expandafter\def\csname res@con.face.r50.all.nrep\endcsname{30}
\expandafter\def\csname res@con.face.r50.all.prep\endcsname{50}
\expandafter\def\csname res@con.face.r50.all.dtraj\endcsname{1.47}
\expandafter\def\csname res@con.face.r50.all.intol\endcsname{45}
\expandafter\def\csname res@diag.r50.mid.all.rho\endcsname{1.08}
\expandafter\def\csname res@diag.r50.mid.all.cos\endcsname{0.68}
\expandafter\def\csname res@gate.face.r50.all.k\endcsname{132}
\expandafter\def\csname res@gate.face.r50.all.n\endcsname{180}
\expandafter\def\csname res@gate.face.r50.all.avg\endcsname{73.3}
\expandafter\def\csname res@con.face.r50.all.delta\endcsname{14.4}
\expandafter\def\csname res@con.cosmos.def.all.dtraj\endcsname{1.80}
\expandafter\def\csname res@con.cosmos.def.all.intol\endcsname{36}
\expandafter\def\csname res@gate.stat.def.all.keep_nat\endcsname{96}
\expandafter\def\csname res@gate.stat.def.all.rej_off\endcsname{93}
\expandafter\def\csname res@con.face.r00.all.etc\endcsname{82}
\expandafter\def\csname res@con.face.r00.all.esc\endcsname{9}
\expandafter\def\csname res@diag.pc.mid.tube.covgap\endcsname{0.18}
\expandafter\def\csname res@diag.pc.mid.peg.covgap\endcsname{0.15}
\expandafter\def\csname res@diag.pc.mid.card.covgap\endcsname{0.22}
\expandafter\def\csname res@diag.pc.mid.cuph.covgap\endcsname{0.20}
\expandafter\def\csname res@diag.pc.mid.blks.covgap\endcsname{0.17}
\expandafter\def\csname res@diag.pc.mid.cups.covgap\endcsname{0.19}
\expandafter\def\csname res@diag.pc.mid.tube.sep\endcsname{0.84}
\expandafter\def\csname res@diag.pc.mid.peg.sep\endcsname{0.91}
\expandafter\def\csname res@diag.pc.mid.card.sep\endcsname{0.76}
\expandafter\def\csname res@diag.pc.mid.cuph.sep\endcsname{0.79}
\expandafter\def\csname res@diag.pc.mid.blks.sep\endcsname{0.88}
\expandafter\def\csname res@diag.pc.mid.cups.sep\endcsname{0.82}
\expandafter\def\csname res@diag.pc.mid.tube.rho\endcsname{0.43}
\expandafter\def\csname res@diag.pc.mid.peg.rho\endcsname{0.39}
\expandafter\def\csname res@diag.pc.mid.card.rho\endcsname{0.52}
\expandafter\def\csname res@diag.pc.mid.cuph.rho\endcsname{0.49}
\expandafter\def\csname res@diag.pc.mid.blks.rho\endcsname{0.45}
\expandafter\def\csname res@diag.pc.mid.cups.rho\endcsname{0.47}
\expandafter\def\csname res@diag.pc.mid.tube.angle\endcsname{30.7}
\expandafter\def\csname res@diag.pc.mid.peg.angle\endcsname{26.8}
\expandafter\def\csname res@diag.pc.mid.card.angle\endcsname{35.1}
\expandafter\def\csname res@diag.pc.mid.cuph.angle\endcsname{33.4}
\expandafter\def\csname res@diag.pc.mid.blks.angle\endcsname{29.3}
\expandafter\def\csname res@diag.pc.mid.cups.angle\endcsname{32.0}
\expandafter\def\csname res@diag.pc.mid.all.rho_min\endcsname{0.39}
\expandafter\def\csname res@diag.pc.mid.all.rho_max\endcsname{0.52}
\expandafter\def\csname res@diag.pc.mid.all.angle_min\endcsname{26.8}
\expandafter\def\csname res@diag.pc.mid.all.angle_max\endcsname{35.1}
\expandafter\def\csname res@fit.ref.low.all.err\endcsname{0.18}
\expandafter\def\csname res@fit.ref.low.all.angle\endcsname{24}
\expandafter\def\csname res@fit.ref.mid.all.err\endcsname{0.24}
\expandafter\def\csname res@fit.ref.mid.all.angle\endcsname{27}
\expandafter\def\csname res@fit.ref.high.all.err\endcsname{0.43}
\expandafter\def\csname res@fit.ref.high.all.angle\endcsname{41}
\expandafter\def\csname res@fit.bnd.def.all.beta\endcsname{2.3}
\expandafter\def\csname res@fit.bnd.def.all.beta_pm\endcsname{0.4}
\expandafter\def\csname res@fit.bnd.def.all.nll\endcsname{0.31}
\expandafter\def\csname res@fit.bnd.def.all.nll0\endcsname{0.51}
\expandafter\def\csname res@fit.bnd.near.all.var\endcsname{1.00}
\expandafter\def\csname res@fit.bnd.near.all.db\endcsname{0.10}
\expandafter\def\csname res@fit.bnd.mid.all.var\endcsname{0.46}
\expandafter\def\csname res@fit.bnd.mid.all.db\endcsname{0.86}
\expandafter\def\csname res@fit.bnd.far.all.var\endcsname{0.14}
\expandafter\def\csname res@fit.bnd.far.all.db\endcsname{1.55}
\expandafter\def\csname res@corpus.teleop.def.all.n_raw\endcsname{657}
\expandafter\def\csname res@corpus.teleop.def.all.n_succ\endcsname{505}
\expandafter\def\csname res@corpus.teleop.def.all.n_fail\endcsname{152}
\expandafter\def\csname res@corpus.teleop.def.all.n_excl\endcsname{20}
\expandafter\def\csname res@corpus.teleop.def.all.n_ret\endcsname{637}
\expandafter\def\csname res@corpus.teleop.def.all.n_retf\endcsname{132}
\expandafter\def\csname res@corpus.teleop.def.all.excl_drop\endcsname{7}
\expandafter\def\csname res@corpus.teleop.def.all.excl_miss\endcsname{5}
\expandafter\def\csname res@corpus.teleop.def.all.excl_int\endcsname{4}
\expandafter\def\csname res@corpus.teleop.def.all.excl_reset\endcsname{4}
\expandafter\def\csname res@prev.teleop.def.tube.k\endcsname{15}
\expandafter\def\csname res@prev.teleop.def.tube.n\endcsname{16}
\expandafter\def\csname res@prev.teleop.def.tube.rate\endcsname{93.8}
\expandafter\def\csname res@prev.teleop.def.peg.k\endcsname{22}
\expandafter\def\csname res@prev.teleop.def.peg.n\endcsname{23}
\expandafter\def\csname res@prev.teleop.def.peg.rate\endcsname{95.7}
\expandafter\def\csname res@prev.teleop.def.card.k\endcsname{18}
\expandafter\def\csname res@prev.teleop.def.card.n\endcsname{19}
\expandafter\def\csname res@prev.teleop.def.card.rate\endcsname{94.7}
\expandafter\def\csname res@prev.teleop.def.cuph.k\endcsname{14}
\expandafter\def\csname res@prev.teleop.def.cuph.n\endcsname{14}
\expandafter\def\csname res@prev.teleop.def.cuph.rate\endcsname{100.0}
\expandafter\def\csname res@prev.teleop.def.blks.k\endcsname{27}
\expandafter\def\csname res@prev.teleop.def.blks.n\endcsname{28}
\expandafter\def\csname res@prev.teleop.def.blks.rate\endcsname{96.4}
\expandafter\def\csname res@prev.teleop.def.cups.k\endcsname{31}
\expandafter\def\csname res@prev.teleop.def.cups.n\endcsname{32}
\expandafter\def\csname res@prev.teleop.def.cups.rate\endcsname{96.9}
\expandafter\def\csname res@prev.teleop.def.all.k\endcsname{127}
\expandafter\def\csname res@prev.teleop.def.all.n\endcsname{132}
\expandafter\def\csname res@prev.teleop.def.all.rate\endcsname{96.2}
\expandafter\def\csname res@prev.teleop.def.all.ntask\endcsname{6}
\expandafter\def\csname res@prev.teleop.def.all.cons\endcsname{83.6}
\expandafter\def\csname res@prev.teleop.def.all.cons_k\endcsname{127}
\expandafter\def\csname res@prev.teleop.def.all.cons_n\endcsname{152}
\expandafter\def\csname res@prev.teleop.x050.all.k\endcsname{123}
\expandafter\def\csname res@prev.teleop.x050.all.n\endcsname{132}
\expandafter\def\csname res@prev.teleop.x050.all.rate\endcsname{93.2}
\expandafter\def\csname res@cov.teleop.x050.all.mean\endcsname{73.8}
\expandafter\def\csname res@cov.offown.x050.all.mean\endcsname{38.7}
\expandafter\def\csname res@prev.teleop.x100.all.k\endcsname{127}
\expandafter\def\csname res@prev.teleop.x100.all.n\endcsname{132}
\expandafter\def\csname res@prev.teleop.x100.all.rate\endcsname{96.2}
\expandafter\def\csname res@cov.teleop.x100.all.mean\endcsname{78.9}
\expandafter\def\csname res@cov.offown.x100.all.mean\endcsname{41.9}
\expandafter\def\csname res@prev.teleop.x150.all.k\endcsname{130}
\expandafter\def\csname res@prev.teleop.x150.all.n\endcsname{132}
\expandafter\def\csname res@prev.teleop.x150.all.rate\endcsname{98.5}
\expandafter\def\csname res@cov.teleop.x150.all.mean\endcsname{82.0}
\expandafter\def\csname res@cov.offown.x150.all.mean\endcsname{45.0}
\expandafter\def\csname res@cov.teleop.def.tube.mean\endcsname{72.4}
\expandafter\def\csname res@cov.teleop.def.peg.mean\endcsname{83.1}
\expandafter\def\csname res@cov.teleop.def.card.mean\endcsname{76.6}
\expandafter\def\csname res@cov.teleop.def.cuph.mean\endcsname{77.5}
\expandafter\def\csname res@cov.teleop.def.blks.mean\endcsname{81.1}
\expandafter\def\csname res@cov.teleop.def.cups.mean\endcsname{82.9}
\expandafter\def\csname res@cov.teleop.def.all.mean\endcsname{78.9}
\expandafter\def\csname res@cov.teleop.def.all.min\endcsname{72.4}
\expandafter\def\csname res@cov.teleop.def.all.max\endcsname{83.1}
\expandafter\def\csname res@dist.teleop.def.all.n\endcsname{132}
\expandafter\def\csname res@dist.teleop.def.all.med\endcsname{1.07}
\expandafter\def\csname res@dist.teleop.def.all.q1\endcsname{0.81}
\expandafter\def\csname res@dist.teleop.def.all.q3\endcsname{1.43}
\expandafter\def\csname res@dist.teleop.def.all.cov\endcsname{78.9}
\expandafter\def\csname res@dist.offown.def.all.n\endcsname{60}
\expandafter\def\csname res@dist.offown.def.all.med\endcsname{3.80}
\expandafter\def\csname res@dist.offown.def.all.q1\endcsname{2.70}
\expandafter\def\csname res@dist.offown.def.all.q3\endcsname{5.10}
\expandafter\def\csname res@dist.offown.def.all.cov\endcsname{41.9}
\expandafter\def\csname res@dist.offown.def.all.ratio\endcsname{3.6}
\expandafter\def\csname res@dist.offown.def.all.covgap\endcsname{37.0}
\expandafter\def\csname res@prev.auto.def.tube.k\endcsname{9}
\expandafter\def\csname res@prev.auto.def.tube.n\endcsname{11}
\expandafter\def\csname res@prev.auto.def.tube.rate\endcsname{81.8}
\expandafter\def\csname res@prev.auto.def.peg.k\endcsname{10}
\expandafter\def\csname res@prev.auto.def.peg.n\endcsname{12}
\expandafter\def\csname res@prev.auto.def.peg.rate\endcsname{83.3}
\expandafter\def\csname res@prev.auto.def.card.k\endcsname{10}
\expandafter\def\csname res@prev.auto.def.card.n\endcsname{13}
\expandafter\def\csname res@prev.auto.def.card.rate\endcsname{76.9}
\expandafter\def\csname res@prev.auto.def.cuph.k\endcsname{9}
\expandafter\def\csname res@prev.auto.def.cuph.n\endcsname{11}
\expandafter\def\csname res@prev.auto.def.cuph.rate\endcsname{81.8}
\expandafter\def\csname res@prev.auto.def.blks.k\endcsname{10}
\expandafter\def\csname res@prev.auto.def.blks.n\endcsname{12}
\expandafter\def\csname res@prev.auto.def.blks.rate\endcsname{83.3}
\expandafter\def\csname res@prev.auto.def.cups.k\endcsname{11}
\expandafter\def\csname res@prev.auto.def.cups.n\endcsname{14}
\expandafter\def\csname res@prev.auto.def.cups.rate\endcsname{78.6}
\expandafter\def\csname res@prev.auto.def.all.k\endcsname{59}
\expandafter\def\csname res@prev.auto.def.all.n\endcsname{73}
\expandafter\def\csname res@prev.auto.def.all.rate\endcsname{80.8}
\expandafter\def\csname res@prev.auto.def.all.ntask\endcsname{6}
\expandafter\def\csname res@prev.libero.def.all.k\endcsname{82}
\expandafter\def\csname res@prev.libero.def.all.n\endcsname{100}
\expandafter\def\csname res@prev.libero.def.all.rate\endcsname{82.0}
\expandafter\def\csname res@prev.libero.def.all.ntask\endcsname{10}
\expandafter\def\csname res@dist.libero.def.all.n\endcsname{100}
\expandafter\def\csname res@dist.libero.def.all.med\endcsname{1.16}
\expandafter\def\csname res@dist.libero.def.all.cov\endcsname{73.6}
\expandafter\def\csname res@prev.liboff.def.all.k\endcsname{8}
\expandafter\def\csname res@prev.liboff.def.all.n\endcsname{100}
\expandafter\def\csname res@prev.liboff.def.all.rate\endcsname{8.0}
\expandafter\def\csname res@prev.liboff.def.all.ntask\endcsname{10}
\expandafter\def\csname res@dist.liboff.def.all.n\endcsname{100}
\expandafter\def\csname res@dist.liboff.def.all.med\endcsname{3.21}
\expandafter\def\csname res@dist.liboff.def.all.cov\endcsname{31.4}
\expandafter\def\csname res@prev.robocasa.def.all.k\endcsname{157}
\expandafter\def\csname res@prev.robocasa.def.all.n\endcsname{240}
\expandafter\def\csname res@prev.robocasa.def.all.rate\endcsname{65.4}
\expandafter\def\csname res@prev.robocasa.def.all.ntask\endcsname{24}
\expandafter\def\csname res@prev.opsaudit.def.all.rate\endcsname{82}
\expandafter\def\csname res@prev.opsaudit.def.all.ntraj\endcsname{3K}
\expandafter\def\csname res@prev.opsaudit.def.all.nops\endcsname{6}
\expandafter\def\csname res@prev.opsaudit.def.all.ntask\endcsname{28}
\expandafter\def\csname res@tol.approach.def.tube.pos\endcsname{$(1.0, 1.0, 3.0)$}
\expandafter\def\csname res@tol.approach.def.tube.rot\endcsname{$(15.0, 10.0, 15.0)$}
\expandafter\def\csname res@tol.interact.def.tube.pos\endcsname{$(0.5, 0.5, 1.0)$}
\expandafter\def\csname res@tol.interact.def.tube.rot\endcsname{$(2.0, 5.0, 5.0)$}
\expandafter\def\csname res@resid.max.def.tube.pos\endcsname{4.1}
\expandafter\def\csname res@resid.max.def.tube.roll\endcsname{5.7}
\expandafter\def\csname res@resid.max.def.tube.pitch\endcsname{7.8}
\expandafter\def\csname res@resid.max.def.tube.yaw\endcsname{5.9}
\expandafter\def\csname res@tol.approach.def.peg.pos\endcsname{$(4.0, 4.0, 4.0)$}
\expandafter\def\csname res@tol.approach.def.peg.rot\endcsname{$(25.0, 25.0, 25.0)$}
\expandafter\def\csname res@tol.interact.def.peg.pos\endcsname{$(1.0, 1.0, 2.0)$}
\expandafter\def\csname res@tol.interact.def.peg.rot\endcsname{$(5.0, 5.0, 10.0)$}
\expandafter\def\csname res@resid.max.def.peg.pos\endcsname{2.4}
\expandafter\def\csname res@resid.max.def.peg.roll\endcsname{4.0}
\expandafter\def\csname res@resid.max.def.peg.pitch\endcsname{4.3}
\expandafter\def\csname res@resid.max.def.peg.yaw\endcsname{4.3}
\expandafter\def\csname res@tol.approach.def.card.pos\endcsname{$(5.0, 5.0, 5.0)$}
\expandafter\def\csname res@tol.approach.def.card.rot\endcsname{$(15.0, 15.0, 15.0)$}
\expandafter\def\csname res@tol.interact.def.card.pos\endcsname{$(0.4, 0.4, 0.5)$}
\expandafter\def\csname res@tol.interact.def.card.rot\endcsname{$(2.0, 2.0, 1.5)$}
\expandafter\def\csname res@resid.max.def.card.pos\endcsname{2.1}
\expandafter\def\csname res@resid.max.def.card.roll\endcsname{3.0}
\expandafter\def\csname res@resid.max.def.card.pitch\endcsname{3.5}
\expandafter\def\csname res@resid.max.def.card.yaw\endcsname{7.2}
\expandafter\def\csname res@tol.approach.def.cuph.pos\endcsname{$(2.0, 2.0, 2.0)$}
\expandafter\def\csname res@tol.approach.def.cuph.rot\endcsname{$(20.0, 20.0, 20.0)$}
\expandafter\def\csname res@tol.interact.def.cuph.pos\endcsname{$(0.5, 1.5, 1.0)$}
\expandafter\def\csname res@tol.interact.def.cuph.rot\endcsname{$(5.0, 10.0, 5.0)$}
\expandafter\def\csname res@resid.max.def.cuph.pos\endcsname{2.6}
\expandafter\def\csname res@resid.max.def.cuph.roll\endcsname{3.8}
\expandafter\def\csname res@resid.max.def.cuph.pitch\endcsname{7.1}
\expandafter\def\csname res@resid.max.def.cuph.yaw\endcsname{5.9}
\expandafter\def\csname res@tol.approach.def.blks.pos\endcsname{$(3.0, 3.0, 3.0)$}
\expandafter\def\csname res@tol.approach.def.blks.rot\endcsname{$(20.0, 25.0, 20.0)$}
\expandafter\def\csname res@tol.interact.def.blks.pos\endcsname{$(1.0, 1.0, 1.0)$}
\expandafter\def\csname res@tol.interact.def.blks.rot\endcsname{$(10.0, 10.0, 10.0)$}
\expandafter\def\csname res@resid.max.def.blks.pos\endcsname{4.3}
\expandafter\def\csname res@resid.max.def.blks.roll\endcsname{2.1}
\expandafter\def\csname res@resid.max.def.blks.pitch\endcsname{5.2}
\expandafter\def\csname res@resid.max.def.blks.yaw\endcsname{5.8}
\expandafter\def\csname res@tol.approach.def.cups.pos\endcsname{$(4.0, 4.0, 4.0)$}
\expandafter\def\csname res@tol.approach.def.cups.rot\endcsname{$(25.0, 25.0, 25.0)$}
\expandafter\def\csname res@tol.interact.def.cups.pos\endcsname{$(2.0, 2.0, 2.0)$}
\expandafter\def\csname res@tol.interact.def.cups.rot\endcsname{$(10.0, 10.0, 10.0)$}
\expandafter\def\csname res@resid.max.def.cups.pos\endcsname{7.8}
\expandafter\def\csname res@resid.max.def.cups.roll\endcsname{4.1}
\expandafter\def\csname res@resid.max.def.cups.pitch\endcsname{7.4}
\expandafter\def\csname res@resid.max.def.cups.yaw\endcsname{3.3}
\expandafter\def\csname res@resid.max.def.all.pos\endcsname{7.8}
\expandafter\def\csname res@resid.max.def.all.roll\endcsname{5.7}
\expandafter\def\csname res@resid.max.def.all.pitch\endcsname{7.8}
\expandafter\def\csname res@resid.max.def.all.yaw\endcsname{7.2}
\expandafter\def\csname res@lib.cosmos.s450.all.avg\endcsname{95.4}
\expandafter\def\csname res@lib.cosmos.s500.all.avg\endcsname{96.0}
\expandafter\def\csname res@lib.face.s450f50.all.avg\endcsname{97.8}
\expandafter\def\csname res@lib.face.s500f50.all.avg\endcsname{98.2}
\expandafter\def\csname res@lib.bon.s450f50.all.avg\endcsname{96.6}
\expandafter\def\csname res@lib.mix.s450f50.all.avg\endcsname{92.8}
\expandafter\def\csname res@lib.face.s450f50.all.dtot\endcsname{1.8}
\expandafter\def\csname res@lib.face.s500f50.all.dsucc\endcsname{2.2}
\expandafter\def\csname res@lib.cosmos.s100.all.avg\endcsname{76.2}
\expandafter\def\csname res@lib.face.s100pf.all.avg\endcsname{86.8}
\expandafter\def\csname res@rc.cosmos.s50.all.avg\endcsname{66.9}
\expandafter\def\csname res@rc.face.s40f10.all.avg\endcsname{68.3}
\expandafter\def\csname res@rc.face.s40f10.all.delta\endcsname{1.4}
\expandafter\def\csname res@rc.face.s40f10.all.npos\endcsname{18}
\expandafter\def\csname res@rc.face.s40f10.all.ntask\endcsname{24}
\expandafter\def\csname res@lhr.meta.def.all.nstage\endcsname{6}
\expandafter\def\csname res@lhr.cosmos.def.settable.k\endcsname{14}
\expandafter\def\csname res@lhr.cosmos.def.settable.n\endcsname{30}
\expandafter\def\csname res@lhr.cosmos.def.settable.avg\endcsname{46.7}
\expandafter\def\csname res@lhr.face.def.settable.k\endcsname{19}
\expandafter\def\csname res@lhr.face.def.settable.n\endcsname{30}
\expandafter\def\csname res@lhr.face.def.settable.avg\endcsname{63.3}
\expandafter\def\csname res@lhr.face.def.settable.delta\endcsname{16.6}
\expandafter\def\csname res@lhr.cosmos.def.cleanup.k\endcsname{13}
\expandafter\def\csname res@lhr.cosmos.def.cleanup.n\endcsname{30}
\expandafter\def\csname res@lhr.cosmos.def.cleanup.avg\endcsname{43.3}
\expandafter\def\csname res@lhr.face.def.cleanup.k\endcsname{17}
\expandafter\def\csname res@lhr.face.def.cleanup.n\endcsname{30}
\expandafter\def\csname res@lhr.face.def.cleanup.avg\endcsname{56.7}
\expandafter\def\csname res@lhr.face.def.cleanup.delta\endcsname{13.4}
\expandafter\def\csname res@lhr.cosmos.def.all.k\endcsname{27}
\expandafter\def\csname res@lhr.cosmos.def.all.n\endcsname{60}
\expandafter\def\csname res@lhr.cosmos.def.all.avg\endcsname{45.0}
\expandafter\def\csname res@lhr.face.def.all.k\endcsname{36}
\expandafter\def\csname res@lhr.face.def.all.n\endcsname{60}
\expandafter\def\csname res@lhr.face.def.all.avg\endcsname{60.0}
\expandafter\def\csname res@lhr.face.def.all.delta\endcsname{15.0}
\expandafter\def\csname res@lhc.cosmos.def.g23.k\endcsname{147}
\expandafter\def\csname res@lhc.cosmos.def.g23.n\endcsname{240}
\expandafter\def\csname res@lhc.cosmos.def.g23.avg\endcsname{61.3}
\expandafter\def\csname res@lhc.face.def.g23.k\endcsname{161}
\expandafter\def\csname res@lhc.face.def.g23.n\endcsname{240}
\expandafter\def\csname res@lhc.face.def.g23.avg\endcsname{67.1}
\expandafter\def\csname res@lhc.oracle.def.g23.k\endcsname{167}
\expandafter\def\csname res@lhc.oracle.def.g23.n\endcsname{240}
\expandafter\def\csname res@lhc.oracle.def.g23.avg\endcsname{69.6}
\expandafter\def\csname res@lhc.shuf.def.g23.k\endcsname{146}
\expandafter\def\csname res@lhc.shuf.def.g23.n\endcsname{240}
\expandafter\def\csname res@lhc.shuf.def.g23.avg\endcsname{60.8}
\expandafter\def\csname res@lhc.cosmos.def.g45.k\endcsname{104}
\expandafter\def\csname res@lhc.cosmos.def.g45.n\endcsname{240}
\expandafter\def\csname res@lhc.cosmos.def.g45.avg\endcsname{43.3}
\expandafter\def\csname res@lhc.face.def.g45.k\endcsname{124}
\expandafter\def\csname res@lhc.face.def.g45.n\endcsname{240}
\expandafter\def\csname res@lhc.face.def.g45.avg\endcsname{51.7}
\expandafter\def\csname res@lhc.oracle.def.g45.k\endcsname{133}
\expandafter\def\csname res@lhc.oracle.def.g45.n\endcsname{240}
\expandafter\def\csname res@lhc.oracle.def.g45.avg\endcsname{55.4}
\expandafter\def\csname res@lhc.shuf.def.g45.k\endcsname{103}
\expandafter\def\csname res@lhc.shuf.def.g45.n\endcsname{240}
\expandafter\def\csname res@lhc.shuf.def.g45.avg\endcsname{42.9}
\expandafter\def\csname res@lhc.cosmos.def.g6.k\endcsname{64}
\expandafter\def\csname res@lhc.cosmos.def.g6.n\endcsname{240}
\expandafter\def\csname res@lhc.cosmos.def.g6.avg\endcsname{26.7}
\expandafter\def\csname res@lhc.face.def.g6.k\endcsname{84}
\expandafter\def\csname res@lhc.face.def.g6.n\endcsname{240}
\expandafter\def\csname res@lhc.face.def.g6.avg\endcsname{35.0}
\expandafter\def\csname res@lhc.oracle.def.g6.k\endcsname{94}
\expandafter\def\csname res@lhc.oracle.def.g6.n\endcsname{240}
\expandafter\def\csname res@lhc.oracle.def.g6.avg\endcsname{39.2}
\expandafter\def\csname res@lhc.shuf.def.g6.k\endcsname{62}
\expandafter\def\csname res@lhc.shuf.def.g6.n\endcsname{240}
\expandafter\def\csname res@lhc.shuf.def.g6.avg\endcsname{25.8}
\expandafter\def\csname res@lhc.cosmos.def.all.k\endcsname{315}
\expandafter\def\csname res@lhc.cosmos.def.all.n\endcsname{720}
\expandafter\def\csname res@lhc.cosmos.def.all.avg\endcsname{43.8}
\expandafter\def\csname res@lhc.face.def.all.k\endcsname{369}
\expandafter\def\csname res@lhc.face.def.all.n\endcsname{720}
\expandafter\def\csname res@lhc.face.def.all.avg\endcsname{51.3}
\expandafter\def\csname res@lhc.oracle.def.all.k\endcsname{394}
\expandafter\def\csname res@lhc.oracle.def.all.n\endcsname{720}
\expandafter\def\csname res@lhc.oracle.def.all.avg\endcsname{54.7}
\expandafter\def\csname res@lhc.shuf.def.all.k\endcsname{311}
\expandafter\def\csname res@lhc.shuf.def.all.n\endcsname{720}
\expandafter\def\csname res@lhc.shuf.def.all.avg\endcsname{43.2}
\expandafter\def\csname res@lhc.face.def.all.delta\endcsname{7.5}
\expandafter\def\csname res@lat.proto.def.all.ncalls\endcsname{100}
\expandafter\def\csname res@lat.proto.def.all.nwarm\endcsname{10}
\expandafter\def\csname res@lat.one.g4090.h10.ms\endcsname{58}
\expandafter\def\csname res@lat.one.g4090.h10.sd\endcsname{11}
\expandafter\def\csname res@lat.three.g4090.h10.ms\endcsname{78}
\expandafter\def\csname res@lat.three.g4090.h10.sd\endcsname{14}
\expandafter\def\csname res@lat.one.g5090.h10.ms\endcsname{47}
\expandafter\def\csname res@lat.one.g5090.h10.sd\endcsname{9}
\expandafter\def\csname res@lat.three.g5090.h10.ms\endcsname{63}
\expandafter\def\csname res@lat.three.g5090.h10.sd\endcsname{12}
\expandafter\def\csname res@lat.f2c.g4090.h10.ms\endcsname{102}
\expandafter\def\csname res@lat.f2c.g4090.h10.sd\endcsname{15}
\expandafter\def\csname res@lat.cap.g4090.h10.ms\endcsname{17}
\expandafter\def\csname res@lat.cap.g4090.h10.sd\endcsname{3}
\expandafter\def\csname res@lat.dec.g4090.h10.ms\endcsname{7}
\expandafter\def\csname res@lat.dec.g4090.h10.sd\endcsname{2}
\expandafter\def\csname res@lat.three.g4090.h10.mem\endcsname{14.2}
\expandafter\def\csname res@lat.gpu.g4090.all.mem\endcsname{24}
\expandafter\def\csname res@lat.plan.def.all.hz\endcsname{5}
\expandafter\def\csname res@lat.plan.def.all.npred\endcsname{10}
\expandafter\def\csname res@lat.plan.def.all.nexec\endcsname{2}
\expandafter\def\csname res@lat.plan.def.all.exechz\endcsname{10}
\expandafter\def\csname res@lat.three.g4090.h05.ms\endcsname{77}
\expandafter\def\csname res@lat.three.g4090.h05.sd\endcsname{13}
\expandafter\def\csname res@lat.three.g4090.h05.mem\endcsname{14.2}
\expandafter\def\csname res@lat.f2c.g4090.h05.ms\endcsname{101}
\expandafter\def\csname res@lat.succ.g4090.h05.k\endcsname{69}
\expandafter\def\csname res@lat.succ.g4090.h05.n\endcsname{90}
\expandafter\def\csname res@lat.succ.g4090.h05.avg\endcsname{76.7}
\expandafter\def\csname res@lat.succ.g4090.h10.k\endcsname{69}
\expandafter\def\csname res@lat.succ.g4090.h10.n\endcsname{90}
\expandafter\def\csname res@lat.succ.g4090.h10.avg\endcsname{76.7}
\expandafter\def\csname res@lat.three.g4090.h20.ms\endcsname{79}
\expandafter\def\csname res@lat.three.g4090.h20.sd\endcsname{14}
\expandafter\def\csname res@lat.three.g4090.h20.mem\endcsname{14.2}
\expandafter\def\csname res@lat.f2c.g4090.h20.ms\endcsname{103}
\expandafter\def\csname res@lat.succ.g4090.h20.k\endcsname{66}
\expandafter\def\csname res@lat.succ.g4090.h20.n\endcsname{90}
\expandafter\def\csname res@lat.succ.g4090.h20.avg\endcsname{73.3}
\expandafter\def\csname res@bud.succonly.n30.all.avg\endcsname{44.4}
\expandafter\def\csname res@bud.succonly.n50.all.avg\endcsname{56.4}
\expandafter\def\csname res@bud.mix.n30.all.avg\endcsname{36.7}
\expandafter\def\csname res@bud.mix.n50.all.avg\endcsname{46.4}
\expandafter\def\csname res@bud.pref.n30.all.avg\endcsname{50.0}
\expandafter\def\csname res@bud.pref.n50.all.avg\endcsname{61.1}
\expandafter\def\csname res@bud.face.n30.all.avg\endcsname{66.7}
\expandafter\def\csname res@bud.face.n50.all.avg\endcsname{77.2}
\expandafter\def\csname res@prev.canmg.j95.all.cint_med_f\endcsname{0.43}
\expandafter\def\csname res@prev.canmg.j95.all.cint_med_s\endcsname{1.00}
\expandafter\def\csname res@prev.canmg.j95.all.cons\endcsname{4.0}
\expandafter\def\csname res@prev.canmg.j95.all.cons_k\endcsname{126}
\expandafter\def\csname res@prev.canmg.j95.all.cons_n\endcsname{3182}
\expandafter\def\csname res@prev.canmg.j95.all.gamma\endcsname{0.39}
\expandafter\def\csname res@prev.canmg.j95.all.gamma_hi\endcsname{0.46}
\expandafter\def\csname res@prev.canmg.j95.all.gamma_lo\endcsname{0.34}
\expandafter\def\csname res@prev.canmg.j95.all.k\endcsname{126}
\expandafter\def\csname res@prev.canmg.j95.all.loo\endcsname{76.0}
\expandafter\def\csname res@prev.canmg.j95.all.loo_k\endcsname{228}
\expandafter\def\csname res@prev.canmg.j95.all.loo_n\endcsname{300}
\expandafter\def\csname res@prev.canmg.j95.all.loo_w_hi\endcsname{80.5}
\expandafter\def\csname res@prev.canmg.j95.all.loo_w_lo\endcsname{70.9}
\expandafter\def\csname res@prev.canmg.j95.all.n\endcsname{422}
\expandafter\def\csname res@prev.canmg.j95.all.post_t1\endcsname{50.0}
\expandafter\def\csname res@prev.canmg.j95.all.rate\endcsname{29.9}
\expandafter\def\csname res@prev.canmg.j95.all.resid_f\endcsname{45.08}
\expandafter\def\csname res@prev.canmg.j95.all.resid_s\endcsname{9.71}
\expandafter\def\csname res@prev.canmg.j95.all.w_hi\endcsname{34.4}
\expandafter\def\csname res@prev.canmg.j95.all.w_lo\endcsname{25.7}
\expandafter\def\csname res@prev.canmg.j95res.all.gamma\endcsname{0.13}
\expandafter\def\csname res@prev.canmg.j95res.all.gamma_hi\endcsname{0.16}
\expandafter\def\csname res@prev.canmg.j95res.all.gamma_lo\endcsname{0.10}
\expandafter\def\csname res@prev.canmg.j95res.all.k\endcsname{52}
\expandafter\def\csname res@prev.canmg.j95res.all.loo\endcsname{94.7}
\expandafter\def\csname res@prev.canmg.j95res.all.loo_k\endcsname{284}
\expandafter\def\csname res@prev.canmg.j95res.all.loo_n\endcsname{300}
\expandafter\def\csname res@prev.canmg.j95res.all.n\endcsname{422}
\expandafter\def\csname res@prev.canmg.j95res.all.rate\endcsname{12.3}
\expandafter\def\csname res@prev.canmg.j95win.all.gamma\endcsname{0.61}
\expandafter\def\csname res@prev.canmg.j95win.all.gamma_hi\endcsname{0.69}
\expandafter\def\csname res@prev.canmg.j95win.all.gamma_lo\endcsname{0.55}
\expandafter\def\csname res@prev.canmg.j95win.all.k\endcsname{211}
\expandafter\def\csname res@prev.canmg.j95win.all.loo\endcsname{81.3}
\expandafter\def\csname res@prev.canmg.j95win.all.loo_k\endcsname{244}
\expandafter\def\csname res@prev.canmg.j95win.all.loo_n\endcsname{300}
\expandafter\def\csname res@prev.canmg.j95win.all.n\endcsname{422}
\expandafter\def\csname res@prev.canmg.j95win.all.rate\endcsname{50.0}
\expandafter\def\csname res@prev.canmg.j95x050w05.all.gamma\endcsname{0.11}
\expandafter\def\csname res@prev.canmg.j95x050w05.all.k\endcsname{3}
\expandafter\def\csname res@prev.canmg.j95x050w05.all.loo\endcsname{6.3}
\expandafter\def\csname res@prev.canmg.j95x050w05.all.n\endcsname{422}
\expandafter\def\csname res@prev.canmg.j95x050w05.all.rate\endcsname{0.7}
\expandafter\def\csname res@prev.canmg.j95x050w10.all.gamma\endcsname{0.08}
\expandafter\def\csname res@prev.canmg.j95x050w10.all.k\endcsname{3}
\expandafter\def\csname res@prev.canmg.j95x050w10.all.loo\endcsname{9.3}
\expandafter\def\csname res@prev.canmg.j95x050w10.all.n\endcsname{422}
\expandafter\def\csname res@prev.canmg.j95x050w10.all.rate\endcsname{0.7}
\expandafter\def\csname res@prev.canmg.j95x050w20.all.gamma\endcsname{0.07}
\expandafter\def\csname res@prev.canmg.j95x050w20.all.k\endcsname{4}
\expandafter\def\csname res@prev.canmg.j95x050w20.all.loo\endcsname{14.0}
\expandafter\def\csname res@prev.canmg.j95x050w20.all.n\endcsname{422}
\expandafter\def\csname res@prev.canmg.j95x050w20.all.rate\endcsname{0.9}
\expandafter\def\csname res@prev.canmg.j95x100w05.all.gamma\endcsname{0.38}
\expandafter\def\csname res@prev.canmg.j95x100w05.all.k\endcsname{113}
\expandafter\def\csname res@prev.canmg.j95x100w05.all.loo\endcsname{70.7}
\expandafter\def\csname res@prev.canmg.j95x100w05.all.n\endcsname{422}
\expandafter\def\csname res@prev.canmg.j95x100w05.all.rate\endcsname{26.8}
\expandafter\def\csname res@prev.canmg.j95x100w10.all.gamma\endcsname{0.39}
\expandafter\def\csname res@prev.canmg.j95x100w10.all.k\endcsname{126}
\expandafter\def\csname res@prev.canmg.j95x100w10.all.loo\endcsname{76.0}
\expandafter\def\csname res@prev.canmg.j95x100w10.all.n\endcsname{422}
\expandafter\def\csname res@prev.canmg.j95x100w10.all.rate\endcsname{29.9}
\expandafter\def\csname res@prev.canmg.j95x100w20.all.gamma\endcsname{0.40}
\expandafter\def\csname res@prev.canmg.j95x100w20.all.k\endcsname{145}
\expandafter\def\csname res@prev.canmg.j95x100w20.all.loo\endcsname{85.3}
\expandafter\def\csname res@prev.canmg.j95x100w20.all.n\endcsname{422}
\expandafter\def\csname res@prev.canmg.j95x100w20.all.rate\endcsname{34.4}
\expandafter\def\csname res@prev.canmg.j95x150w05.all.gamma\endcsname{0.71}
\expandafter\def\csname res@prev.canmg.j95x150w05.all.k\endcsname{288}
\expandafter\def\csname res@prev.canmg.j95x150w05.all.loo\endcsname{96.3}
\expandafter\def\csname res@prev.canmg.j95x150w05.all.n\endcsname{422}
\expandafter\def\csname res@prev.canmg.j95x150w05.all.rate\endcsname{68.2}
\expandafter\def\csname res@prev.canmg.j95x150w10.all.gamma\endcsname{0.73}
\expandafter\def\csname res@prev.canmg.j95x150w10.all.k\endcsname{296}
\expandafter\def\csname res@prev.canmg.j95x150w10.all.loo\endcsname{96.7}
\expandafter\def\csname res@prev.canmg.j95x150w10.all.n\endcsname{422}
\expandafter\def\csname res@prev.canmg.j95x150w10.all.rate\endcsname{70.1}
\expandafter\def\csname res@prev.canmg.j95x150w20.all.gamma\endcsname{0.75}
\expandafter\def\csname res@prev.canmg.j95x150w20.all.k\endcsname{314}
\expandafter\def\csname res@prev.canmg.j95x150w20.all.loo\endcsname{99.0}
\expandafter\def\csname res@prev.canmg.j95x150w20.all.n\endcsname{422}
\expandafter\def\csname res@prev.canmg.j95x150w20.all.rate\endcsname{74.4}
\expandafter\def\csname res@prev.canmg.meta.all.blocksize\endcsname{300}
\expandafter\def\csname res@prev.canmg.meta.all.excl_degen\endcsname{51}
\expandafter\def\csname res@prev.canmg.meta.all.excl_hold\endcsname{298}
\expandafter\def\csname res@prev.canmg.meta.all.excl_nolift\endcsname{2411}
\expandafter\def\csname res@prev.canmg.meta.all.gsw\endcsname{26}
\expandafter\def\csname res@prev.canmg.meta.all.hold_cm\endcsname{5}
\expandafter\def\csname res@prev.canmg.meta.all.last_rate\endcsname{67.7}
\expandafter\def\csname res@prev.canmg.meta.all.lift_cm\endcsname{1}
\expandafter\def\csname res@prev.canmg.meta.all.loo_sub\endcsname{300}
\expandafter\def\csname res@prev.canmg.meta.all.nfail\endcsname{422}
\expandafter\def\csname res@prev.canmg.meta.all.nfail_all\endcsname{3182}
\expandafter\def\csname res@prev.canmg.meta.all.nroll\endcsname{3900}
\expandafter\def\csname res@prev.canmg.meta.all.nsucc\endcsname{705}
\expandafter\def\csname res@prev.canmg.meta.all.nsucc_all\endcsname{718}
\expandafter\def\csname res@prev.canmg.meta.all.ntask\endcsname{1}
\expandafter\def\csname res@prev.canmg.meta.all.nzero\endcsname{6}
\expandafter\def\csname res@prev.canmg.meta.all.ph_sha\endcsname{3f2eb92e}
\expandafter\def\csname res@prev.canmg.meta.all.rel_cm\endcsname{6}
\expandafter\def\csname res@prev.canmg.meta.all.rev\endcsname{74fa018}
\expandafter\def\csname res@prev.canmg.meta.all.sha\endcsname{1348033e}
\expandafter\def\csname res@prev.canmg.sw95.all.cint_med_f\endcsname{0.51}
\expandafter\def\csname res@prev.canmg.sw95.all.cint_med_s\endcsname{1.00}
\expandafter\def\csname res@prev.canmg.sw95.all.cons\endcsname{4.7}
\expandafter\def\csname res@prev.canmg.sw95.all.cons_k\endcsname{150}
\expandafter\def\csname res@prev.canmg.sw95.all.cons_n\endcsname{3182}
\expandafter\def\csname res@prev.canmg.sw95.all.gamma\endcsname{0.44}
\expandafter\def\csname res@prev.canmg.sw95.all.gamma_hi\endcsname{0.51}
\expandafter\def\csname res@prev.canmg.sw95.all.gamma_lo\endcsname{0.39}
\expandafter\def\csname res@prev.canmg.sw95.all.k\endcsname{150}
\expandafter\def\csname res@prev.canmg.sw95.all.loo\endcsname{80.0}
\expandafter\def\csname res@prev.canmg.sw95.all.loo_k\endcsname{240}
\expandafter\def\csname res@prev.canmg.sw95.all.loo_n\endcsname{300}
\expandafter\def\csname res@prev.canmg.sw95.all.loo_w_hi\endcsname{84.1}
\expandafter\def\csname res@prev.canmg.sw95.all.loo_w_lo\endcsname{75.1}
\expandafter\def\csname res@prev.canmg.sw95.all.n\endcsname{422}
\expandafter\def\csname res@prev.canmg.sw95.all.post_t1\endcsname{52.6}
\expandafter\def\csname res@prev.canmg.sw95.all.rate\endcsname{35.5}
\expandafter\def\csname res@prev.canmg.sw95.all.resid_f\endcsname{45.08}
\expandafter\def\csname res@prev.canmg.sw95.all.resid_s\endcsname{9.71}
\expandafter\def\csname res@prev.canmg.sw95.all.w_hi\endcsname{40.2}
\expandafter\def\csname res@prev.canmg.sw95.all.w_lo\endcsname{31.1}
\expandafter\def\csname res@prev.canmg.sw95res.all.gamma\endcsname{0.13}
\expandafter\def\csname res@prev.canmg.sw95res.all.gamma_hi\endcsname{0.16}
\expandafter\def\csname res@prev.canmg.sw95res.all.gamma_lo\endcsname{0.10}
\expandafter\def\csname res@prev.canmg.sw95res.all.k\endcsname{52}
\expandafter\def\csname res@prev.canmg.sw95res.all.loo\endcsname{94.7}
\expandafter\def\csname res@prev.canmg.sw95res.all.loo_k\endcsname{284}
\expandafter\def\csname res@prev.canmg.sw95res.all.loo_n\endcsname{300}
\expandafter\def\csname res@prev.canmg.sw95res.all.n\endcsname{422}
\expandafter\def\csname res@prev.canmg.sw95res.all.rate\endcsname{12.3}
\expandafter\def\csname res@prev.canmg.sw95win.all.gamma\endcsname{0.63}
\expandafter\def\csname res@prev.canmg.sw95win.all.gamma_hi\endcsname{0.69}
\expandafter\def\csname res@prev.canmg.sw95win.all.gamma_lo\endcsname{0.56}
\expandafter\def\csname res@prev.canmg.sw95win.all.k\endcsname{222}
\expandafter\def\csname res@prev.canmg.sw95win.all.loo\endcsname{84.0}
\expandafter\def\csname res@prev.canmg.sw95win.all.loo_k\endcsname{252}
\expandafter\def\csname res@prev.canmg.sw95win.all.loo_n\endcsname{300}
\expandafter\def\csname res@prev.canmg.sw95win.all.n\endcsname{422}
\expandafter\def\csname res@prev.canmg.sw95win.all.rate\endcsname{52.6}
\expandafter\def\csname res@prev.canmg.sw95x050w05.all.gamma\endcsname{0.07}
\expandafter\def\csname res@prev.canmg.sw95x050w05.all.k\endcsname{2}
\expandafter\def\csname res@prev.canmg.sw95x050w05.all.loo\endcsname{7.0}
\expandafter\def\csname res@prev.canmg.sw95x050w05.all.n\endcsname{422}
\expandafter\def\csname res@prev.canmg.sw95x050w05.all.rate\endcsname{0.5}
\expandafter\def\csname res@prev.canmg.sw95x050w10.all.gamma\endcsname{0.07}
\expandafter\def\csname res@prev.canmg.sw95x050w10.all.k\endcsname{3}
\expandafter\def\csname res@prev.canmg.sw95x050w10.all.loo\endcsname{9.7}
\expandafter\def\csname res@prev.canmg.sw95x050w10.all.n\endcsname{422}
\expandafter\def\csname res@prev.canmg.sw95x050w10.all.rate\endcsname{0.7}
\expandafter\def\csname res@prev.canmg.sw95x050w20.all.gamma\endcsname{0.07}
\expandafter\def\csname res@prev.canmg.sw95x050w20.all.k\endcsname{5}
\expandafter\def\csname res@prev.canmg.sw95x050w20.all.loo\endcsname{16.3}
\expandafter\def\csname res@prev.canmg.sw95x050w20.all.n\endcsname{422}
\expandafter\def\csname res@prev.canmg.sw95x050w20.all.rate\endcsname{1.2}
\expandafter\def\csname res@prev.canmg.sw95x100w05.all.gamma\endcsname{0.42}
\expandafter\def\csname res@prev.canmg.sw95x100w05.all.k\endcsname{131}
\expandafter\def\csname res@prev.canmg.sw95x100w05.all.loo\endcsname{73.3}
\expandafter\def\csname res@prev.canmg.sw95x100w05.all.n\endcsname{422}
\expandafter\def\csname res@prev.canmg.sw95x100w05.all.rate\endcsname{31.0}
\expandafter\def\csname res@prev.canmg.sw95x100w10.all.gamma\endcsname{0.44}
\expandafter\def\csname res@prev.canmg.sw95x100w10.all.k\endcsname{150}
\expandafter\def\csname res@prev.canmg.sw95x100w10.all.loo\endcsname{80.0}
\expandafter\def\csname res@prev.canmg.sw95x100w10.all.n\endcsname{422}
\expandafter\def\csname res@prev.canmg.sw95x100w10.all.rate\endcsname{35.5}
\expandafter\def\csname res@prev.canmg.sw95x100w20.all.gamma\endcsname{0.46}
\expandafter\def\csname res@prev.canmg.sw95x100w20.all.k\endcsname{176}
\expandafter\def\csname res@prev.canmg.sw95x100w20.all.loo\endcsname{90.0}
\expandafter\def\csname res@prev.canmg.sw95x100w20.all.n\endcsname{422}
\expandafter\def\csname res@prev.canmg.sw95x100w20.all.rate\endcsname{41.7}
\expandafter\def\csname res@prev.canmg.sw95x150w05.all.gamma\endcsname{0.77}
\expandafter\def\csname res@prev.canmg.sw95x150w05.all.k\endcsname{310}
\expandafter\def\csname res@prev.canmg.sw95x150w05.all.loo\endcsname{96.0}
\expandafter\def\csname res@prev.canmg.sw95x150w05.all.n\endcsname{422}
\expandafter\def\csname res@prev.canmg.sw95x150w05.all.rate\endcsname{73.5}
\expandafter\def\csname res@prev.canmg.sw95x150w10.all.gamma\endcsname{0.79}
\expandafter\def\csname res@prev.canmg.sw95x150w10.all.k\endcsname{322}
\expandafter\def\csname res@prev.canmg.sw95x150w10.all.loo\endcsname{97.0}
\expandafter\def\csname res@prev.canmg.sw95x150w10.all.n\endcsname{422}
\expandafter\def\csname res@prev.canmg.sw95x150w10.all.rate\endcsname{76.3}
\expandafter\def\csname res@prev.canmg.sw95x150w20.all.gamma\endcsname{0.79}
\expandafter\def\csname res@prev.canmg.sw95x150w20.all.k\endcsname{332}
\expandafter\def\csname res@prev.canmg.sw95x150w20.all.loo\endcsname{99.0}
\expandafter\def\csname res@prev.canmg.sw95x150w20.all.n\endcsname{422}
\expandafter\def\csname res@prev.canmg.sw95x150w20.all.rate\endcsname{78.7}
\expandafter\def\csname res@prev.cfg.def.all.boot_b\endcsname{2000}
\expandafter\def\csname res@prev.cfg.def.all.floor_pos\endcsname{0.05}
\expandafter\def\csname res@prev.cfg.def.all.floor_rot\endcsname{0.25}
\expandafter\def\csname res@prev.cfg.def.all.qres\endcsname{95}
\expandafter\def\csname res@prev.cfg.def.all.relmm\endcsname{5}
\expandafter\def\csname res@prev.cfg.def.all.runtime_s\endcsname{70}
\expandafter\def\csname res@prev.cfg.def.all.scale_hi\endcsname{1.5}
\expandafter\def\csname res@prev.cfg.def.all.scale_lo\endcsname{0.5}
\expandafter\def\csname res@prev.cfg.def.all.smooth\endcsname{10}
\expandafter\def\csname res@prev.cfg.def.all.w_hi\endcsname{20}
\expandafter\def\csname res@prev.cfg.def.all.w_lo\endcsname{5}
\expandafter\def\csname res@prev.rea.j95.all.cint_med_f\endcsname{1.00}
\expandafter\def\csname res@prev.rea.j95.all.cint_med_s\endcsname{1.00}
\expandafter\def\csname res@prev.rea.j95.all.cons\endcsname{60.2}
\expandafter\def\csname res@prev.rea.j95.all.cons_k\endcsname{148}
\expandafter\def\csname res@prev.rea.j95.all.cons_n\endcsname{246}
\expandafter\def\csname res@prev.rea.j95.all.dhi\endcsname{\ensuremath{+}3.9}
\expandafter\def\csname res@prev.rea.j95.all.dlo\endcsname{\ensuremath{-}8.1}
\expandafter\def\csname res@prev.rea.j95.all.gamma\endcsname{0.97}
\expandafter\def\csname res@prev.rea.j95.all.gamma_hi\endcsname{1.06}
\expandafter\def\csname res@prev.rea.j95.all.gamma_lo\endcsname{0.89}
\expandafter\def\csname res@prev.rea.j95.all.k\endcsname{148}
\expandafter\def\csname res@prev.rea.j95.all.k_rel\endcsname{69}
\expandafter\def\csname res@prev.rea.j95.all.loo\endcsname{71.6}
\expandafter\def\csname res@prev.rea.j95.all.loo_k\endcsname{581}
\expandafter\def\csname res@prev.rea.j95.all.loo_n\endcsname{811}
\expandafter\def\csname res@prev.rea.j95.all.loo_w_hi\endcsname{74.6}
\expandafter\def\csname res@prev.rea.j95.all.loo_w_lo\endcsname{68.4}
\expandafter\def\csname res@prev.rea.j95.all.n\endcsname{212}
\expandafter\def\csname res@prev.rea.j95.all.n_rel\endcsname{85}
\expandafter\def\csname res@prev.rea.j95.all.post_t1\endcsname{87.7}
\expandafter\def\csname res@prev.rea.j95.all.rate\endcsname{69.8}
\expandafter\def\csname res@prev.rea.j95.all.resid_f\endcsname{2.47}
\expandafter\def\csname res@prev.rea.j95.all.resid_rel\endcsname{1.14}
\expandafter\def\csname res@prev.rea.j95.all.resid_s\endcsname{1.20}
\expandafter\def\csname res@prev.rea.j95.all.w_hi\endcsname{75.6}
\expandafter\def\csname res@prev.rea.j95.all.w_lo\endcsname{63.3}
\expandafter\def\csname res@prev.rea.j95rel.all.gamma\endcsname{1.13}
\expandafter\def\csname res@prev.rea.j95rel.all.gamma_hi\endcsname{1.25}
\expandafter\def\csname res@prev.rea.j95rel.all.gamma_lo\endcsname{0.99}
\expandafter\def\csname res@prev.rea.j95rel.all.k\endcsname{69}
\expandafter\def\csname res@prev.rea.j95rel.all.loo\endcsname{71.8}
\expandafter\def\csname res@prev.rea.j95rel.all.loo_k\endcsname{580}
\expandafter\def\csname res@prev.rea.j95rel.all.loo_n\endcsname{808}
\expandafter\def\csname res@prev.rea.j95rel.all.n\endcsname{85}
\expandafter\def\csname res@prev.rea.j95rel.all.rate\endcsname{81.2}
\expandafter\def\csname res@prev.rea.j95rel.all.resid_f\endcsname{1.19}
\expandafter\def\csname res@prev.rea.j95res.all.gamma\endcsname{0.59}
\expandafter\def\csname res@prev.rea.j95res.all.gamma_hi\endcsname{0.66}
\expandafter\def\csname res@prev.rea.j95res.all.gamma_lo\endcsname{0.52}
\expandafter\def\csname res@prev.rea.j95res.all.k\endcsname{116}
\expandafter\def\csname res@prev.rea.j95res.all.k_held\endcsname{34}
\expandafter\def\csname res@prev.rea.j95res.all.k_rel\endcsname{82}
\expandafter\def\csname res@prev.rea.j95res.all.loo\endcsname{93.1}
\expandafter\def\csname res@prev.rea.j95res.all.loo_k\endcsname{755}
\expandafter\def\csname res@prev.rea.j95res.all.loo_n\endcsname{811}
\expandafter\def\csname res@prev.rea.j95res.all.n\endcsname{212}
\expandafter\def\csname res@prev.rea.j95res.all.n_held\endcsname{127}
\expandafter\def\csname res@prev.rea.j95res.all.n_rel\endcsname{85}
\expandafter\def\csname res@prev.rea.j95res.all.rate\endcsname{54.7}
\expandafter\def\csname res@prev.rea.j95win.all.gamma\endcsname{1.02}
\expandafter\def\csname res@prev.rea.j95win.all.gamma_hi\endcsname{1.07}
\expandafter\def\csname res@prev.rea.j95win.all.gamma_lo\endcsname{0.96}
\expandafter\def\csname res@prev.rea.j95win.all.k\endcsname{186}
\expandafter\def\csname res@prev.rea.j95win.all.loo\endcsname{86.3}
\expandafter\def\csname res@prev.rea.j95win.all.loo_k\endcsname{700}
\expandafter\def\csname res@prev.rea.j95win.all.loo_n\endcsname{811}
\expandafter\def\csname res@prev.rea.j95win.all.n\endcsname{212}
\expandafter\def\csname res@prev.rea.j95win.all.rate\endcsname{87.7}
\expandafter\def\csname res@prev.rea.j95x050w05.all.gamma\endcsname{0.38}
\expandafter\def\csname res@prev.rea.j95x050w05.all.k\endcsname{1}
\expandafter\def\csname res@prev.rea.j95x050w05.all.loo\endcsname{1.2}
\expandafter\def\csname res@prev.rea.j95x050w05.all.n\endcsname{212}
\expandafter\def\csname res@prev.rea.j95x050w05.all.rate\endcsname{0.5}
\expandafter\def\csname res@prev.rea.j95x050w10.all.gamma\endcsname{0.38}
\expandafter\def\csname res@prev.rea.j95x050w10.all.k\endcsname{1}
\expandafter\def\csname res@prev.rea.j95x050w10.all.loo\endcsname{1.2}
\expandafter\def\csname res@prev.rea.j95x050w10.all.n\endcsname{212}
\expandafter\def\csname res@prev.rea.j95x050w10.all.rate\endcsname{0.5}
\expandafter\def\csname res@prev.rea.j95x050w20.all.gamma\endcsname{0.21}
\expandafter\def\csname res@prev.rea.j95x050w20.all.k\endcsname{1}
\expandafter\def\csname res@prev.rea.j95x050w20.all.loo\endcsname{2.2}
\expandafter\def\csname res@prev.rea.j95x050w20.all.n\endcsname{212}
\expandafter\def\csname res@prev.rea.j95x050w20.all.rate\endcsname{0.5}
\expandafter\def\csname res@prev.rea.j95x100w05.all.gamma\endcsname{0.98}
\expandafter\def\csname res@prev.rea.j95x100w05.all.k\endcsname{145}
\expandafter\def\csname res@prev.rea.j95x100w05.all.loo\endcsname{69.9}
\expandafter\def\csname res@prev.rea.j95x100w05.all.n\endcsname{212}
\expandafter\def\csname res@prev.rea.j95x100w05.all.rate\endcsname{68.4}
\expandafter\def\csname res@prev.rea.j95x100w10.all.gamma\endcsname{0.97}
\expandafter\def\csname res@prev.rea.j95x100w10.all.k\endcsname{148}
\expandafter\def\csname res@prev.rea.j95x100w10.all.loo\endcsname{71.6}
\expandafter\def\csname res@prev.rea.j95x100w10.all.n\endcsname{212}
\expandafter\def\csname res@prev.rea.j95x100w10.all.rate\endcsname{69.8}
\expandafter\def\csname res@prev.rea.j95x100w20.all.gamma\endcsname{0.95}
\expandafter\def\csname res@prev.rea.j95x100w20.all.k\endcsname{154}
\expandafter\def\csname res@prev.rea.j95x100w20.all.loo\endcsname{76.6}
\expandafter\def\csname res@prev.rea.j95x100w20.all.n\endcsname{212}
\expandafter\def\csname res@prev.rea.j95x100w20.all.rate\endcsname{72.6}
\expandafter\def\csname res@prev.rea.j95x150w05.all.gamma\endcsname{0.99}
\expandafter\def\csname res@prev.rea.j95x150w05.all.k\endcsname{199}
\expandafter\def\csname res@prev.rea.j95x150w05.all.loo\endcsname{94.7}
\expandafter\def\csname res@prev.rea.j95x150w05.all.n\endcsname{212}
\expandafter\def\csname res@prev.rea.j95x150w05.all.rate\endcsname{93.9}
\expandafter\def\csname res@prev.rea.j95x150w10.all.gamma\endcsname{1.00}
\expandafter\def\csname res@prev.rea.j95x150w10.all.k\endcsname{202}
\expandafter\def\csname res@prev.rea.j95x150w10.all.loo\endcsname{95.1}
\expandafter\def\csname res@prev.rea.j95x150w10.all.n\endcsname{212}
\expandafter\def\csname res@prev.rea.j95x150w10.all.rate\endcsname{95.3}
\expandafter\def\csname res@prev.rea.j95x150w20.all.gamma\endcsname{1.00}
\expandafter\def\csname res@prev.rea.j95x150w20.all.k\endcsname{203}
\expandafter\def\csname res@prev.rea.j95x150w20.all.loo\endcsname{95.7}
\expandafter\def\csname res@prev.rea.j95x150w20.all.n\endcsname{212}
\expandafter\def\csname res@prev.rea.j95x150w20.all.rate\endcsname{95.8}
\expandafter\def\csname res@prev.rea.meta.all.excl_nopick\endcsname{5}
\expandafter\def\csname res@prev.rea.meta.all.excl_pickfail\endcsname{1}
\expandafter\def\csname res@prev.rea.meta.all.excl_retry\endcsname{28}
\expandafter\def\csname res@prev.rea.meta.all.flips\endcsname{528}
\expandafter\def\csname res@prev.rea.meta.all.fps\endcsname{30}
\expandafter\def\csname res@prev.rea.meta.all.grasp_x\endcsname{28.9}
\expandafter\def\csname res@prev.rea.meta.all.grasp_y\endcsname{26.3}
\expandafter\def\csname res@prev.rea.meta.all.nexcl\endcsname{34}
\expandafter\def\csname res@prev.rea.meta.all.nexcl_s\endcsname{106}
\expandafter\def\csname res@prev.rea.meta.all.nfail\endcsname{212}
\expandafter\def\csname res@prev.rea.meta.all.nfail_all\endcsname{246}
\expandafter\def\csname res@prev.rea.meta.all.nn_max\endcsname{10.8}
\expandafter\def\csname res@prev.rea.meta.all.nn_min\endcsname{3.7}
\expandafter\def\csname res@prev.rea.meta.all.norel\endcsname{127}
\expandafter\def\csname res@prev.rea.meta.all.nrec\endcsname{83}
\expandafter\def\csname res@prev.rea.meta.all.nsucc\endcsname{811}
\expandafter\def\csname res@prev.rea.meta.all.ntask\endcsname{17}
\expandafter\def\csname res@prev.rea.meta.all.regmm\endcsname{11.2}
\expandafter\def\csname res@prev.rea.meta.all.rel\endcsname{85}
\expandafter\def\csname res@prev.rea.meta.all.rel_x\endcsname{1.9}
\expandafter\def\csname res@prev.rea.meta.all.rel_y\endcsname{1.8}
\expandafter\def\csname res@prev.rea.meta.all.rev\endcsname{37d242d}
\expandafter\def\csname res@prev.rea.meta.all.seg_fail\endcsname{515}
\expandafter\def\csname res@prev.rea.meta.all.seg_total\endcsname{4546}
\expandafter\def\csname res@prev.rea.meta.all.tol_max\endcsname{74}
\expandafter\def\csname res@prev.rea.meta.all.tol_min\endcsname{43}
\expandafter\def\csname res@prev.rea.meta.all.tudata_sha\endcsname{609c665f}
\expandafter\def\csname res@prev.rea.sw95.all.cint_med_f\endcsname{1.00}
\expandafter\def\csname res@prev.rea.sw95.all.cint_med_s\endcsname{1.00}
\expandafter\def\csname res@prev.rea.sw95.all.cons\endcsname{59.8}
\expandafter\def\csname res@prev.rea.sw95.all.cons_k\endcsname{147}
\expandafter\def\csname res@prev.rea.sw95.all.cons_n\endcsname{246}
\expandafter\def\csname res@prev.rea.sw95.all.dhi\endcsname{\ensuremath{+}2.3}
\expandafter\def\csname res@prev.rea.sw95.all.dlo\endcsname{\ensuremath{-}8.8}
\expandafter\def\csname res@prev.rea.sw95.all.gamma\endcsname{0.96}
\expandafter\def\csname res@prev.rea.sw95.all.gamma_hi\endcsname{1.03}
\expandafter\def\csname res@prev.rea.sw95.all.gamma_lo\endcsname{0.88}
\expandafter\def\csname res@prev.rea.sw95.all.k\endcsname{147}
\expandafter\def\csname res@prev.rea.sw95.all.k_rel\endcsname{71}
\expandafter\def\csname res@prev.rea.sw95.all.loo\endcsname{72.4}
\expandafter\def\csname res@prev.rea.sw95.all.loo_k\endcsname{587}
\expandafter\def\csname res@prev.rea.sw95.all.loo_n\endcsname{811}
\expandafter\def\csname res@prev.rea.sw95.all.loo_w_hi\endcsname{75.3}
\expandafter\def\csname res@prev.rea.sw95.all.loo_w_lo\endcsname{69.2}
\expandafter\def\csname res@prev.rea.sw95.all.n\endcsname{212}
\expandafter\def\csname res@prev.rea.sw95.all.n_rel\endcsname{85}
\expandafter\def\csname res@prev.rea.sw95.all.post_t1\endcsname{87.7}
\expandafter\def\csname res@prev.rea.sw95.all.rate\endcsname{69.3}
\expandafter\def\csname res@prev.rea.sw95.all.resid_f\endcsname{2.47}
\expandafter\def\csname res@prev.rea.sw95.all.resid_rel\endcsname{1.14}
\expandafter\def\csname res@prev.rea.sw95.all.resid_s\endcsname{1.20}
\expandafter\def\csname res@prev.rea.sw95.all.w_hi\endcsname{75.2}
\expandafter\def\csname res@prev.rea.sw95.all.w_lo\endcsname{62.8}
\expandafter\def\csname res@prev.rea.sw95rel.all.gamma\endcsname{1.16}
\expandafter\def\csname res@prev.rea.sw95rel.all.gamma_hi\endcsname{1.29}
\expandafter\def\csname res@prev.rea.sw95rel.all.gamma_lo\endcsname{1.03}
\expandafter\def\csname res@prev.rea.sw95rel.all.k\endcsname{71}
\expandafter\def\csname res@prev.rea.sw95rel.all.loo\endcsname{72.0}
\expandafter\def\csname res@prev.rea.sw95rel.all.loo_k\endcsname{582}
\expandafter\def\csname res@prev.rea.sw95rel.all.loo_n\endcsname{808}
\expandafter\def\csname res@prev.rea.sw95rel.all.n\endcsname{85}
\expandafter\def\csname res@prev.rea.sw95rel.all.rate\endcsname{83.5}
\expandafter\def\csname res@prev.rea.sw95rel.all.resid_f\endcsname{1.19}
\expandafter\def\csname res@prev.rea.sw95res.all.gamma\endcsname{0.59}
\expandafter\def\csname res@prev.rea.sw95res.all.gamma_hi\endcsname{0.66}
\expandafter\def\csname res@prev.rea.sw95res.all.gamma_lo\endcsname{0.52}
\expandafter\def\csname res@prev.rea.sw95res.all.k\endcsname{116}
\expandafter\def\csname res@prev.rea.sw95res.all.k_held\endcsname{34}
\expandafter\def\csname res@prev.rea.sw95res.all.k_rel\endcsname{82}
\expandafter\def\csname res@prev.rea.sw95res.all.loo\endcsname{93.1}
\expandafter\def\csname res@prev.rea.sw95res.all.loo_k\endcsname{755}
\expandafter\def\csname res@prev.rea.sw95res.all.loo_n\endcsname{811}
\expandafter\def\csname res@prev.rea.sw95res.all.n\endcsname{212}
\expandafter\def\csname res@prev.rea.sw95res.all.n_held\endcsname{127}
\expandafter\def\csname res@prev.rea.sw95res.all.n_rel\endcsname{85}
\expandafter\def\csname res@prev.rea.sw95res.all.rate\endcsname{54.7}
\expandafter\def\csname res@prev.rea.sw95win.all.gamma\endcsname{1.05}
\expandafter\def\csname res@prev.rea.sw95win.all.gamma_hi\endcsname{1.11}
\expandafter\def\csname res@prev.rea.sw95win.all.gamma_lo\endcsname{0.99}
\expandafter\def\csname res@prev.rea.sw95win.all.k\endcsname{186}
\expandafter\def\csname res@prev.rea.sw95win.all.loo\endcsname{83.5}
\expandafter\def\csname res@prev.rea.sw95win.all.loo_k\endcsname{677}
\expandafter\def\csname res@prev.rea.sw95win.all.loo_n\endcsname{811}
\expandafter\def\csname res@prev.rea.sw95win.all.n\endcsname{212}
\expandafter\def\csname res@prev.rea.sw95win.all.rate\endcsname{87.7}
\expandafter\def\csname res@prev.rea.sw95x050w05.all.gamma\endcsname{0.28}
\expandafter\def\csname res@prev.rea.sw95x050w05.all.k\endcsname{2}
\expandafter\def\csname res@prev.rea.sw95x050w05.all.loo\endcsname{3.3}
\expandafter\def\csname res@prev.rea.sw95x050w05.all.n\endcsname{212}
\expandafter\def\csname res@prev.rea.sw95x050w05.all.rate\endcsname{0.9}
\expandafter\def\csname res@prev.rea.sw95x050w10.all.gamma\endcsname{0.22}
\expandafter\def\csname res@prev.rea.sw95x050w10.all.k\endcsname{2}
\expandafter\def\csname res@prev.rea.sw95x050w10.all.loo\endcsname{4.3}
\expandafter\def\csname res@prev.rea.sw95x050w10.all.n\endcsname{212}
\expandafter\def\csname res@prev.rea.sw95x050w10.all.rate\endcsname{0.9}
\expandafter\def\csname res@prev.rea.sw95x050w20.all.gamma\endcsname{0.49}
\expandafter\def\csname res@prev.rea.sw95x050w20.all.k\endcsname{6}
\expandafter\def\csname res@prev.rea.sw95x050w20.all.loo\endcsname{5.8}
\expandafter\def\csname res@prev.rea.sw95x050w20.all.n\endcsname{212}
\expandafter\def\csname res@prev.rea.sw95x050w20.all.rate\endcsname{2.8}
\expandafter\def\csname res@prev.rea.sw95x100w05.all.gamma\endcsname{0.94}
\expandafter\def\csname res@prev.rea.sw95x100w05.all.k\endcsname{138}
\expandafter\def\csname res@prev.rea.sw95x100w05.all.loo\endcsname{69.1}
\expandafter\def\csname res@prev.rea.sw95x100w05.all.n\endcsname{212}
\expandafter\def\csname res@prev.rea.sw95x100w05.all.rate\endcsname{65.1}
\expandafter\def\csname res@prev.rea.sw95x100w10.all.gamma\endcsname{0.96}
\expandafter\def\csname res@prev.rea.sw95x100w10.all.k\endcsname{147}
\expandafter\def\csname res@prev.rea.sw95x100w10.all.loo\endcsname{72.4}
\expandafter\def\csname res@prev.rea.sw95x100w10.all.n\endcsname{212}
\expandafter\def\csname res@prev.rea.sw95x100w10.all.rate\endcsname{69.3}
\expandafter\def\csname res@prev.rea.sw95x100w20.all.gamma\endcsname{0.90}
\expandafter\def\csname res@prev.rea.sw95x100w20.all.k\endcsname{152}
\expandafter\def\csname res@prev.rea.sw95x100w20.all.loo\endcsname{79.4}
\expandafter\def\csname res@prev.rea.sw95x100w20.all.n\endcsname{212}
\expandafter\def\csname res@prev.rea.sw95x100w20.all.rate\endcsname{71.7}
\expandafter\def\csname res@prev.rea.sw95x150w05.all.gamma\endcsname{0.90}
\expandafter\def\csname res@prev.rea.sw95x150w05.all.k\endcsname{179}
\expandafter\def\csname res@prev.rea.sw95x150w05.all.loo\endcsname{93.6}
\expandafter\def\csname res@prev.rea.sw95x150w05.all.n\endcsname{212}
\expandafter\def\csname res@prev.rea.sw95x150w05.all.rate\endcsname{84.4}
\expandafter\def\csname res@prev.rea.sw95x150w10.all.gamma\endcsname{0.90}
\expandafter\def\csname res@prev.rea.sw95x150w10.all.k\endcsname{179}
\expandafter\def\csname res@prev.rea.sw95x150w10.all.loo\endcsname{94.3}
\expandafter\def\csname res@prev.rea.sw95x150w10.all.n\endcsname{212}
\expandafter\def\csname res@prev.rea.sw95x150w10.all.rate\endcsname{84.4}
\expandafter\def\csname res@prev.rea.sw95x150w20.all.gamma\endcsname{0.90}
\expandafter\def\csname res@prev.rea.sw95x150w20.all.k\endcsname{183}
\expandafter\def\csname res@prev.rea.sw95x150w20.all.loo\endcsname{95.4}
\expandafter\def\csname res@prev.rea.sw95x150w20.all.n\endcsname{212}
\expandafter\def\csname res@prev.rea.sw95x150w20.all.rate\endcsname{86.3}
\expandafter\def\csname res@prev.toss.j95.all.cint_med_f\endcsname{0.60}
\expandafter\def\csname res@prev.toss.j95.all.cint_med_s\endcsname{1.00}
\expandafter\def\csname res@prev.toss.j95.all.gamma\endcsname{0.74}
\expandafter\def\csname res@prev.toss.j95.all.gamma_hi\endcsname{0.89}
\expandafter\def\csname res@prev.toss.j95.all.gamma_lo\endcsname{0.59}
\expandafter\def\csname res@prev.toss.j95.all.k\endcsname{56}
\expandafter\def\csname res@prev.toss.j95.all.loo\endcsname{76.0}
\expandafter\def\csname res@prev.toss.j95.all.loo_k\endcsname{76}
\expandafter\def\csname res@prev.toss.j95.all.loo_n\endcsname{100}
\expandafter\def\csname res@prev.toss.j95.all.loo_w_hi\endcsname{83.3}
\expandafter\def\csname res@prev.toss.j95.all.loo_w_lo\endcsname{66.8}
\expandafter\def\csname res@prev.toss.j95.all.n\endcsname{100}
\expandafter\def\csname res@prev.toss.j95.all.post_t1\endcsname{85.0}
\expandafter\def\csname res@prev.toss.j95.all.rate\endcsname{56.0}
\expandafter\def\csname res@prev.toss.j95.all.resid_f\endcsname{62.38}
\expandafter\def\csname res@prev.toss.j95.all.resid_s\endcsname{4.22}
\expandafter\def\csname res@prev.toss.j95.all.w_hi\endcsname{65.3}
\expandafter\def\csname res@prev.toss.j95.all.w_lo\endcsname{46.2}
\expandafter\def\csname res@prev.toss.j95res.all.gamma\endcsname{0.00}
\expandafter\def\csname res@prev.toss.j95res.all.gamma_hi\endcsname{0.00}
\expandafter\def\csname res@prev.toss.j95res.all.gamma_lo\endcsname{0.00}
\expandafter\def\csname res@prev.toss.j95res.all.k\endcsname{0}
\expandafter\def\csname res@prev.toss.j95res.all.loo\endcsname{94.0}
\expandafter\def\csname res@prev.toss.j95res.all.loo_k\endcsname{94}
\expandafter\def\csname res@prev.toss.j95res.all.loo_n\endcsname{100}
\expandafter\def\csname res@prev.toss.j95res.all.n\endcsname{100}
\expandafter\def\csname res@prev.toss.j95res.all.rate\endcsname{0.0}
\expandafter\def\csname res@prev.toss.j95win.all.gamma\endcsname{1.08}
\expandafter\def\csname res@prev.toss.j95win.all.gamma_hi\endcsname{1.23}
\expandafter\def\csname res@prev.toss.j95win.all.gamma_lo\endcsname{0.95}
\expandafter\def\csname res@prev.toss.j95win.all.k\endcsname{85}
\expandafter\def\csname res@prev.toss.j95win.all.loo\endcsname{79.0}
\expandafter\def\csname res@prev.toss.j95win.all.loo_k\endcsname{79}
\expandafter\def\csname res@prev.toss.j95win.all.loo_n\endcsname{100}
\expandafter\def\csname res@prev.toss.j95win.all.n\endcsname{100}
\expandafter\def\csname res@prev.toss.j95win.all.rate\endcsname{85.0}
\expandafter\def\csname res@prev.toss.j95x050w05.all.gamma\endcsname{1.00}
\expandafter\def\csname res@prev.toss.j95x050w05.all.k\endcsname{1}
\expandafter\def\csname res@prev.toss.j95x050w05.all.loo\endcsname{1.0}
\expandafter\def\csname res@prev.toss.j95x050w05.all.n\endcsname{100}
\expandafter\def\csname res@prev.toss.j95x050w05.all.rate\endcsname{1.0}
\expandafter\def\csname res@prev.toss.j95x050w10.all.gamma\endcsname{1.00}
\expandafter\def\csname res@prev.toss.j95x050w10.all.k\endcsname{1}
\expandafter\def\csname res@prev.toss.j95x050w10.all.loo\endcsname{1.0}
\expandafter\def\csname res@prev.toss.j95x050w10.all.n\endcsname{100}
\expandafter\def\csname res@prev.toss.j95x050w10.all.rate\endcsname{1.0}
\expandafter\def\csname res@prev.toss.j95x050w20.all.gamma\endcsname{0.25}
\expandafter\def\csname res@prev.toss.j95x050w20.all.k\endcsname{1}
\expandafter\def\csname res@prev.toss.j95x050w20.all.loo\endcsname{4.0}
\expandafter\def\csname res@prev.toss.j95x050w20.all.n\endcsname{100}
\expandafter\def\csname res@prev.toss.j95x050w20.all.rate\endcsname{1.0}
\expandafter\def\csname res@prev.toss.j95x100w05.all.gamma\endcsname{0.72}
\expandafter\def\csname res@prev.toss.j95x100w05.all.k\endcsname{54}
\expandafter\def\csname res@prev.toss.j95x100w05.all.loo\endcsname{75.0}
\expandafter\def\csname res@prev.toss.j95x100w05.all.n\endcsname{100}
\expandafter\def\csname res@prev.toss.j95x100w05.all.rate\endcsname{54.0}
\expandafter\def\csname res@prev.toss.j95x100w10.all.gamma\endcsname{0.74}
\expandafter\def\csname res@prev.toss.j95x100w10.all.k\endcsname{56}
\expandafter\def\csname res@prev.toss.j95x100w10.all.loo\endcsname{76.0}
\expandafter\def\csname res@prev.toss.j95x100w10.all.n\endcsname{100}
\expandafter\def\csname res@prev.toss.j95x100w10.all.rate\endcsname{56.0}
\expandafter\def\csname res@prev.toss.j95x100w20.all.gamma\endcsname{0.75}
\expandafter\def\csname res@prev.toss.j95x100w20.all.k\endcsname{58}
\expandafter\def\csname res@prev.toss.j95x100w20.all.loo\endcsname{77.0}
\expandafter\def\csname res@prev.toss.j95x100w20.all.n\endcsname{100}
\expandafter\def\csname res@prev.toss.j95x100w20.all.rate\endcsname{58.0}
\expandafter\def\csname res@prev.toss.j95x150w05.all.gamma\endcsname{0.94}
\expandafter\def\csname res@prev.toss.j95x150w05.all.k\endcsname{92}
\expandafter\def\csname res@prev.toss.j95x150w05.all.loo\endcsname{98.0}
\expandafter\def\csname res@prev.toss.j95x150w05.all.n\endcsname{100}
\expandafter\def\csname res@prev.toss.j95x150w05.all.rate\endcsname{92.0}
\expandafter\def\csname res@prev.toss.j95x150w10.all.gamma\endcsname{0.94}
\expandafter\def\csname res@prev.toss.j95x150w10.all.k\endcsname{92}
\expandafter\def\csname res@prev.toss.j95x150w10.all.loo\endcsname{98.0}
\expandafter\def\csname res@prev.toss.j95x150w10.all.n\endcsname{100}
\expandafter\def\csname res@prev.toss.j95x150w10.all.rate\endcsname{92.0}
\expandafter\def\csname res@prev.toss.j95x150w20.all.gamma\endcsname{0.94}
\expandafter\def\csname res@prev.toss.j95x150w20.all.k\endcsname{93}
\expandafter\def\csname res@prev.toss.j95x150w20.all.loo\endcsname{99.0}
\expandafter\def\csname res@prev.toss.j95x150w20.all.n\endcsname{100}
\expandafter\def\csname res@prev.toss.j95x150w20.all.rate\endcsname{93.0}
\expandafter\def\csname res@prev.toss.meta.all.approach\endcsname{54.2}
\expandafter\def\csname res@prev.toss.meta.all.n\endcsname{100}
\expandafter\def\csname res@prev.toss.meta.all.ntask\endcsname{1}
\expandafter\def\csname res@prev.toss.meta.all.sha\endcsname{5ad06c35}
\expandafter\def\csname res@prev.toss.sw95.all.cint_med_f\endcsname{0.57}
\expandafter\def\csname res@prev.toss.sw95.all.cint_med_s\endcsname{1.00}
\expandafter\def\csname res@prev.toss.sw95.all.gamma\endcsname{0.37}
\expandafter\def\csname res@prev.toss.sw95.all.gamma_hi\endcsname{0.50}
\expandafter\def\csname res@prev.toss.sw95.all.gamma_lo\endcsname{0.25}
\expandafter\def\csname res@prev.toss.sw95.all.k\endcsname{28}
\expandafter\def\csname res@prev.toss.sw95.all.loo\endcsname{76.0}
\expandafter\def\csname res@prev.toss.sw95.all.loo_k\endcsname{76}
\expandafter\def\csname res@prev.toss.sw95.all.loo_n\endcsname{100}
\expandafter\def\csname res@prev.toss.sw95.all.loo_w_hi\endcsname{83.3}
\expandafter\def\csname res@prev.toss.sw95.all.loo_w_lo\endcsname{66.8}
\expandafter\def\csname res@prev.toss.sw95.all.n\endcsname{100}
\expandafter\def\csname res@prev.toss.sw95.all.post_t1\endcsname{64.0}
\expandafter\def\csname res@prev.toss.sw95.all.rate\endcsname{28.0}
\expandafter\def\csname res@prev.toss.sw95.all.resid_f\endcsname{62.38}
\expandafter\def\csname res@prev.toss.sw95.all.resid_s\endcsname{4.22}
\expandafter\def\csname res@prev.toss.sw95.all.w_hi\endcsname{37.5}
\expandafter\def\csname res@prev.toss.sw95.all.w_lo\endcsname{20.1}
\expandafter\def\csname res@prev.toss.sw95res.all.gamma\endcsname{0.00}
\expandafter\def\csname res@prev.toss.sw95res.all.gamma_hi\endcsname{0.00}
\expandafter\def\csname res@prev.toss.sw95res.all.gamma_lo\endcsname{0.00}
\expandafter\def\csname res@prev.toss.sw95res.all.k\endcsname{0}
\expandafter\def\csname res@prev.toss.sw95res.all.loo\endcsname{94.0}
\expandafter\def\csname res@prev.toss.sw95res.all.loo_k\endcsname{94}
\expandafter\def\csname res@prev.toss.sw95res.all.loo_n\endcsname{100}
\expandafter\def\csname res@prev.toss.sw95res.all.n\endcsname{100}
\expandafter\def\csname res@prev.toss.sw95res.all.rate\endcsname{0.0}
\expandafter\def\csname res@prev.toss.sw95win.all.gamma\endcsname{0.80}
\expandafter\def\csname res@prev.toss.sw95win.all.gamma_hi\endcsname{0.95}
\expandafter\def\csname res@prev.toss.sw95win.all.gamma_lo\endcsname{0.67}
\expandafter\def\csname res@prev.toss.sw95win.all.k\endcsname{64}
\expandafter\def\csname res@prev.toss.sw95win.all.loo\endcsname{80.0}
\expandafter\def\csname res@prev.toss.sw95win.all.loo_k\endcsname{80}
\expandafter\def\csname res@prev.toss.sw95win.all.loo_n\endcsname{100}
\expandafter\def\csname res@prev.toss.sw95win.all.n\endcsname{100}
\expandafter\def\csname res@prev.toss.sw95win.all.rate\endcsname{64.0}
\expandafter\def\csname res@prev.toss.sw95x050w05.all.gamma\endcsname{0.00}
\expandafter\def\csname res@prev.toss.sw95x050w05.all.k\endcsname{0}
\expandafter\def\csname res@prev.toss.sw95x050w05.all.loo\endcsname{1.0}
\expandafter\def\csname res@prev.toss.sw95x050w05.all.n\endcsname{100}
\expandafter\def\csname res@prev.toss.sw95x050w05.all.rate\endcsname{0.0}
\expandafter\def\csname res@prev.toss.sw95x050w10.all.gamma\endcsname{0.00}
\expandafter\def\csname res@prev.toss.sw95x050w10.all.k\endcsname{0}
\expandafter\def\csname res@prev.toss.sw95x050w10.all.loo\endcsname{1.0}
\expandafter\def\csname res@prev.toss.sw95x050w10.all.n\endcsname{100}
\expandafter\def\csname res@prev.toss.sw95x050w10.all.rate\endcsname{0.0}
\expandafter\def\csname res@prev.toss.sw95x050w20.all.gamma\endcsname{0.00}
\expandafter\def\csname res@prev.toss.sw95x050w20.all.k\endcsname{0}
\expandafter\def\csname res@prev.toss.sw95x050w20.all.loo\endcsname{3.0}
\expandafter\def\csname res@prev.toss.sw95x050w20.all.n\endcsname{100}
\expandafter\def\csname res@prev.toss.sw95x050w20.all.rate\endcsname{0.0}
\expandafter\def\csname res@prev.toss.sw95x100w05.all.gamma\endcsname{0.37}
\expandafter\def\csname res@prev.toss.sw95x100w05.all.k\endcsname{26}
\expandafter\def\csname res@prev.toss.sw95x100w05.all.loo\endcsname{71.0}
\expandafter\def\csname res@prev.toss.sw95x100w05.all.n\endcsname{100}
\expandafter\def\csname res@prev.toss.sw95x100w05.all.rate\endcsname{26.0}
\expandafter\def\csname res@prev.toss.sw95x100w10.all.gamma\endcsname{0.37}
\expandafter\def\csname res@prev.toss.sw95x100w10.all.k\endcsname{28}
\expandafter\def\csname res@prev.toss.sw95x100w10.all.loo\endcsname{76.0}
\expandafter\def\csname res@prev.toss.sw95x100w10.all.n\endcsname{100}
\expandafter\def\csname res@prev.toss.sw95x100w10.all.rate\endcsname{28.0}
\expandafter\def\csname res@prev.toss.sw95x100w20.all.gamma\endcsname{0.39}
\expandafter\def\csname res@prev.toss.sw95x100w20.all.k\endcsname{31}
\expandafter\def\csname res@prev.toss.sw95x100w20.all.loo\endcsname{79.0}
\expandafter\def\csname res@prev.toss.sw95x100w20.all.n\endcsname{100}
\expandafter\def\csname res@prev.toss.sw95x100w20.all.rate\endcsname{31.0}
\expandafter\def\csname res@prev.toss.sw95x150w05.all.gamma\endcsname{0.80}
\expandafter\def\csname res@prev.toss.sw95x150w05.all.k\endcsname{77}
\expandafter\def\csname res@prev.toss.sw95x150w05.all.loo\endcsname{96.0}
\expandafter\def\csname res@prev.toss.sw95x150w05.all.n\endcsname{100}
\expandafter\def\csname res@prev.toss.sw95x150w05.all.rate\endcsname{77.0}
\expandafter\def\csname res@prev.toss.sw95x150w10.all.gamma\endcsname{0.84}
\expandafter\def\csname res@prev.toss.sw95x150w10.all.k\endcsname{81}
\expandafter\def\csname res@prev.toss.sw95x150w10.all.loo\endcsname{97.0}
\expandafter\def\csname res@prev.toss.sw95x150w10.all.n\endcsname{100}
\expandafter\def\csname res@prev.toss.sw95x150w10.all.rate\endcsname{81.0}
\expandafter\def\csname res@prev.toss.sw95x150w20.all.gamma\endcsname{0.91}
\expandafter\def\csname res@prev.toss.sw95x150w20.all.k\endcsname{89}
\expandafter\def\csname res@prev.toss.sw95x150w20.all.loo\endcsname{98.0}
\expandafter\def\csname res@prev.toss.sw95x150w20.all.n\endcsname{100}
\expandafter\def\csname res@prev.toss.sw95x150w20.all.rate\endcsname{89.0}
\expandafter\def\csname res@prev.wrongtgt.j95.all.cint_med_f\endcsname{0.21}
\expandafter\def\csname res@prev.wrongtgt.j95.all.cint_med_s\endcsname{1.00}
\expandafter\def\csname res@prev.wrongtgt.j95.all.gamma\endcsname{0.47}
\expandafter\def\csname res@prev.wrongtgt.j95.all.gamma_hi\endcsname{0.52}
\expandafter\def\csname res@prev.wrongtgt.j95.all.gamma_lo\endcsname{0.43}
\expandafter\def\csname res@prev.wrongtgt.j95.all.k\endcsname{276}
\expandafter\def\csname res@prev.wrongtgt.j95.all.loo\endcsname{71.6}
\expandafter\def\csname res@prev.wrongtgt.j95.all.loo_k\endcsname{581}
\expandafter\def\csname res@prev.wrongtgt.j95.all.loo_n\endcsname{811}
\expandafter\def\csname res@prev.wrongtgt.j95.all.loo_w_hi\endcsname{74.6}
\expandafter\def\csname res@prev.wrongtgt.j95.all.loo_w_lo\endcsname{68.4}
\expandafter\def\csname res@prev.wrongtgt.j95.all.n\endcsname{813}
\expandafter\def\csname res@prev.wrongtgt.j95.all.post_t1\endcsname{49.3}
\expandafter\def\csname res@prev.wrongtgt.j95.all.rate\endcsname{33.9}
\expandafter\def\csname res@prev.wrongtgt.j95.all.resid_f\endcsname{7.80}
\expandafter\def\csname res@prev.wrongtgt.j95.all.resid_s\endcsname{1.20}
\expandafter\def\csname res@prev.wrongtgt.j95.all.w_hi\endcsname{37.3}
\expandafter\def\csname res@prev.wrongtgt.j95.all.w_lo\endcsname{30.8}
\expandafter\def\csname res@prev.wrongtgt.j95res.all.gamma\endcsname{0.09}
\expandafter\def\csname res@prev.wrongtgt.j95res.all.gamma_hi\endcsname{0.10}
\expandafter\def\csname res@prev.wrongtgt.j95res.all.gamma_lo\endcsname{0.07}
\expandafter\def\csname res@prev.wrongtgt.j95res.all.k\endcsname{66}
\expandafter\def\csname res@prev.wrongtgt.j95res.all.loo\endcsname{93.1}
\expandafter\def\csname res@prev.wrongtgt.j95res.all.loo_k\endcsname{755}
\expandafter\def\csname res@prev.wrongtgt.j95res.all.loo_n\endcsname{811}
\expandafter\def\csname res@prev.wrongtgt.j95res.all.n\endcsname{813}
\expandafter\def\csname res@prev.wrongtgt.j95res.all.rate\endcsname{8.1}
\expandafter\def\csname res@prev.wrongtgt.j95win.all.gamma\endcsname{0.57}
\expandafter\def\csname res@prev.wrongtgt.j95win.all.gamma_hi\endcsname{0.61}
\expandafter\def\csname res@prev.wrongtgt.j95win.all.gamma_lo\endcsname{0.53}
\expandafter\def\csname res@prev.wrongtgt.j95win.all.k\endcsname{401}
\expandafter\def\csname res@prev.wrongtgt.j95win.all.loo\endcsname{86.3}
\expandafter\def\csname res@prev.wrongtgt.j95win.all.loo_k\endcsname{700}
\expandafter\def\csname res@prev.wrongtgt.j95win.all.loo_n\endcsname{811}
\expandafter\def\csname res@prev.wrongtgt.j95win.all.n\endcsname{813}
\expandafter\def\csname res@prev.wrongtgt.j95win.all.rate\endcsname{49.3}
\expandafter\def\csname res@prev.wrongtgt.j95x050w05.all.gamma\endcsname{0.00}
\expandafter\def\csname res@prev.wrongtgt.j95x050w05.all.k\endcsname{0}
\expandafter\def\csname res@prev.wrongtgt.j95x050w05.all.loo\endcsname{1.2}
\expandafter\def\csname res@prev.wrongtgt.j95x050w05.all.n\endcsname{813}
\expandafter\def\csname res@prev.wrongtgt.j95x050w05.all.rate\endcsname{0.0}
\expandafter\def\csname res@prev.wrongtgt.j95x050w10.all.gamma\endcsname{0.00}
\expandafter\def\csname res@prev.wrongtgt.j95x050w10.all.k\endcsname{0}
\expandafter\def\csname res@prev.wrongtgt.j95x050w10.all.loo\endcsname{1.2}
\expandafter\def\csname res@prev.wrongtgt.j95x050w10.all.n\endcsname{813}
\expandafter\def\csname res@prev.wrongtgt.j95x050w10.all.rate\endcsname{0.0}
\expandafter\def\csname res@prev.wrongtgt.j95x050w20.all.gamma\endcsname{0.06}
\expandafter\def\csname res@prev.wrongtgt.j95x050w20.all.k\endcsname{1}
\expandafter\def\csname res@prev.wrongtgt.j95x050w20.all.loo\endcsname{2.2}
\expandafter\def\csname res@prev.wrongtgt.j95x050w20.all.n\endcsname{813}
\expandafter\def\csname res@prev.wrongtgt.j95x050w20.all.rate\endcsname{0.1}
\expandafter\def\csname res@prev.wrongtgt.j95x100w05.all.gamma\endcsname{0.46}
\expandafter\def\csname res@prev.wrongtgt.j95x100w05.all.k\endcsname{259}
\expandafter\def\csname res@prev.wrongtgt.j95x100w05.all.loo\endcsname{69.9}
\expandafter\def\csname res@prev.wrongtgt.j95x100w05.all.n\endcsname{813}
\expandafter\def\csname res@prev.wrongtgt.j95x100w05.all.rate\endcsname{31.9}
\expandafter\def\csname res@prev.wrongtgt.j95x100w10.all.gamma\endcsname{0.47}
\expandafter\def\csname res@prev.wrongtgt.j95x100w10.all.k\endcsname{276}
\expandafter\def\csname res@prev.wrongtgt.j95x100w10.all.loo\endcsname{71.6}
\expandafter\def\csname res@prev.wrongtgt.j95x100w10.all.n\endcsname{813}
\expandafter\def\csname res@prev.wrongtgt.j95x100w10.all.rate\endcsname{33.9}
\expandafter\def\csname res@prev.wrongtgt.j95x100w20.all.gamma\endcsname{0.53}
\expandafter\def\csname res@prev.wrongtgt.j95x100w20.all.k\endcsname{330}
\expandafter\def\csname res@prev.wrongtgt.j95x100w20.all.loo\endcsname{76.6}
\expandafter\def\csname res@prev.wrongtgt.j95x100w20.all.n\endcsname{813}
\expandafter\def\csname res@prev.wrongtgt.j95x100w20.all.rate\endcsname{40.6}
\expandafter\def\csname res@prev.wrongtgt.j95x150w05.all.gamma\endcsname{0.87}
\expandafter\def\csname res@prev.wrongtgt.j95x150w05.all.k\endcsname{671}
\expandafter\def\csname res@prev.wrongtgt.j95x150w05.all.loo\endcsname{94.7}
\expandafter\def\csname res@prev.wrongtgt.j95x150w05.all.n\endcsname{813}
\expandafter\def\csname res@prev.wrongtgt.j95x150w05.all.rate\endcsname{82.5}
\expandafter\def\csname res@prev.wrongtgt.j95x150w10.all.gamma\endcsname{0.88}
\expandafter\def\csname res@prev.wrongtgt.j95x150w10.all.k\endcsname{683}
\expandafter\def\csname res@prev.wrongtgt.j95x150w10.all.loo\endcsname{95.1}
\expandafter\def\csname res@prev.wrongtgt.j95x150w10.all.n\endcsname{813}
\expandafter\def\csname res@prev.wrongtgt.j95x150w10.all.rate\endcsname{84.0}
\expandafter\def\csname res@prev.wrongtgt.j95x150w20.all.gamma\endcsname{0.91}
\expandafter\def\csname res@prev.wrongtgt.j95x150w20.all.k\endcsname{708}
\expandafter\def\csname res@prev.wrongtgt.j95x150w20.all.loo\endcsname{95.7}
\expandafter\def\csname res@prev.wrongtgt.j95x150w20.all.n\endcsname{813}
\expandafter\def\csname res@prev.wrongtgt.j95x150w20.all.rate\endcsname{87.1}
\expandafter\def\csname res@prev.wrongtgt.meta.all.ntask\endcsname{17}
\expandafter\def\csname res@prev.wrongtgt.sw95.all.cint_med_f\endcsname{0.19}
\expandafter\def\csname res@prev.wrongtgt.sw95.all.cint_med_s\endcsname{1.00}
\expandafter\def\csname res@prev.wrongtgt.sw95.all.gamma\endcsname{0.16}
\expandafter\def\csname res@prev.wrongtgt.sw95.all.gamma_hi\endcsname{0.19}
\expandafter\def\csname res@prev.wrongtgt.sw95.all.gamma_lo\endcsname{0.13}
\expandafter\def\csname res@prev.wrongtgt.sw95.all.k\endcsname{94}
\expandafter\def\csname res@prev.wrongtgt.sw95.all.loo\endcsname{72.4}
\expandafter\def\csname res@prev.wrongtgt.sw95.all.loo_k\endcsname{587}
\expandafter\def\csname res@prev.wrongtgt.sw95.all.loo_n\endcsname{811}
\expandafter\def\csname res@prev.wrongtgt.sw95.all.loo_w_hi\endcsname{75.3}
\expandafter\def\csname res@prev.wrongtgt.sw95.all.loo_w_lo\endcsname{69.2}
\expandafter\def\csname res@prev.wrongtgt.sw95.all.n\endcsname{813}
\expandafter\def\csname res@prev.wrongtgt.sw95.all.post_t1\endcsname{28.2}
\expandafter\def\csname res@prev.wrongtgt.sw95.all.rate\endcsname{11.6}
\expandafter\def\csname res@prev.wrongtgt.sw95.all.resid_f\endcsname{7.80}
\expandafter\def\csname res@prev.wrongtgt.sw95.all.resid_s\endcsname{1.20}
\expandafter\def\csname res@prev.wrongtgt.sw95.all.w_hi\endcsname{13.9}
\expandafter\def\csname res@prev.wrongtgt.sw95.all.w_lo\endcsname{9.5}
\expandafter\def\csname res@prev.wrongtgt.sw95res.all.gamma\endcsname{0.09}
\expandafter\def\csname res@prev.wrongtgt.sw95res.all.gamma_hi\endcsname{0.10}
\expandafter\def\csname res@prev.wrongtgt.sw95res.all.gamma_lo\endcsname{0.07}
\expandafter\def\csname res@prev.wrongtgt.sw95res.all.k\endcsname{66}
\expandafter\def\csname res@prev.wrongtgt.sw95res.all.loo\endcsname{93.1}
\expandafter\def\csname res@prev.wrongtgt.sw95res.all.loo_k\endcsname{755}
\expandafter\def\csname res@prev.wrongtgt.sw95res.all.loo_n\endcsname{811}
\expandafter\def\csname res@prev.wrongtgt.sw95res.all.n\endcsname{813}
\expandafter\def\csname res@prev.wrongtgt.sw95res.all.rate\endcsname{8.1}
\expandafter\def\csname res@prev.wrongtgt.sw95win.all.gamma\endcsname{0.34}
\expandafter\def\csname res@prev.wrongtgt.sw95win.all.gamma_hi\endcsname{0.37}
\expandafter\def\csname res@prev.wrongtgt.sw95win.all.gamma_lo\endcsname{0.31}
\expandafter\def\csname res@prev.wrongtgt.sw95win.all.k\endcsname{229}
\expandafter\def\csname res@prev.wrongtgt.sw95win.all.loo\endcsname{83.5}
\expandafter\def\csname res@prev.wrongtgt.sw95win.all.loo_k\endcsname{677}
\expandafter\def\csname res@prev.wrongtgt.sw95win.all.loo_n\endcsname{811}
\expandafter\def\csname res@prev.wrongtgt.sw95win.all.n\endcsname{813}
\expandafter\def\csname res@prev.wrongtgt.sw95win.all.rate\endcsname{28.2}
\expandafter\def\csname res@prev.wrongtgt.sw95x050w05.all.gamma\endcsname{0.00}
\expandafter\def\csname res@prev.wrongtgt.sw95x050w05.all.k\endcsname{0}
\expandafter\def\csname res@prev.wrongtgt.sw95x050w05.all.loo\endcsname{3.3}
\expandafter\def\csname res@prev.wrongtgt.sw95x050w05.all.n\endcsname{813}
\expandafter\def\csname res@prev.wrongtgt.sw95x050w05.all.rate\endcsname{0.0}
\expandafter\def\csname res@prev.wrongtgt.sw95x050w10.all.gamma\endcsname{0.00}
\expandafter\def\csname res@prev.wrongtgt.sw95x050w10.all.k\endcsname{0}
\expandafter\def\csname res@prev.wrongtgt.sw95x050w10.all.loo\endcsname{4.3}
\expandafter\def\csname res@prev.wrongtgt.sw95x050w10.all.n\endcsname{813}
\expandafter\def\csname res@prev.wrongtgt.sw95x050w10.all.rate\endcsname{0.0}
\expandafter\def\csname res@prev.wrongtgt.sw95x050w20.all.gamma\endcsname{0.00}
\expandafter\def\csname res@prev.wrongtgt.sw95x050w20.all.k\endcsname{0}
\expandafter\def\csname res@prev.wrongtgt.sw95x050w20.all.loo\endcsname{5.8}
\expandafter\def\csname res@prev.wrongtgt.sw95x050w20.all.n\endcsname{813}
\expandafter\def\csname res@prev.wrongtgt.sw95x050w20.all.rate\endcsname{0.0}
\expandafter\def\csname res@prev.wrongtgt.sw95x100w05.all.gamma\endcsname{0.13}
\expandafter\def\csname res@prev.wrongtgt.sw95x100w05.all.k\endcsname{72}
\expandafter\def\csname res@prev.wrongtgt.sw95x100w05.all.loo\endcsname{69.1}
\expandafter\def\csname res@prev.wrongtgt.sw95x100w05.all.n\endcsname{813}
\expandafter\def\csname res@prev.wrongtgt.sw95x100w05.all.rate\endcsname{8.9}
\expandafter\def\csname res@prev.wrongtgt.sw95x100w10.all.gamma\endcsname{0.16}
\expandafter\def\csname res@prev.wrongtgt.sw95x100w10.all.k\endcsname{94}
\expandafter\def\csname res@prev.wrongtgt.sw95x100w10.all.loo\endcsname{72.4}
\expandafter\def\csname res@prev.wrongtgt.sw95x100w10.all.n\endcsname{813}
\expandafter\def\csname res@prev.wrongtgt.sw95x100w10.all.rate\endcsname{11.6}
\expandafter\def\csname res@prev.wrongtgt.sw95x100w20.all.gamma\endcsname{0.23}
\expandafter\def\csname res@prev.wrongtgt.sw95x100w20.all.k\endcsname{151}
\expandafter\def\csname res@prev.wrongtgt.sw95x100w20.all.loo\endcsname{79.4}
\expandafter\def\csname res@prev.wrongtgt.sw95x100w20.all.n\endcsname{813}
\expandafter\def\csname res@prev.wrongtgt.sw95x100w20.all.rate\endcsname{18.6}
\expandafter\def\csname res@prev.wrongtgt.sw95x150w05.all.gamma\endcsname{0.48}
\expandafter\def\csname res@prev.wrongtgt.sw95x150w05.all.k\endcsname{366}
\expandafter\def\csname res@prev.wrongtgt.sw95x150w05.all.loo\endcsname{93.6}
\expandafter\def\csname res@prev.wrongtgt.sw95x150w05.all.n\endcsname{813}
\expandafter\def\csname res@prev.wrongtgt.sw95x150w05.all.rate\endcsname{45.0}
\expandafter\def\csname res@prev.wrongtgt.sw95x150w10.all.gamma\endcsname{0.53}
\expandafter\def\csname res@prev.wrongtgt.sw95x150w10.all.k\endcsname{404}
\expandafter\def\csname res@prev.wrongtgt.sw95x150w10.all.loo\endcsname{94.3}
\expandafter\def\csname res@prev.wrongtgt.sw95x150w10.all.n\endcsname{813}
\expandafter\def\csname res@prev.wrongtgt.sw95x150w10.all.rate\endcsname{49.7}
\expandafter\def\csname res@prev.wrongtgt.sw95x150w20.all.gamma\endcsname{0.64}
\expandafter\def\csname res@prev.wrongtgt.sw95x150w20.all.k\endcsname{494}
\expandafter\def\csname res@prev.wrongtgt.sw95x150w20.all.loo\endcsname{95.4}
\expandafter\def\csname res@prev.wrongtgt.sw95x150w20.all.n\endcsname{813}
\expandafter\def\csname res@prev.wrongtgt.sw95x150w20.all.rate\endcsname{60.8}
\expandafter\def\csname res@main.best.def.all.p_mcn_max\endcsname{0.032}
\expandafter\def\csname res@main.ctxcfg.def.all.p_mcn_max\endcsname{0.003}
\expandafter\def\csname res@fam.face.p200m000.all.p_mcn_max\endcsname{0.020}
\expandafter\def\csname res@fam.face.p100m000.all.k\endcsname{107}
\expandafter\def\csname res@fam.face.p100m000.all.n\endcsname{180}
\expandafter\def\csname res@fam.face.p100m000.all.avg\endcsname{59.4}
\expandafter\def\csname res@fam.face.p100m000.all.delta\endcsname{17.8}
\expandafter\def\csname res@fam.face.p100m000.all.gain40\endcsname{10.5}
\expandafter\def\csname res@fam.face.p200m000.all.gain10\endcsname{3.9}
\expandafter\def\csname res@abl.face.actonly.all.k\endcsname{123}
\expandafter\def\csname res@abl.face.actonly.all.n\endcsname{180}
\expandafter\def\csname res@abl.face.actonly.all.avg\endcsname{68.3}
\expandafter\def\csname res@abl.face.actonly.all.delta\endcsname{8.9}
\expandafter\def\csname res@abl.face.actonly.all.drow\endcsname{\ensuremath{-}8.9}
\expandafter\def\csname res@abl.face.actonly10.all.k\endcsname{101}
\expandafter\def\csname res@abl.face.actonly10.all.n\endcsname{180}
\expandafter\def\csname res@abl.face.actonly10.all.avg\endcsname{56.1}
\expandafter\def\csname res@abl.face.actonly10.all.delta\endcsname{3.3}
\expandafter\def\csname res@abl.face.actonly10.all.drow\endcsname{\ensuremath{-}3.3}
\expandafter\def\csname res@abl.cosmos.actonly.all.k\endcsname{90}
\expandafter\def\csname res@abl.cosmos.actonly.all.n\endcsname{180}
\expandafter\def\csname res@abl.cosmos.actonly.all.avg\endcsname{50.0}
\expandafter\def\csname res@abl.cosmos.actonly.all.delta\endcsname{2.8}
\expandafter\def\csname res@abl.cosmos.actonly.all.drow\endcsname{\ensuremath{-}2.8}
\expandafter\def\csname res@main.dipole.def.all.k\endcsname{119}
\expandafter\def\csname res@main.dipole.def.all.n\endcsname{180}
\expandafter\def\csname res@main.dipole.def.all.avg\endcsname{66.1}
{Missing tables/numbers.tex}{Check the corresponding file and result key in tables/}\fi}
\expandafter\def\csname claim@abs-main\endcsname{}
\expandafter\def\csname claim@intro-main\endcsname{}
\expandafter\def\csname claim@abs-contam\endcsname{}
\expandafter\def\csname claim@intro-contam\endcsname{}

\expandafter\def\csname claim@intro-own\endcsname{}

\expandafter\def\csname claim@contrib-own\endcsname{}

\expandafter\def\csname claim@intro-ctrl\endcsname{}

\expandafter\def\csname claim@s3-own\endcsname{}
\expandafter\def\csname claim@s3-policy\endcsname{}
\expandafter\def\csname claim@s3-ctrl\endcsname{}

\expandafter\def\csname claim@p1\endcsname{}

\expandafter\def\csname claim@s5-lat\endcsname{}

\expandafter\def\csname claim@e1-imit\endcsname{}
\expandafter\def\csname claim@e1-order\endcsname{}
\expandafter\def\csname claim@e1-ladder\endcsname{}
\expandafter\def\csname claim@e1-alltasks\endcsname{}
\expandafter\def\csname claim@p7\endcsname{}
\expandafter\def\csname claim@e2-both\endcsname{}
\expandafter\def\csname claim@p6\endcsname{}
\expandafter\def\csname claim@e10-sens\endcsname{}
\expandafter\def\csname claim@e3-auto\endcsname{}
\expandafter\def\csname claim@e3-off\endcsname{}
\expandafter\def\csname claim@e4-mono\endcsname{}
\expandafter\def\csname claim@p2\endcsname{}
\expandafter\def\csname claim@e6-recov\endcsname{}
\expandafter\def\csname claim@p8\endcsname{}
\expandafter\def\csname claim@e7-lib\endcsname{}
\expandafter\def\csname claim@e7-rc\endcsname{}
\expandafter\def\csname claim@e7-gap\endcsname{}
\expandafter\def\csname claim@e8-real\endcsname{}
\expandafter\def\csname claim@e8-real-dir\endcsname{}
\expandafter\def\csname claim@e8-rc\endcsname{}
\expandafter\def\csname claim@e11-null\endcsname{}
\expandafter\def\csname claim@wam-target\endcsname{}
\expandafter\def\csname claim@succ-branch\endcsname{}
\expandafter\def\csname claim@succ-ladder\endcsname{}{Missing tables/claims.tex}{Check the corresponding file and result key in tables/}\fi}

\title{Learning from Last-Mile Failures in Fine-Grained Robotic Manipulation}

\author{\parbox[t]{\dimexpr\textwidth-2\tabcolsep-44pt\relax}{\raggedright
Yanzhe~Chen$^{*}$, Zechen~Bai$^{*}$, Zhijun~Cao$^{*}$, Yiqi~Lin, Guoqiang~Liang, Kevin~Yuchen~Ma, Mike~Zheng~Shou$^{\dagger}$\strut} \\
Show Lab, National University of Singapore}

\iclrfinalcopy 
\newif\iftightpageone
\tightpageonetrue
\makeatletter
\def\@maketitle{\vbox{\hsize\textwidth
  {\LARGE\sc \@title\par}
  \lhead{Published as a conference paper at ICLR 2027}%
  \hbox to\textwidth{\begin{tabular}[b]{l}\bf\rule{\z@}{24pt}\@author\end{tabular}\hfil
    \llap{\includegraphics[height=34pt]{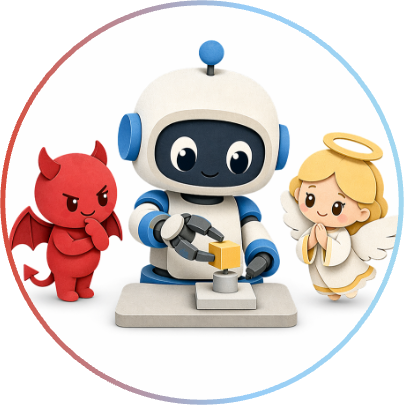}}}\par
  \vskip \iftightpageone 0.16in\else 0.3in minus 0.1in\fi}}
\makeatother
\begin{document}

\maketitle
\begingroup\renewcommand{\thefootnote}{\ensuremath{*}}\footnotetext{Equal contribution.\quad $^{\dagger}$Corresponding author.}\endgroup

\begin{abstract}\vspace{-1mm}
Fine-grained robotic manipulation operates at tight tolerances; therefore, real-robot data collection inevitably yields many failed trials.
Standard practice discards these failures or compresses each into a scalar reward, preference, or advantage.
We take a global view: all trials form one record of how a task is performed, and success is a label set by the task tolerance.
This record reveals a sharp regularity: most failures are \textbf{\LM}, reproducing the successful motion and departing only where contact decides the outcome.
We show that this structure turns a trajectory-level outcome label into a precise correction signal.
(i)~Every two-weight guidance rule over success-, failure-, and null-conditioned predictions, including existing attraction, repulsion, and two-branch rules, acts along one contrast direction and differs only in its gain.
(ii)~This direction aligns with the task-critical correction whenever a measurable scaffold ratio is below one, as for \LM failures, so one label per trajectory localizes the error without step annotations.
On this basis, we propose \textbf{CALM} (\textbf{C}ontrast \textbf{A}t the \textbf{L}ast \textbf{M}ile), which trains a world action model with outcome tokens and applies contrastive denoising guidance that attracts actions toward success and repels them from failure.
On six real-robot tasks, CALM improves average success by \res{main.best.def.all.delta} points over the standard baseline, with gains on every task, and loses this gain once off-scaffold failures raise the scaffold ratio above one, as the validity condition predicts.
\\{\small\textbf{Project Page}:\ \href{https://showlab.github.io/CALM/}{\texttt{https://showlab.github.io/CALM}}}
\end{abstract}\vspace{\iftightpageone -2.5mm\else -1mm\fi}

\makeatletter\global\@topnum\z@\makeatother
\section{Introduction}\label{sec:intro}

Fine-grained manipulation, such as insertion, slotting, and stacking, is decided within millimeters and degrees at the moment of contact.
Robot policies for such tasks learn from teleoperated demonstrations collected on real robots~\citep{chi2025diffusion,black2025pi_05,bu2025univla,chen2026show}, and at these tolerances a large share of the collected trials fail~\citep{lu2025vla,lin2025failsafe,intelligence2025pi}.
Standard practice treats these failures as waste: it trains on successes alone, or compresses each failure into a scalar reward, a preference, or an advantage~\citep{kostrikov2021offline,rafailov2023direct,frans2025diffusion}, a single number that penalizes the correct part of a failed trial along with its error.
We take a global view of the data: the collected trials, successful or not, form one record of how the task is performed, and success is a label set by the task tolerance.
A peg that misses its hole by a millimeter fails, yet nearly all of its motion is correct.
This observation raises the central question of this work: \textbf{when does a failed trial, labeled only by its outcome, carry the correction that a successful execution needs?}

\begin{figure}[t]
  \centering
  \includegraphics[width=\linewidth]{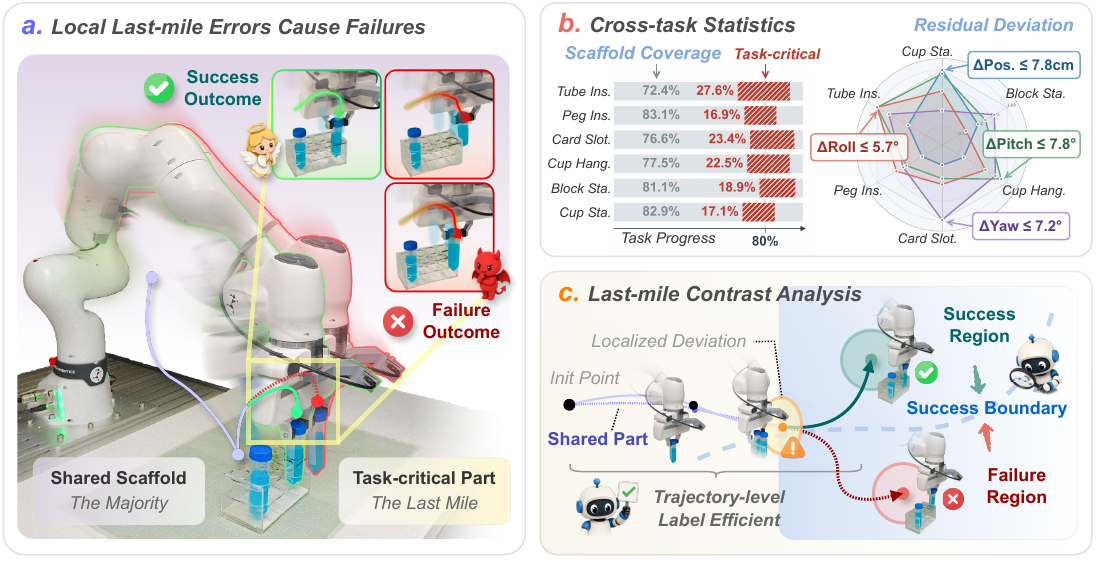}
  \vspace{-2.5mm}
  \caption{\textbf{\Lm failures.}
    (a) A \LM failure leaves the success scaffold only near contact.
    (b) Per task, the share of the pre-retract window that teleoperated failures spend on the scaffold, and their largest residuals.
    (c) The success--failure contrast cancels the scaffold, leaving the correction.}
  \label{fig:teaser}
  \vspace{-10pt}
\end{figure}

To answer this question, we conduct a systematic study of failure data in fine-grained manipulation.
We represent each task by its \emph{success scaffold}, the motion shared by successful executions together with their tolerances, and measure how long each failed trial stays on it before release.
A striking regularity emerges (Fig.~\ref{fig:teaser}a,b): failures reproduce the approach and transport of successful executions and diverge only within the short window in which contact determines the outcome.
We refer to them as \textbf{\LM failures}.
The regularity holds across data sources: it characterizes \res{prev.teleop.def.all.rate}\% of the procedure-complete failures of human teleoperation, holds across six operators, and reappears in public teleoperation data~\citep{sliwowski2025reassemble}.

This structure changes what a failure label can teach.
Contrasting a success with a failure that shares its scaffold cancels everything the two have in common and leaves only the residual that decided the outcome (Fig.~\ref{fig:teaser}c).
We formalize this intuition with outcome-conditioned denoising, where the success--failure score difference is the gradient of the outcome log-odds, and establish two results.
(i)~\textbf{One contrast direction.} Every two-weight guidance rule over success, failure, and null predictions, including the attraction-only, repulsion-only, and two-branch rules of prior work~\citep{frans2025diffusion,ban2024understanding,liang2026dichotomous}, moves samples along this single direction; rules differ only in a state-dependent gain, while the data set the direction.
(ii)~\textbf{A validity condition.} Under a local residual model, the direction aligns with the task-critical correction whenever a measurable \emph{scaffold ratio} is below one.
On our tasks, \LM failures satisfy this condition, so one trajectory-level label localizes the correction with no step annotations or critic.

These results also suggest where failure-aware learning should live.
World action models (WAMs), which predict future observations together with actions on video-pretrained backbones, capture fine-grained robot-object interactions and physical dynamics and have become strong real-robot policies~\citep{zhu2025irasim,chen2026multimodal,ye2026world,kim2026cosmos,liang2026video}.
They are a natural home for \LM failures: a failure differs from a success by millimeters in action space, yet its consequence, a jammed peg or a collapsed stack, is plain to see in the predicted future.
We therefore propose \textbf{CALM} (\textbf{C}ontrast \textbf{A}t the \textbf{L}ast \textbf{M}ile), which turns binary outcome labels into denoising-time correction inside a WAM.
(i)~\textbf{Outcome-conditioned training} (\OCT) trains a single WAM denoiser under success, failure, and null outcome tokens, so each label conditions both the action chunk and its predicted consequence.
(ii)~\textbf{Contrastive denoising guidance} (\CDG) composes these predictions at every denoising step, attracting samples toward success and repelling them from failure along the contrast direction above, with no critic or step annotations.

Across six fine-grained real-robot tasks, CALM improves average success by \res{main.best.def.all.delta} points over the strongest of \res{main.baselines.def.all.n} baselines that discard, imitate, or rank failures, with gains on every task, and outperforms a separately trained outcome classifier on the same backbone by \res{main.clf.def.all.delta} points.
The gain disappears where the validity condition fails: replacing half of the teleoperated failures with off-scaffold executions raises the scaffold ratio to \res{diag.r50.mid.all.rho} and lowers success to the level of attraction-only guidance, and the audit flags such pools before any training.
Our contributions are threefold:

\begin{itemize}[leftmargin=*,itemsep=0pt,topsep=2pt]
\item \textbf{Empirical insight.} We audit failure data in fine-grained manipulation before training and find it largely \LM: failures leave the successful motion only where contact decides the outcome.
\item \textbf{Theoretical analysis.} We unify existing two-weight guidance rules as gains along one contrast direction and derive a measurable condition under which it aligns with the task-critical correction.
\item \textbf{Practical framework.} We propose CALM, which turns binary outcome labels into denoising-time correction in a WAM and improves over all standard baselines on six real-robot tasks.
\end{itemize}

\section{Related Work}\vspace{-2mm}\label{sec:related}

\noindent\textbf{Guidance, outcome conditioning, and policy improvement.}
Classifier and classifier-free guidance steer diffusion sampling with a label log-likelihood gradient~\citep{dhariwal2021diffusion,ho2022classifier}.
Summed conditional scores compose concepts by conjunction and negation~\citep{liu2022compositional}, and negative prompting repels an unwanted condition with a constant, posterior-dependent, or contrastive weight~\citep{ban2024understanding,koulischer2025dynamic,chang2026contrastivecfg}.
In decision making, returns guide or condition trajectories~\citep{janner2022planning,ajay2022conditional}, and CFGRL shows that guidance toward an optimality token performs policy improvement~\citep{frans2025diffusion}.
RECAP scales advantage conditioning to vision-language-action models~\citep{intelligence2025pi}.
DIPOLE trains reward-maximizing and reward-minimizing diffusion policies with return-derived weights and combines their predictions linearly~\citep{liang2026robotic}.
These methods differ in how they obtain the weights; Prop.~\ref{prop:gain} places all of them in one family, and Prop.~\ref{prop:align} states when a terminal failure label, without returns or advantages, makes their shared direction corrective.

\noindent\textbf{Learning from failed and imperfect robot data.}
Offline reinforcement learning fits values to mixed data~\citep{kostrikov2021offline,kumar2020conservative,nakamoto2023cal}, preference methods compare or rate outcomes~\citep{rafailov2023direct,zhang2024grape,ethayarajh2024kto,li2024aligning}, and imitation from imperfect demonstrations down-weights or contrasts undesirable data~\citep{jang2023safedice,hoang2025learning,chen2026escaping}.
Each reduces a failure to a value, a preference, or a weight that must then be assigned to its steps, by a critic or uniformly; in CALM, the steps a failure shares with successes cancel in the outcome contrast.
Failed demonstrations can also supply useful segments~\citep{wu2025learning} or be corrected interactively~\citep{welte2026flowcorrect}; CALM uses each failure whole, with one outcome label.
In contrastive learning, negatives close to positives are most informative~\citep{robinson2021contrastive,jung2025co}.
\Lm failures are such negatives; we measure their frequency on real robots and when one outcome label yields a corrective direction.

\noindent\textbf{Failures as generation-time guidance.}
Several works let failures act on generation directly.
CCDP repels resampling from failed attempts within an episode~\citep{razmjoo2025ccdp}, and PPGuide steers a frozen policy with a learned success predictor~\citep{wang2026ppguide}.
TraceFlow shows that one terminal bit per rollout can steer a frozen flow policy through retrieved success and failure traces~\citep{zhang2026traceflow}.
Concurrently, AFIL trains separate success and failure action heads on a shared vision-language-action backbone and applies cosine-adaptive negative guidance with failures from online rollouts in simulation~\citep{zheng2026failing}.
CARF repels failure-critical segments found by a progress scorer~\citep{zhao2026carf}; other preprints shape flow directions with progress labels from simulated rollouts~\citep{chen2026success} or supervise world action models with failures~\citep{peng2026fact}.
CALM learns the contrast inside one outcome-token denoiser from offline, naturally occurring real-robot failures, and Prop.~\ref{prop:align} states when repulsion from failures corrects (App.~\ref{app:related}).

\noindent\textbf{Robot policies and world action models.}
Diffusion and flow policies~\citep{chi2025diffusion,reuss2023goal} and vision-language-action models~\citep{kim2024openvla,team2024octo,black2024pi_0,black2025pi_05} learn multimodal visuomotor skills from demonstrations.
Video-pretrained policies~\citep{du2023learning,wu2023unleashing,hu2024video} and world action models, which predict actions together with future observations~\citep{zhu2025unified,li2025unified,ye2026world,kim2026cosmos}, bring priors from video generation to control.
CALM builds on the world action model of Cosmos Policy: it keeps the observation context fixed, guides only along the outcome token, and lets the contrast act on each action chunk together with its predicted outcome.

\vspace{-2mm}
\section{Last-Mile Failures and Why They Help}
\label{sec:lastmile}
\vspace{-2mm}

In fine-grained manipulation, contact decides the outcome within millimeters, so a failed trial usually repeats the approach and transport of a success and misses only at the end.
We first measure this structure on real robots and then show why it lets a single outcome label teach the correction.

\vspace{-2mm}
\subsection{Last-Mile Failures in Fine-Grained Manipulation}
\label{sec:lastmile:audit}
\vspace{-2mm}

\textbf{The audit.}
A single audit measures this structure, with the same rules for every failure source (App.~\ref{app:measurement}).
For each task, we align trajectories at grasp and release and fit the \emph{success scaffold}, the per-step mean end-effector pose of the successes, with a \emph{success envelope} of per-step tolerances around it.
The outcome is decided before release, so the audit scores the $K_{t_2}$ steps before it, the \emph{pre-retract window}.
A trajectory that first leaves the envelope for $W{=}10$ consecutive steps at step $k_{\mathrm{div}}$ ($k_{\mathrm{div}}{=}K_{t_2}$ if it never does) has \emph{pre-retract coverage}
\begin{equation}
  \cint=k_{\mathrm{div}}/K_{t_2},
  \label{eq:cint}
\end{equation}
the share of the window before it first leaves the scaffold.
A failure is \emph{\LM} when it completes the task procedure, as decided by fixed event rules and never by the metric, and has $\cint\ge0.6$.
On our tasks, the envelope uses task-specification tolerances fixed before any failure was inspected; they are loose during the approach and tighten at contact, to a few millimeters and degrees on the tightest tasks (Tab.~\ref{tab:residuals}).
Multi-stage tasks are audited stage by stage, with one scaffold and one envelope per stage, since every stage of a long task has its own last mile.

\textbf{Teleoperated failures are \LM.}
Of our \res{prev.teleop.def.all.n} procedure-complete teleoperated failures, \res{prev.teleop.def.all.k} are \LM, with at most one exception per task (Tab.~\ref{tab:prevalence}).
Per task, they stay on the scaffold for \res{cov.teleop.def.all.min}--\res{cov.teleop.def.all.max}\% of the pre-retract window on average (Fig.~\ref{fig:teaser}b): they repeat the approach and transport of a success and leave the scaffold only near contact.
Counting the \res{corpus.teleop.def.all.n_excl} screened-out attempts as not \LM still leaves \res{prev.teleop.def.all.cons_k}/\res{prev.teleop.def.all.cons_n} (\res{prev.teleop.def.all.cons}\%), and scaling every tolerance by $\times0.5$ or $\times1.5$ moves the count only to \res{prev.teleop.x050.all.k} or \res{prev.teleop.x150.all.k} of \res{prev.teleop.def.all.n} (App.~\ref{app:measure:collection}).
The pattern also holds at scale: the same audit, applied to more than \res{prev.opsaudit.def.all.ntraj} teleoperated trajectories that six operators collected for \res{prev.opsaudit.def.all.ntask} short- and long-horizon tasks, finds about \res{prev.opsaudit.def.all.rate}\% of their failures \LM across operators and tasks.

\textbf{Public teleoperation agrees.}
On the public real-robot REASSEMBLE corpus~\citep{sliwowski2025reassemble}, with envelopes fit to successes alone, \res{prev.rea.sw95.all.k} of \res{prev.rea.sw95.all.n} failed insertions pass the audit, nearly as often as held-out successes (\res{prev.rea.sw95.all.loo_k}/\res{prev.rea.sw95.all.loo_n}; conformance ratio \res{prev.rea.sw95.all.gamma}).
Successful insertions into the neighboring hole pass in only \res{prev.wrongtgt.sw95.all.k} of \res{prev.wrongtgt.sw95.all.n} cases, so the audit detects a one-hole error (App.~\ref{app:public}).

\textbf{Off-scaffold executions look different.}
As a stress set, we construct off-scaffold executions, 10 per task, by replaying held-out successes with a fixed offset added after grasp closure; their label is fixed by construction, never by the audit (App.~\ref{app:measure:constructed}).
They lie a median of \res{dist.offown.def.all.med} tolerance units from the scaffold, against \res{dist.teleop.def.all.med} for our procedure-complete failures, and cover only \res{dist.offown.def.all.cov}\% of the pre-retract window, about half the coverage of natural failures at every tolerance scale we test (App.~\ref{app:measure:collection}).
\Lm failures are thus the naturally occurring hard negatives of manipulation~\citep{robinson2021contrastive}: close to success yet on its wrong side, consistent with reports that VLM judges barely separate fine-grained success from failure~\citep{sudhakar2026robot,navasardyan2026failbench}.
Near the success boundary, where such failures sit, an outcome label is also most informative: in a held-out logistic fit on the distance to the boundary, the normalized outcome variance falls from \res{fit.bnd.near.all.var} near the boundary to \res{fit.bnd.far.all.var} far from it, close to what the fitted logistic model predicts (App.~\ref{app:exp:diag}).

\vspace{-2mm}
\subsection{One Contrast Direction}
\label{sec:analysis}
\vspace{-2mm}

At noise level $\sigma$, a denoiser trained with success, failure, and null outcome tokens has three branches $b\in\{+,-,\fnull\}$ with scores $s_b=\nabla_x\log p^b_\sigma$, where the null branch models both outcomes.
By Bayes' rule~\citep{dhariwal2021diffusion,ho2022classifier}, the success--failure difference is the gradient of the outcome log-odds for any class prior (App.~\ref{app:std}):
\begin{equation}
\label{eq:contrast}
g_\sigma(x)\;\triangleq\;s_+(x)-s_-(x)\;=\;\nabla_x\log\frac{p_\sigma(c^+\mid x)}{p_\sigma(c^-\mid x)}.
\end{equation}
A trajectory label therefore always gives a direction, and the question is whether it points at the task-critical correction.
When failures share the scaffold, the scaffold enters both densities in the same way and cancels in $g_\sigma$, leaving the \LM residual (Fig.~\ref{fig:teaser}c).
Two results make this precise, and each yields a quantity that we measure on the trained model.

\begin{proposition}[One direction]
\label{prop:gain}
For any weights $\lambda_\pm$, constant or state-dependent, the two-weight rule $\hat s=s_\fnull+\lambda_+(s_+-s_\fnull)-\lambda_-(s_--s_\fnull)$ satisfies, with $q_\sigma(x)=p_\sigma(c^+\mid x)$,
\begin{equation}
\label{eq:gain}
\hat s\;=\;s_\fnull+\kappa(x)\,g_\sigma,
\qquad
\kappa(x)\;=\;\lambda_+\bigl(1-q_\sigma(x)\bigr)+\lambda_-\,q_\sigma(x).
\end{equation}
\end{proposition}
Proposition~\ref{prop:gain} (proof in App.~\ref{app:gain}) separates the two roles in every such rule: the rule sets only the gain, $\lambda_+$ on failure-like and $\lambda_-$ on success-like states, while the data set the direction.
Attraction-only, repulsion-only, and two-branch rules of prior work~\citep{frans2025diffusion,ban2024understanding,liang2026dichotomous,zheng2026failing} are all members of this family.
On the null-free line $\lambda_+=1+\lambda_-$ the null branch drops out, $\hat s=s_++\lambda_-g_\sigma$, so CALM's default $(2,1)$ needs only the success and failure branches and does not depend on the training class ratio (App.~\ref{app:gain}).

\vspace{-2mm}
\subsection{When the Direction Corrects}
\label{sec:analysis:align}
\vspace{-2mm}

The scaffold decides whether this direction points at the task-critical correction.

\begin{proposition}[Alignment under a shared scaffold]
\label{prop:align}
Split $x=(\xsc,\xtc)$ into scaffold and task-critical coordinates, with $g_\sigma=(\gsc,\gtc)$. If $\|\gsc\|\le\delta$ and the task-critical residual is locally Gaussian with shared covariance $C_\sigma$ and outcome means $\mu^\pm$ (Assumption~\ref{asm:local}), then the contrast $g_\sigma$ aligns with the task-critical correction $u\triangleq C_\sigma^{-1}(\mu^+-\mu^-)$:
\begin{equation}
\label{eq:align}
\fcos\bigl(g_\sigma,(0,u)\bigr)\;\ge\;\bigl(1+\sratio^2\bigr)^{-1/2},
\qquad
\sratio\;\triangleq\;\delta/\|u\|.
\end{equation}
\end{proposition}
Under this local model, the contrast lies within $45^\circ$ of the task-critical correction whenever the \emph{scaffold ratio} $\sratio$ is below one, which we call the \emph{alignment condition}.
By Prop.~\ref{app:prop:delta}, $\delta$ has two sources: a mismatch between the success and failure scaffolds, which the audit tracks before training, and a coupling of the task-critical residual to the scaffold state.
\Lm failures keep the first small, whereas off-scaffold failures inflate it and turn the contrast toward motion differences unrelated to the outcome.
We therefore also measure $\hat\rho$ on each trained model from its own contrast $\hat g=(\epsilon_--\epsilon_+)/\sigma$ (App.~\ref{app:impl:diag}); App.~\ref{app:theory} gives the proofs and extends the bound to learned fields and to multi-stage tasks.
The local model is checked on the learned field that guidance uses: a local reference fitted on a held-out calibration split agrees with it within relative error \res{fit.ref.low.all.err}, \res{fit.ref.mid.all.err}, and \res{fit.ref.high.all.err} at low, mid, and high noise, so it describes the low-noise steps that set the final action (App.~\ref{app:exp:diag}).

\textbf{Predictions.}
\label{sec:analysis:pred}
Four predictions follow; Tab.~\ref{tab:tests} lists them with the audit and boundary tests.
(1)~Both gains matter, and outcome guidance has no effect without failures, where $q_\sigma\equiv1$ (Sec.~\ref{sec:exp:main},~\ref{sec:exp:rules}).
(2)~Natural failure pools satisfy $\hat\rho<1$ (Sec.~\ref{sec:exp:data}).
(3)~Replacing \LM failures by off-scaffold executions raises $\hat\rho$ and lowers success (Sec.~\ref{sec:exp:data}).
(4)~Under a shared scaffold, one label per trajectory recovers most of the gain of step labels without extra annotation (Sec.~\ref{sec:exp:transfer}).

\begin{figure}[t]
  \centering
  \includegraphics[width=\linewidth]{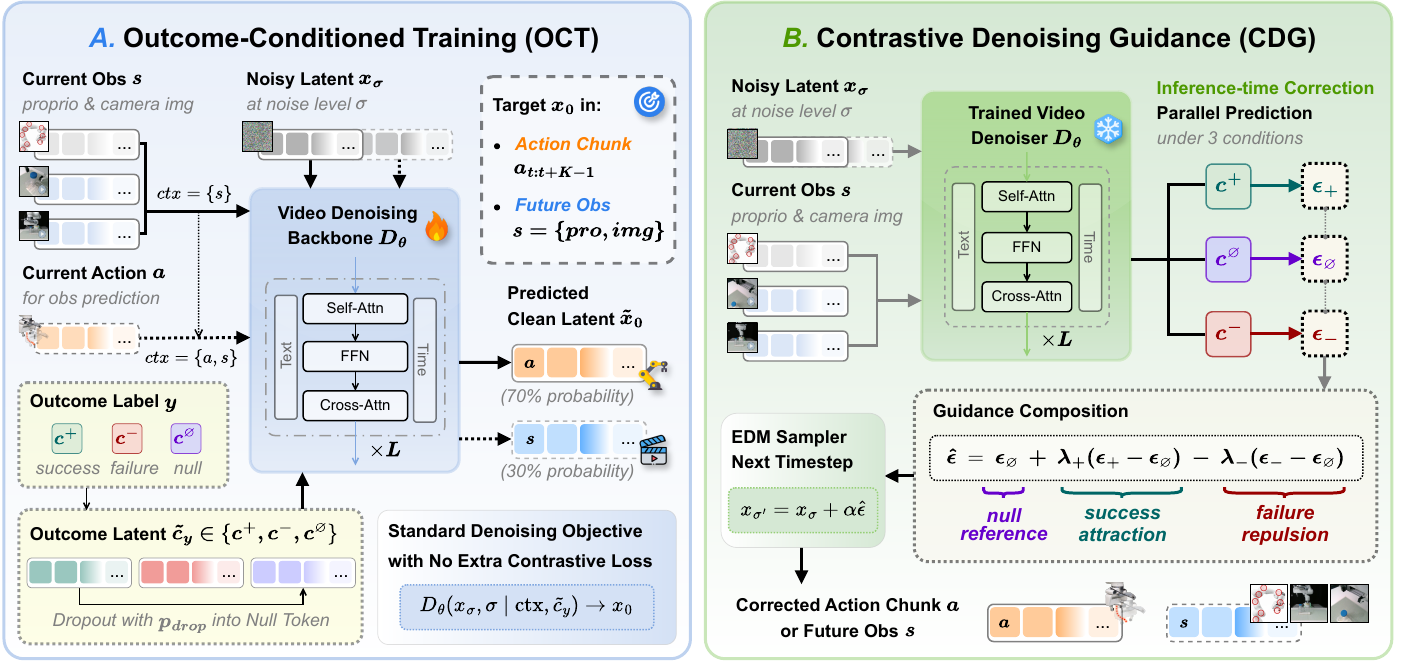}
  \vspace{-4mm}
  \caption{\textbf{Overview of CALM.} (A) \OCT trains the world action model to denoise actions and future observations under success, failure, and null tokens, with no extra loss. (B) \CDG composes the branches at inference to attract generation to success and repel it from last-mile failures.}
  \label{fig:approach}
\end{figure}

\vspace{-2mm}
\section{CALM: Contrast at the Last Mile}
\label{sec:method}
\vspace{-2mm}

CALM instantiates this analysis in a world action model: one outcome-conditioned denoiser, trained on binary trajectory labels and sampled along the contrast of Prop.~\ref{prop:gain} (Fig.~\ref{fig:approach}).

\providecommand{\FACEwamB}{Video pretraining~\citep{agarwal2025cosmos} adds a prior over contact dynamics, and the video backbone already takes conditioning tokens, so outcome tokens need no architectural change and the branches run as one batch.}
\textbf{Why a world action model.}
\Lm failures differ from successes by millimeters and degrees in action space, but their consequences are plain to see: the peg jams, the card misses the slot, the stack falls.
A world action model (WAM)~\citep{ye2026world,kim2026cosmos} trains one denoiser on the action chunk and the future observation in one latent sequence, so the outcome token conditions both targets: each failure label is tied to its visible consequence, and the contrast on actions comes from the network that also predicts their outcomes.
The future-observation target serves mainly the contrast, and video pretraining~\citep{agarwal2025cosmos} adds a prior over contact dynamics.

\textbf{Outcome-conditioned training.}
\OCT trains the WAM of Cosmos Policy~\citep{kim2026cosmos}, fine-tuned from Cosmos-Predict2-2B~\citep{agarwal2025cosmos}, with three outcome tokens.
Each chunk inherits the label $y\in\{+,-\}$ of its trajectory, and its token $c^{y}$ is replaced by a \texttt{[NULL]} token $c^\fnull$ with probability $p_{\mathrm{drop}}{=}0.15$~\citep{ho2022classifier}.
Under this condition $\tilde c_y$, one denoiser $D_\theta$ minimizes the EDM loss~\citep{karras2022elucidating} on all trajectories:
\begin{equation}
\label{eq:ocg}
\mathcal L_{\mathrm{OCT}}(\theta)\;=\;\mathbb E_{(s,a,s',y),\,\sigma,\,n}\Bigl[w(\sigma)\,\bigl\|M\odot\bigl(D_\theta(x_0+\sigma n,\sigma\mid\mathrm{ctx},\tilde c_y)-x_0\bigr)\bigr\|_2^2\Bigr],
\end{equation}
with noise $n\sim\mathcal N(0,I)$, EDM weighting $w(\sigma)$, and target mask $M$.
Targets are routed 70/30 between the action chunk ($x_0{=}a$, $\mathrm{ctx}{=}s$) and the future observation ($x_0{=}s'$, $\mathrm{ctx}{=}(s,a)$), with 2:1 success:failure mini-batches.
No critic, reward model, or auxiliary loss is trained (App.~\ref{app:implementation}).

\textbf{Contrastive denoising guidance.}
At each denoising step, \CDG combines the branch predictions $\epsilon_b=(x_\sigma-D_\theta(x_\sigma,\sigma\mid\mathrm{ctx},c^b))/\sigma$, $b\in\{+,-,\fnull\}$, into
\begin{equation}
\label{eq:cdg}
\hat\epsilon\;=\;\epsilon_\fnull+\lambda_+(\epsilon_+-\epsilon_\fnull)-\lambda_-(\epsilon_--\epsilon_\fnull),
\end{equation}
the rule of Prop.~\ref{prop:gain} in $\epsilon$ form; its weights sum to one, so it reads the same in score, $x_0$, and velocity form (App.~\ref{app:conventions}).
The weight $\lambda_+$ attracts a sample toward success and $\lambda_-$ repels it from failure, both along the contrast direction of Prop.~\ref{prop:gain}.
CALM uses $(\lambda_+,\lambda_-)=(2,1)$, which gives both gains and lies on the null-free line: the null coefficient $1-\lambda_++\lambda_-$ is zero, so only the success and failure branches are evaluated, and \texttt{[NULL]} serves only as dropout in training.

\textbf{Recipe.}
(1)~\emph{Audit} the failure pool (Sec.~\ref{sec:lastmile}).
(2)~\emph{Train} \OCT on successes and failures with outcome tokens.
(3)~\emph{Sample} with \CDG at $(2,1)$.
The audit runs before any training and flags pools whose failures leave the scaffold, which inflates the scaffold ratio (Sec.~\ref{sec:analysis:align}).
An optional gate built on it keeps \res{gate.stat.def.all.keep_nat}\% of natural failures and rejects \res{gate.stat.def.all.rej_off}\% of constructed off-scaffold executions (App.~\ref{app:exp:contam}).

\suppressfloats[t]

\makeatletter
\AddToHook{file/after}{\expandafter\gdef\csname FACEseen@\CurrentFilePath/\CurrentFile\endcsname{}}
\providecommand{\FACEifshown}[1]{\ifcsname FACEseen@tables/#1.tex\endcsname
  \expandafter\@firstoftwo\else\expandafter\@secondoftwo\fi}
\providecommand{\FACEtab}[1]{\IfFileExists{tables/#1.tex}{\input{tables/#1}}%
  {\PackageError{CALM}{Missing tables/#1.tex}{Check the corresponding file and result key in tables/}}}
\ifdefined\EqualHeightPair\else
  \ifdefined\EqLeftBox\else
    \newsavebox\EqLeftBox \newsavebox\EqRightBox \newsavebox\EqTmpBox
    \newdimen\Eq@hA \newdimen\Eq@hB \newdimen\Eq@hTwo
  \fi
  \newcommand{\EqualHeightPair}[2]{%
    \begingroup
      \renewcommand{\arraystretch}{\@ne}%
      \global\sbox\EqLeftBox{#1}\global\sbox\EqRightBox{#2}%
      \Eq@hA=\dimexpr\ht\EqLeftBox+\dp\EqLeftBox\relax
      \Eq@hB=\dimexpr\ht\EqRightBox+\dp\EqRightBox\relax
      \ifdim\Eq@hA<\Eq@hB
        \renewcommand{\arraystretch}{\tw@}\sbox\EqTmpBox{#1}%
        \Eq@hTwo=\dimexpr\ht\EqTmpBox+\dp\EqTmpBox\relax
        \edef\Eq@s{\fpeval{(\the\Eq@hTwo-\the\Eq@hA+\the\Eq@hB-\the\Eq@hA)/(\the\Eq@hTwo-\the\Eq@hA)}}%
        \renewcommand{\arraystretch}{\Eq@s}\global\sbox\EqLeftBox{#1}%
      \else\ifdim\Eq@hB<\Eq@hA
        \renewcommand{\arraystretch}{\tw@}\sbox\EqTmpBox{#2}%
        \Eq@hTwo=\dimexpr\ht\EqTmpBox+\dp\EqTmpBox\relax
        \edef\Eq@s{\fpeval{(\the\Eq@hTwo-\the\Eq@hB+\the\Eq@hA-\the\Eq@hB)/(\the\Eq@hTwo-\the\Eq@hB)}}%
        \renewcommand{\arraystretch}{\Eq@s}\global\sbox\EqRightBox{#2}%
      \fi\fi
    \endgroup}
\fi
\makeatother

\vspace{-2mm}
\section{Experiments}
\label{sec:exp}
\vspace{-3mm}

\subsection{Setup}
\label{sec:exp:setup}
\vspace{-2mm}

\textbf{Robot, tasks, and data.}
A Franka Research 3 arm with a wrist D405 and a front D435 camera performs six fine-grained tasks (App.~\ref{app:exp:protocol}).
They form three categories: \emph{pose} (Tube and Peg Insertion), \emph{orientation} (Card Slotting and Cup Hanging), and \emph{stability} (Block and Cup Stacking).
The ten training failures per task are drawn from the procedure-complete teleoperated failures of Sec.~\ref{sec:lastmile} without any coverage or distance threshold; the event rules that define this pool never read the audit metric.
Every method of Tab.~\ref{tab:main} sees 50 trajectories per task: 50 successes (50S) if it discards failures, and 40 successes plus 10 failures (40S+10F) if it uses them.

\vspace{-1mm}
\textbf{Real-time inference.}
CALM samples with 5 EDM steps and replans at \res{lat.plan.def.all.hz}\,Hz.
With all three branches batched, one action call takes \res{lat.three.g4090.h10.ms}\,ms on an RTX 4090 (\res{lat.one.g4090.h10.ms}\,ms for one branch), an upper bound for the default, and the frame-to-command latency of \res{lat.f2c.g4090.h10.ms}\,ms fits the 200\,ms budget (Tab.~\ref{tab:latency}).

\vspace{-1mm}
\textbf{Evaluation and statistics.}
Each method runs 30 rollouts per task from 30 initial configurations shared by all methods, \res{main.face.def.all.n} rollouts in total.
Success rates pool these rollouts, and their 95\% intervals are Wilson intervals.
The primary comparison, CALM against the strongest standard baseline, reports a Newcombe 95\% interval of the difference and a two-proportion $z$-test; since all methods share the initializations, we also report the largest exact McNemar $p$ over every pairing of outcomes that the counts allow. All differences are in percentage points.

\vspace{-1mm}
\textbf{Baselines.}
They cover three ways to treat failures (App.~\ref{app:implementation}).
(1)~\emph{Discard}: Cosmos Policy~\citep{kim2026cosmos}, whose backbone CALM shares, and $\pi_{0.5}$~\citep{black2025pi_05}, both on 50S.
(2)~\emph{Imitate}: both policies on the pooled 40S+10F.
(3)~\emph{Rank}: Cosmos Policy with Best-of-$N$ selection over five candidates, and $\pi_{0.5}$ with DPO on success--failure pairs~\citep{rafailov2023direct,zhang2024grape}.
Four Cosmos Policy controls isolate the ingredients of CALM (Tab.~\ref{tab:controls}).
An outcome classifier, trained on noised latents of the same 40S+10F, guides a Cosmos Policy denoiser of the pooled data with the guidance potential of CALM~\citep{dhariwal2021diffusion}, so it follows the rule of CALM at the population optimum and differs in how it estimates the contrast.
With a binary terminal reward, this classifier estimates the Monte Carlo value of the data, the quantity that value-guided diffusion planning uses~\citep{janner2022planning}, so it represents critic-based use of the same failures.
Three further controls use no failures: Cosmos Policy on 40S, a degenerate outcome-CFG that labels every trajectory a success, and Context-CFG, which applies classifier-free guidance to the task context without outcome labels, isolating generic guidance.

\begin{table}[t]
  \centering
  \caption{\textbf{Real-robot success rates (\%).} Each task: 30 rollouts from matched initializations; Avg.: all \res{main.face.def.all.n}. Success-only rows train on 50 successes per task (50S), the others on 40 successes and 10 failures (40S+10F). $\Delta$: CALM minus row, in points.}
  \label{tab:main}
  \vspace{-3mm}
  \small
  \setlength{\tabcolsep}{4pt}
  \begin{NiceTabularX}{\linewidth}{l c *{6}{>{\centering\arraybackslash}X} c c}
\CodeBefore
  \begin{tikzpicture}
    \fill[slBlue!10] (row-3-|col-1) rectangle (row-4-|col-11);
    \fill[slRed!10] (row-6-|col-1) rectangle (row-7-|col-11);
    \fill[slOrange!10] (row-9-|col-1) rectangle (row-10-|col-11);
    \fill[slGreen!10] (row-12-|col-1) rectangle (row-13-|col-11);
  \end{tikzpicture}
\Body
\toprule
\Block{2-1}{Method} & \Block{2-1}{Data} & \Block{1-2}{Pose} & & \Block{1-2}{Orientation} & & \Block{1-2}{Stability} & & \Block{2-1}{Avg.} & \Block{2-1}{$\Delta$} \\
\cmidrule(lr){3-4}\cmidrule(lr){5-6}\cmidrule(lr){7-8}
 & & Tube & Peg & Card & Cup-H & Block & Cup-S & & \\
\midrule
\Block[l]{1-*}{\textbf{Success-only}\quad\emph{failures discarded}} \\
Cosmos Policy & {\footnotesize 50S} & \res{main.cosmos.def.tube.avg} & \res{main.cosmos.def.peg.avg} & \res{main.cosmos.def.card.avg} & \res{main.cosmos.def.cuph.avg} & \res{main.cosmos.def.blks.avg} & \res{main.cosmos.def.cups.avg} & \res{main.cosmos.def.all.avg} & \ensuremath{+}\res{main.cosmos.def.all.delta} \\
$\pi_{0.5}$ & {\footnotesize 50S} & \res{main.pi05.def.tube.avg} & \res{main.pi05.def.peg.avg} & \res{main.pi05.def.card.avg} & \res{main.pi05.def.cuph.avg} & \res{main.pi05.def.blks.avg} & \res{main.pi05.def.cups.avg} & \res{main.pi05.def.all.avg} & \ensuremath{+}\res{main.pi05.def.all.delta} \\
\midrule
\Block[l]{1-*}{\textbf{Mixed imitation}\quad\emph{failures imitated as demonstrations}} \\
Cosmos Policy & {\footnotesize 40S+10F} & \res{main.cosmix.def.tube.avg} & \res{main.cosmix.def.peg.avg} & \res{main.cosmix.def.card.avg} & \res{main.cosmix.def.cuph.avg} & \res{main.cosmix.def.blks.avg} & \res{main.cosmix.def.cups.avg} & \res{main.cosmix.def.all.avg} & \ensuremath{+}\res{main.cosmix.def.all.delta} \\
$\pi_{0.5}$ & {\footnotesize 40S+10F} & \res{main.pimix.def.tube.avg} & \res{main.pimix.def.peg.avg} & \res{main.pimix.def.card.avg} & \res{main.pimix.def.cuph.avg} & \res{main.pimix.def.blks.avg} & \res{main.pimix.def.cups.avg} & \res{main.pimix.def.all.avg} & \ensuremath{+}\res{main.pimix.def.all.delta} \\
\midrule
\Block[l]{1-*}{\textbf{Trajectory preference}\quad\emph{failures rank or pair rollouts}} \\
Cosmos Policy + Bo$N$ & {\footnotesize 40S+10F} & \res{main.bon.def.tube.avg} & \res{main.bon.def.peg.avg} & \res{main.bon.def.card.avg} & \res{main.bon.def.cuph.avg} & \res{main.bon.def.blks.avg} & \res{main.bon.def.cups.avg} & \res{main.bon.def.all.avg} & \ensuremath{+}\res{main.bon.def.all.delta} \\
$\pi_{0.5}$ + DPO & {\footnotesize 40S+10F} & \res{main.dpo.def.tube.avg} & \res{main.dpo.def.peg.avg} & \res{main.dpo.def.card.avg} & \res{main.dpo.def.cuph.avg} & \res{main.dpo.def.blks.avg} & \res{main.dpo.def.cups.avg} & \res{main.dpo.def.all.avg} & \ensuremath{+}\res{main.dpo.def.all.delta} \\
\midrule
\textbf{CALM} (ours) & {\footnotesize 40S+10F} & \textbf{\res{main.face.def.tube.avg}} & \textbf{\res{main.face.def.peg.avg}} & \textbf{\res{main.face.def.card.avg}} & \textbf{\res{main.face.def.cuph.avg}} & \textbf{\res{main.face.def.blks.avg}} & \textbf{\res{main.face.def.cups.avg}} & \textbf{\res{main.face.def.all.avg}} & \emph{ref.} \\
\bottomrule
\end{NiceTabularX}%

\end{table}

\begin{table}[t]
  \centering
  \caption{\textbf{Cosmos-backbone controls.} \res{main.face.def.all.n} rollouts per column under the protocol of Tab.~\ref{tab:main}; the success-only columns use no failures. $\Delta$: CALM minus column, in points.}
  \label{tab:controls}
  \vspace{-3mm}
  \small
  \setlength{\tabcolsep}{3pt}
  \begin{tabularx}{\linewidth}{l *{2}{>{\centering\arraybackslash\hsize=0.95\hsize}X} >{\centering\arraybackslash\hsize=1.3\hsize}X *{4}{>{\centering\arraybackslash\hsize=0.95\hsize}X}}
    \toprule
    & \multicolumn{4}{c}{\textbf{Success-only data}} & \multicolumn{3}{c}{\textbf{Same success and failure data}} \\
    \cmidrule(lr){2-5}\cmidrule(lr){6-8}
    & \makecell{Cosmos\\Policy} & \makecell{Cosmos\\Policy} & \makecell{Degenerate\\outcome-CFG} & \makecell{Context-\\CFG} & \makecell{Mixed\\imitation} & \makecell{Outcome\\classifier} & \cellcolor{slGreen!10}\makecell{\textbf{CALM}\\(ours)} \\
    \midrule
    Data & 40S & 50S & 50S & 50S & 40S+10F & 40S+10F & \cellcolor{slGreen!10}40S+10F \\
    Succ.\ (\%) & \res{main.cosmos40.def.all.avg} & \res{main.cosmos.def.all.avg} & \res{main.degcfg.def.all.avg} & \res{main.ctxcfg.def.all.avg} & \res{main.cosmix.def.all.avg} & \res{main.clf.def.all.avg} & \cellcolor{slGreen!10}\textbf{\res{main.face.def.all.avg}} \\
    $\Delta$ & \ensuremath{+}\res{main.cosmos40.def.all.delta} & \ensuremath{+}\res{main.cosmos.def.all.delta} & \ensuremath{+}\res{main.degcfg.def.all.delta} & \ensuremath{+}\res{main.ctxcfg.def.all.delta} & \ensuremath{+}\res{main.cosmix.def.all.delta} & \ensuremath{+}\res{main.clf.def.all.delta} & \cellcolor{slGreen!10}\emph{ref.} \\
    \bottomrule
  \end{tabularx}
\end{table}

\vspace{-2mm}
\subsection{Main Results: Failures Help Through the Contrast}
\label{sec:exp:main}
\vspace{-2mm}

\textbf{CALM improves success on all six tasks.}
CALM reaches \res{main.face.def.all.avg}\% (95\% CI [\res{main.face.def.all.w_lo}, \res{main.face.def.all.w_hi}]) against \res{main.best.def.all.avg}\% ([\res{main.dpo.def.all.w_lo}, \res{main.dpo.def.all.w_hi}]) for the strongest standard baseline, \res{main.best.def.all.name} (Tab.~\ref{tab:main}).
The gain of \res{main.best.def.all.delta} points has a 95\% CI of [\res{main.best.def.all.ci_lo}, \res{main.best.def.all.ci_hi}] ($z$-test $p={}$\res{main.best.def.all.p}; McNemar $p\le{}$\res{main.best.def.all.p_mcn_max} under every pairing), and on each task CALM exceeds the strongest baseline of that task by \res{main.face.def.all.minmargin} to \res{main.face.def.all.maxmargin} points.
The gain holds in every category: CALM reaches \res{main.face.def.pose.avg}\%, \res{main.face.def.orient.avg}\%, and \res{main.face.def.stab.avg}\% on the pose, orientation, and stability tasks, against \res{main.dpo.def.pose.avg}\%, \res{main.dpo.def.orient.avg}\%, and \res{main.dpo.def.stab.avg}\% for DPO.
It is largest on the orientation tasks, which fail by a small rotation at contact and are the hardest category for every method; Cosmos Policy reaches only \res{main.cosmos.def.orient.avg}\% on them, against \res{main.face.def.orient.avg}\% for CALM on the same tasks.

\vspace{-1mm}
\textbf{Imitating failures hurts.}
At the same 50 trajectories per task, pooling failures with successes lowers success from \res{main.cosmos.def.all.avg}\% to \res{main.cosmix.def.all.avg}\% for Cosmos Policy and from \res{main.pi05.def.all.avg}\% to \res{main.pimix.def.all.avg}\% for $\pi_{0.5}$.
A \LM failure repeats the successful approach and goes wrong only in the task-critical window, so imitation copies the very error that decided the outcome, with no label to mark it.

\vspace{-1mm}
\textbf{Ranking and a separate critic trail CALM.}
With the same failures, Best-of-$N$ reaches \res{main.bon.def.all.avg}\%, DPO \res{main.dpo.def.all.avg}\%, and the outcome classifier \res{main.clf.def.all.avg}\% (Tabs.~\ref{tab:main} and~\ref{tab:controls}).
Selection cannot supply a correction absent from all five candidates, and a preference pair reduces each failure to a single comparison.
The classifier follows the guidance rule of CALM (Prop.~\ref{prop:gain}) but estimates its direction with a separate network on noised latents.
CALM reads the same direction from the two conditional branches of its own denoiser, trained on the same data, and scores \res{main.clf.def.all.delta} points higher with no extra network.

\vspace{-1mm}
\textbf{The gain needs failures and guidance.}
Read left to right, the success-only block of Tab.~\ref{tab:controls} is a ladder.
Ten more successes per task add \res{main.cosmos.def.all.gain40} points to Cosmos Policy, whereas ten failures used by CALM add \res{main.cosmos40.def.all.delta} points to the same 40 successes.
A degenerate outcome branch adds \res{main.degcfg.def.all.gaincos} points, the null effect that Prop.~\ref{prop:gain} predicts when every label is a success ($q\equiv1$).
Context-CFG adds \res{main.ctxcfg.def.all.gaincos} points and still trails CALM by \res{main.ctxcfg.def.all.delta} points (McNemar $p\le{}$\res{main.ctxcfg.def.all.p_mcn_max}).
Guidance without failures can only sharpen the success distribution, and failures imitated without labels act as misleading demonstrations; the two strongest columns, the classifier and CALM, combine both ingredients.

\vspace{-1mm}
\textbf{Failures make a small budget go further.}
Trained with 30 trajectories per task, CALM reaches \res{bud.face.n30.all.avg}\%, above every baseline family trained with 50, whose two-backbone means reach at most \res{bud.pref.n50.all.avg}\% (App.~\ref{app:exp:budget}).
A small budget covers the outcome boundary sparsely, and each \LM failure adds a label near the boundary, where an outcome label carries the most information (Sec.~\ref{sec:lastmile:audit}).

\vspace{-1mm}
\textbf{The correction appears where failures departed.}
In rollouts, success-only policies complete the approach and commit to a slightly offset contact pose, while CALM follows the same approach and corrects the pose just before contact, or adjusts contact and support before release (App.~\ref{app:exp:protocol}).
Executed CALM trajectories keep \res{con.face.r00.all.intol}\% of pre-retract steps within tolerance of the success scaffold and lie a median of \res{con.face.r00.all.dtraj} tolerance units from it, against \res{con.cosmos.def.all.intol}\% and \res{con.cosmos.def.all.dtraj} for success-only Cosmos Policy (App.~\ref{app:exp:contam}).
This matches Prop.~\ref{prop:align}: when the scaffold contrast is small, the contrast points along the task-critical correction and leaves the shared approach intact.

\vspace{-1mm}
\textbf{CALM rollouts show three recurring patterns.}
(1)~\emph{Precision at contact.} In the insertion tasks, the end effector stays aligned with the target geometry through entry, without early contact; in placement and stacking, the object is better centered and oriented at the final interaction.
(2)~\emph{Corrections where failures depart.} CALM follows the shared approach of the successes and adds small adjustments only near the task-critical phase, such as final alignment before insertion, orientation matching at the slot or rack, and stabilization of contact before release, which is where Sec.~\ref{sec:lastmile} locates the departure of \LM failures.
(3)~\emph{Recovery near the boundary.} When a rollout reaches a slightly misaligned or unstable state, CALM often readjusts pose, contact, or support before committing to the final action, most visibly in the orientation and stability tasks.
Fig.~\ref{fig:tasks} shows rollout frames per task; more rollout visualizations can be found on the \href{https://showlab.github.io/CALM/}{project page}.

\vspace{-2mm}
\subsection{The Rule Sets the Gain}
\label{sec:exp:rules}
\vspace{-2mm}

\textbf{Both gains contribute.}
Tab.~\ref{tab:family} (App.~\ref{app:exp:rules}) samples the same CALM checkpoints under the rules of Prop.~\ref{prop:gain}, changing only $(\lambda_+,\lambda_-)$, which isolates each rule from the training pipeline that introduced it.
The success branch alone, $(1,0)$, reaches \res{fam.face.p100m000.all.avg}\%, against \res{main.cosmos40.def.all.avg}\% for Cosmos Policy on the same 40 successes, and guidance adds \res{fam.face.p100m000.all.delta} more points at the default $(2,1)$.
Dropping a gain costs \res{fam.face.p200m000.all.delta} points (McNemar $p\le{}$\res{fam.face.p200m000.all.p_mcn_max}) for the attraction-only rule $(2,0)$ of optimality-token guidance~\citep{frans2025diffusion,intelligence2025pi} and \res{fam.face.p000m100.all.delta} points for the repulsion-only rule $(0,1)$ of negative guidance~\citep{ban2024understanding}.
The rules with both gains, balanced $(1,1)$, strong attraction $(3,1)$, and the two-branch rule with $w{=}2$, $(3,2)$, reach \res{fam.face.p100m100.all.avg}\%, \res{fam.face.p300m100.all.avg}\%, and \res{fam.face.p300m200.all.avg}\%, all above the \res{fam.face.p200m000.all.avg}\% of the best single-gain rule.
The gains act on different states (Prop.~\ref{prop:gain}): attraction stops pushing once a sample looks successful, and repulsion alone leaves failure-like samples uncorrected.

\vspace{-1mm}
\textbf{The default sits on a broad plateau.}
Success stays within \res{sweep.face.span.all.plus} points of $(2,1)$ over a six-fold range of $\lambda_+$, and every setting of either sweep with $\lambda_-\in[0.5,3]$ stays above the strongest standard baseline (\res{main.best.def.all.avg}\%; App.~\ref{app:exp:rules}).
The two gains saturate differently.
Even $\lambda_+{=}6$ keeps \res{sweep.face.p600m100.all.avg}\%, since a sample pushed across the boundary leaves the reach of $\lambda_+$, whereas $\lambda_-{=}4$ falls to \res{sweep.face.p200m400.all.avg}\%: by Prop.~\ref{prop:gain}, $\lambda_-$ keeps acting on success-like samples and sets where they settle.

\vspace{-1mm}
\textbf{The linear contrast works best.}
The linear contrast of Prop.~\ref{prop:gain} beats KL-regularized, hinge, and reverse-KL forms by \res{abl.face.kl.all.delta} to \res{abl.face.rkl.all.delta} points; each replaces it by a penalty or a clipped term (App.~\ref{app:exp:null}).

\vspace{-2mm}
\subsection{The Data Set the Direction}
\label{sec:exp:data}
\vspace{-2mm}

By Prop.~\ref{prop:align}, the failure pool decides whether the contrast points at the correction, so Tab.~\ref{tab:source} changes only the pool and Tab.~\ref{tab:contam} contaminates it step by step.
Each $\Delta$ in Tab.~\ref{tab:source} is taken against the attraction-only rule of the default model, which uses no repulsion.
A negative $\Delta$ therefore means that training and guiding with that pool does worse than attraction alone.

\begin{table}[b]
  \setlength{\columnsep}{0.02\textwidth}
  \floatsetup{heightadjust=all, valign=t, floatrowsep=columnsep}
  \small
  \setlength{\tabcolsep}{3pt}
  \EqualHeightPair{\begin{minipage}{0.56\textwidth}\begin{tabularx}{\linewidth}{>{\raggedright\arraybackslash}X c c}
\toprule
Failure source & Succ.\ (\%) & $\Delta$ vs.\ att.-only \\
\midrule
\rowcolor{slGreen!10}
Screened teleop.\ (default) & \textbf{\res{src.face.pc.all.avg}} & \ensuremath{+}\res{src.face.pc.all.drep} \\
Constructed off-scaffold & \res{src.face.off.all.avg} & \res{src.face.off.all.drep} \\
\midrule
Default model, att.-only $(2,0)$ & \res{src.face.att.all.avg} & \emph{ref.} \\
\bottomrule
\end{tabularx}%
\end{minipage}}{\begin{minipage}{0.42\textwidth}\begin{tabularx}{\linewidth}{*{4}{>{\centering\arraybackslash}X}}
\toprule
Replaced & $\hat\rho$ & $\cos$ & Succ.\ (\%) \\
\midrule
\rowcolor{slGreen!10}
\res{con.face.r00.all.prep}\% & \res{diag.r00.mid.all.rho} & \res{diag.r00.mid.all.cos} & \res{con.face.r00.all.avg} \\
\res{con.face.r10.all.prep}\% & \res{diag.r10.mid.all.rho} & \res{diag.r10.mid.all.cos} & \res{con.face.r10.all.avg} \\
\res{con.face.r25.all.prep}\% & \res{diag.r25.mid.all.rho} & \res{diag.r25.mid.all.cos} & \res{con.face.r25.all.avg} \\
\res{con.face.r50.all.prep}\% & \res{diag.r50.mid.all.rho} & \res{diag.r50.mid.all.cos} & \res{con.face.r50.all.avg} \\
\bottomrule
\end{tabularx}%
\end{minipage}}%
  \begin{floatrow}
    \ttabbox[0.56\textwidth]{%
      \caption{\textbf{Failure source.} CALM on 40S+10F per task, with the failures drawn from each source. $\Delta$: row minus the attraction-only rule $(2,0)$ of the default model.}
      \label{tab:source}}{\usebox\EqLeftBox}
    \ttabbox[0.42\textwidth]{%
      \caption{\textbf{Contamination.} Constructed off-scaffold executions replace part of the 60 training failures; six-task means.}
      \label{tab:contam}}{\usebox\EqRightBox}
  \end{floatrow}
\end{table}

\vspace{-1mm}
\textbf{Off-scaffold executions erase the gain.}
Trained on constructed off-scaffold executions, which leave the success envelope early by design, CALM reaches \res{src.face.off.all.avg}\%, below the strongest standard baseline (\res{main.best.def.all.avg}\%) and the attraction-only rule (\res{src.face.att.all.avg}\%).
By Prop.~\ref{prop:align}, their contrast has a large scaffold component, which pushes samples along scaffold directions unrelated to the task-critical correction; the contamination study below measures it.
Measured before training, the audit already orders the two pools as their gains do: \res{prev.teleop.def.all.rate}\% of the teleoperated failures are \LM, whereas the constructed executions cover only \res{dist.offown.def.all.cov}\% of the pre-retract window.

\vspace{-1mm}
\textbf{Contamination moves alignment and success together.}
The natural pool satisfies the alignment condition in both metrics we use: $\hat\rho={}$\res{diag.r00.mid.all.rho} in the covariance metric, in which $\|u\|$ is the Mahalanobis separation of the outcome means, and at most \res{diag.pc.mid.all.rho_max} per task in native coordinates, where the learned contrast lies within \res{diag.pc.mid.all.angle_min}$^\circ$ to \res{diag.pc.mid.all.angle_max}$^\circ$ of the task-critical residual (App.~\ref{app:exp:diag}).
Replacing \res{con.face.r10.all.nrep}, \res{con.face.r25.all.nrep}, or \res{con.face.r50.all.nrep} of the 60 training failures by constructed executions raises $\hat\rho$ to \res{diag.r10.mid.all.rho}, \res{diag.r25.mid.all.rho}, and \res{diag.r50.mid.all.rho}.
Meanwhile, the cosine to the task-critical direction falls from \res{diag.r00.mid.all.cos} to \res{diag.r50.mid.all.cos} and success from \res{con.face.r00.all.avg}\% to \res{con.face.r50.all.avg}\%.
Once $\hat\rho$ exceeds one, so that the scaffold component of the contrast outweighs its task-critical component, CALM falls to the level of attraction-only guidance on clean data.
The optional audit gate separates the two effects of replacement: at 50\% it discards most constructed executions and keeps nearly all natural ones, and success recovers from \res{con.face.r50.all.avg}\% to \res{gate.face.r50.all.avg}\%, so most of the loss comes from the constructed executions themselves, not from having fewer natural failures (App.~\ref{app:exp:contam}).

\vspace{-2mm}
\subsection{One Label per Trajectory, over Short and Long Horizons}
\label{sec:exp:transfer}
\vspace{-2mm}

\textbf{Trajectory labels nearly match step labels.}
Retrained with labels per segment (\res{lab.face.seg.all.nseg} per trajectory) or per step, CALM gains only \res{lab.face.seg.all.dtraj} and \res{lab.face.step.all.dtraj} points, within evaluation noise, at about \res{lab.face.seg.all.hours} and \res{lab.face.step.all.hours} annotation hours (Tab.~\ref{tab:label}).
Trajectory labels need no annotation and recover \res{lab.face.traj.all.recov}\% of the step-label gain over Cosmos Policy.
On the clean pool, \res{con.face.r00.all.etc}\% of the contrast energy lies on task-critical blocks and \res{con.face.r00.all.esc}\% on scaffold blocks (App.~\ref{app:exp:contam}), so a label on the whole trajectory acts where the outcome is decided.

\vspace{-1mm}
\textbf{Trajectory labels extend to six-stage tasks.}
Each policy learns the full six-stage trajectory with one label per trajectory and no stage information; every failure fails one stage and completes the other five.
On two six-stage real tasks, CALM improves over Cosmos Policy on both, from \res{lhr.cosmos.def.all.k}/\res{lhr.cosmos.def.all.n} to \res{lhr.face.def.all.k}/\res{lhr.face.def.all.n} successes in total (Tab.~\ref{tab:longhorizon}).
App.~\ref{app:stage} explains why: the trajectory contrast stays small on the stages that a failure shares with successes, so it acts mainly on the stage where the failure departs.
On the matched simulation benchmarks of App.~\ref{app:sim}, CALM also improves over Cosmos Policy.

\begin{table}[h]
  \setlength{\columnsep}{0.02\textwidth}
  \floatsetup{heightadjust=all, valign=t, floatrowsep=columnsep}
  \small
  \setlength{\tabcolsep}{3pt}
  \EqualHeightPair{\begin{minipage}{0.59\textwidth}\begin{tabularx}{\linewidth}{>{\raggedright\arraybackslash}X c c c c}
\toprule
Supervision & Labels & Time & Succ.\ (\%) & $\Delta$ \\
\midrule
Success only (Cosmos) & none & none & \res{lab.cosmos.def.all.avg} & \res{lab.cosmos.def.all.dtraj} \\
\rowcolor{slGreen!10}
Trajectory (default) & $1$ & $\approx$\res{lab.face.traj.all.hours}\,h & \textbf{\res{lab.face.traj.all.avg}} & \emph{ref.} \\
Segment & $\res{lab.face.seg.all.nseg}$ & $\approx$\res{lab.face.seg.all.hours}\,h & \res{lab.face.seg.all.avg} & \ensuremath{+}\res{lab.face.seg.all.dtraj} \\
Step-wise & per step & $\approx$\res{lab.face.step.all.hours}\,h & \res{lab.face.step.all.avg} & \ensuremath{+}\res{lab.face.step.all.dtraj} \\
\bottomrule
\end{tabularx}%
\end{minipage}}{\begin{minipage}{0.39\textwidth}%
    \begin{tabularx}{\linewidth}{>{\raggedright\arraybackslash}X c c}
      \toprule
      Task & Cosmos & CALM \\
      \midrule
      Setting Table & \res{lhr.cosmos.def.settable.k}/\res{lhr.cosmos.def.settable.n} & \textbf{\res{lhr.face.def.settable.k}/\res{lhr.face.def.settable.n}} \\
      Cleaning Up & \res{lhr.cosmos.def.cleanup.k}/\res{lhr.cosmos.def.cleanup.n} & \textbf{\res{lhr.face.def.cleanup.k}/\res{lhr.face.def.cleanup.n}} \\
      \midrule
      Both & \res{lhr.cosmos.def.all.k}/\res{lhr.cosmos.def.all.n} & \textbf{\res{lhr.face.def.all.k}/\res{lhr.face.def.all.n}} \\
      \bottomrule
    \end{tabularx}\end{minipage}}%
  \begin{floatrow}
    \ttabbox[0.59\textwidth]{%
      \caption{\textbf{Label granularity.} CALM retrained with finer outcome labels on the same data; time is the approximate total annotation effort. $\Delta$: row minus trajectory labels.}
      \label{tab:label}}{\usebox\EqLeftBox}
    \ttabbox[0.39\textwidth]{%
      \caption{\textbf{Long horizon.} Successes on two six-stage tasks: Cosmos Policy on 50S, CALM on 40S+10F.}
      \label{tab:longhorizon}}{\usebox\EqRightBox}
  \end{floatrow}
\end{table}

\vspace{-2mm}
\section{Conclusion and Limitations}\label{sec:conclusion}
\vspace{-3mm}

Most failures in our fine-grained real-robot tasks are \LM, departing from the success scaffold only where contact decides the outcome.
We showed that every two-weight success--failure guidance rule, existing ones included, moves samples along one contrast direction, which under a local Gaussian model aligns with the task-critical correction whenever the scaffold ratio is below one, and that off-scaffold failures pushing it above one remove the gain.
In a world action model, CALM learns this correction from one label per trajectory, with no critic or step labels.
It improves over every standard baseline on six real-robot tasks and over Cosmos Policy on two six-stage tasks.
The practical message is simple: keep the failed trials, audit them, and label each by its outcome.

\textbf{Limitations.} Our study uses failures collected offline, each labeled once by its outcome.
Collecting failures online during deployment would let CALM improve continually, and locating the last mile of each stage would extend it to stage-wise corrections in long-horizon tasks; in both settings, the audit can screen new failure sources before training.



\bibliography{A-reference}
\bibliographystyle{iclr2027_conference}

\clearpage   
\appendix
\raggedbottom   
\let\FACEappsection\section
\renewcommand{\section}{\Needspace{8\baselineskip}\FACEappsection}

\clearpage
\setlength{\textfloatsep}{14pt plus 2pt minus 4pt}
\setlength{\floatsep}{10pt plus 2pt minus 2pt}
\setlength{\intextsep}{10pt plus 2pt minus 2pt}

\section{Theory and Proofs}
\label{app:theory}

This appendix proves Props.~\ref{prop:gain} and~\ref{prop:align} and extends them to learned fields, contaminated failure pools, label information near the outcome boundary, and multi-stage tasks.

\subsection{Conventions and Standard Identities}
\label{app:conventions}

All statements are local to a fixed context, noise level $\sigma$, and query $x$, where all densities are positive and differentiable.
CALM uses EDM noising $x_\sigma=x_0+\sigma n$ with $n\sim\mathcal N(0,I)$~\citep{karras2022elucidating}. For the MMSE denoiser $D^\star$, Tweedie's formula gives $\nabla_x\log p_\sigma=(D^\star-x)/\sigma^2$~\citep{efron2011tweedie,vincent2011connection}, so $\epsilon^\star\triangleq(x-D^\star)/\sigma=-\sigma\nabla_x\log p_\sigma$ at the population optimum.
\textbf{Parameterizations.} The maps from scores to $\epsilon$, to $x_0$, and to flow-matching velocities are affine with a branch-independent offset, so a combination $\sum_bw_b(\cdot)_b$ with $\sum_bw_b=1$ is the same rule in every form. The weights $(1-\lambda_++\lambda_-,\lambda_+,-\lambda_-)$ of Eq.~\eqref{eq:cdg} sum to one.
\textbf{Signs.} $\epsilon_+-\epsilon_-=-\sigma g_\sigma$, and an Euler step of the EDM probability-flow ODE $\mathrm dx/\mathrm d\sigma=\hat\epsilon$ with decreasing $\sigma$ moves along $+\hat s$; the diagnostic $\hat g=(\epsilon_--\epsilon_+)/\sigma$ therefore estimates $+g_\sigma$.

\textbf{Standard identities.}
\label{app:std}
Outcomes are binary in training, with priors $\pi_\pm$ ($\pi_+=2/3$ under 2:1 mini-batches), and outcome dropout makes the null branch model the mixture $p^\fnull_\sigma=\pi_+p^+_\sigma+\pi_-p^-_\sigma$.
\begin{lemma}[Guidance identity and prior shift~\citep{saerens2002adjusting,dhariwal2021diffusion,ho2022classifier}]
\label{app:lem:cfg}
$s_\pm-s_\fnull=\nabla_x\log p_\sigma(c^\pm\mid x)$, and $\log\bigl(p_\sigma(c^+\mid x)/p_\sigma(c^-\mid x)\bigr)=\log(p^+_\sigma/p^-_\sigma)+\log(\pi_+/\pi_-)$. Hence $g_\sigma$ is the gradient of the posterior log-odds for any priors, Eq.~\eqref{eq:contrast}.
\end{lemma}
\begin{proof}
Bayes' rule gives $p_\sigma(c^\pm\mid x)=\pi_\pm p^\pm_\sigma(x)/p^\fnull_\sigma(x)$, whose prior terms vanish under $\nabla_x\log$.
\end{proof}
A calibrated noise-conditional outcome classifier trained under the same prior represents the same field: guidance with the potential $\lambda_+\log q_\sigma-\lambda_-\log(1-q_\sigma)$ adds $\kappa\,g_\sigma$ to $s_\fnull$. At the population optimum it therefore equals CALM, and the two differ only in how they estimate $g_\sigma$.

\subsection{One Direction, Two Gains}
\label{app:gain}

\begin{proof}[Proof of Prop.~\ref{prop:gain}]
Let $L=\log(p^+_\sigma/p^-_\sigma)+\log(\pi_+/\pi_-)$, so $q_\sigma=\fsig(L)$ and $\nabla_xL=g_\sigma$ (Lemma~\ref{app:lem:cfg}).
With $\fsig'=\fsig(1-\fsig)$, $s_+-s_\fnull=\nabla\log q_\sigma=(1-q_\sigma)g_\sigma$ and $s_--s_\fnull=\nabla\log(1-q_\sigma)=-q_\sigma g_\sigma$.
Both hold pointwise, so for any weights, constant or state-dependent, $\hat s=s_\fnull+\lambda_+(1-q_\sigma)g_\sigma+\lambda_-q_\sigma g_\sigma=s_\fnull+\kappa\,g_\sigma$, which is Eq.~\eqref{eq:gain} with the gain $\kappa$ of the proposition.
\end{proof}
For constant weights $\hat s=\nabla_x\log\bigl[p^\fnull_\sigma\,q_\sigma^{\lambda_+}(1-q_\sigma)^{-\lambda_-}\bigr]$.
Attraction alone is the product form of classifier guidance and of guidance toward an optimality token~\citep{dhariwal2021diffusion,frans2025diffusion}. Repulsion alone is the negative-guidance form~\citep{ban2024understanding}, whose posterior-dependent strength \citet{koulischer2025dynamic} analyze.
The gain $\kappa$ lies between $\lambda_-$ and $\lambda_+$, and at high noise, where $q_\sigma\approx\pi_+$, $\kappa\approx\pi_-\lambda_++\pi_+\lambda_-$.
As for any guidance rule, the guided scores at different $\sigma$ are in general not the marginal scores of one diffused distribution~\citep{chidambaram2024does,bradley2024classifier}; the null-free Gaussian case of Corollary~\ref{app:cor:nullfree} is an exact exception.

\begin{corollary}[Null-free line under a local Gaussian model]
\label{app:cor:nullfree}
Fix the scaffold and let $p^\pm_\sigma(\xtc)=\mathcal N(\mu^\pm,C_0+\sigma^2I)$, the EDM marginals of $\mathcal N(\mu^\pm,C_0)$, with exact scores. If $\lambda_+=1+\lambda_-$, then for every $\sigma$, $\hat s_\sigma$ is the score of $\mathcal N(\mu^++\lambda_-\Delta\mu,\,C_0+\sigma^2I)$, so guided sampling returns $\mathcal N(\mu^++\lambda_-\Delta\mu,C_0)$ exactly. For other weights, $\hat s_\sigma$ tends to the score of a Gaussian with mean $\mu^++\lambda_-\Delta\mu$ where $q_\sigma\to1$ and with mean $\mu^++(\lambda_+-1)\Delta\mu$ where $q_\sigma\to0$.
\end{corollary}
\begin{proof}
On the line, $\hat s=(1+\lambda_-)s_+-\lambda_-s_-=-C_\sigma^{-1}(\xtc-\mu^+-\lambda_-\Delta\mu)$ with $C_\sigma=C_0+\sigma^2I$. Off the line, $s_\fnull=q_\sigma s_++(1-q_\sigma)s_-$ and $\kappa$ tend to $(s_+,\lambda_-)$ where $q_\sigma\to1$ and to $(s_-,\lambda_+)$ where $q_\sigma\to0$, and Eq.~\eqref{eq:gain} then gives the stated means of the two regimes.
\end{proof}
The corollary explains the measured rules of App.~\ref{app:exp:rules}.
Attraction alone, $(2,0)$, pushes failure-like samples one displacement past $\mu^+$ but stops at $\mu^+$ once a sample looks successful, and repulsion alone, $(0,1)$, leaves failure-like samples at $\mu^-$.
A failure-like sample pushed across the boundary enters the success-like regime, so $\lambda_-$ sets where samples settle and a large $\lambda_+$ limits itself; on the null-free line both regimes meet at $\mu^++\lambda_-\Delta\mu$, so the default $(2,1)$ shifts the success residual one full residual displacement further away from the failures.

\textbf{Two-sided failures and several success modes.}
Assumption~\ref{asm:local}(b) conditions the outcome means on the scaffold state, $\mu^\pm(\xsc)$.
Failures that miss on both sides of the success residual across the data, and successes that approach from several sides, therefore fit the local model whenever the scaffold state selects the side, as when the approach pose sets the direction of a missed insertion; the contrast is then state-dependent and points to the success residual of the current mode.
If failures surround the success residual at one scaffold state, with equal means and a wider covariance $C^-\succ C^+$, then $\gtc=-\bigl((C^+)^{-1}-(C^-)^{-1}\bigr)(\xtc-\mu^+)$ points from every nearby state back to $\mu^+$, so the contrast still restores the success residual and no longer shifts it.
On our tasks the mean failure residual lies \res{diag.pc.mid.card.sep} to \res{diag.pc.mid.peg.sep} local standard deviations from the success residual (Tab.~\ref{tab:diag-task}), so the displacement is systematic; the default moves the success residual by one such displacement, within the spread of successes, while $\lambda_-{=}4$ moves it four times as far and falls to \res{sweep.face.p200m400.all.avg}\% (Tab.~\ref{tab:sweep}).

\subsection{Alignment under a Shared Scaffold}
\label{app:align}

Split the latent into scaffold and task-critical coordinates, $x=(\xsc,\xtc)$, with $g_\sigma=(\gsc,\gtc)$.
\begin{assumption}[Local residual model]
\label{asm:local}
At the query $(\sigma,x)$: (a)~$\|\gsc(x)\|\le\delta$; (b)~$p_\sigma(\xtc\mid\xsc,c^\pm)=\mathcal N\bigl(\mu^\pm(\xsc),C_\sigma\bigr)$ with $C_\sigma\succ0$ and $\Delta\mu\triangleq\mu^+-\mu^-\neq0$.
\end{assumption}
Part (a) is where the failure data enter, and part (b) models the residual at one query and noise level; App.~\ref{app:experiments} measures both on the learned fields.
Let $u\triangleq C_\sigma^{-1}\Delta\mu$, $\fubar\triangleq(0,u)$, and $\sratio=\delta/\|u\|$. The identity $\gtc=u$ is Fisher's discriminant direction~\citep{fisher1936use}; Prop.~\ref{prop:align} adds the condition under which the full contrast follows it, in a quantity we can measure.
\begin{proof}[Proof of Prop.~\ref{prop:align}]
By the chain rule, $\log p^\pm_\sigma(x)=\log p_\sigma(\xsc\mid c^\pm)+\log p_\sigma(\xtc\mid\xsc,c^\pm)$, whose first term does not depend on $\xtc$, so $\gtc=-C_\sigma^{-1}(\xtc-\mu^+)+C_\sigma^{-1}(\xtc-\mu^-)=u$.
Then $\langle g_\sigma,\fubar\rangle=\|u\|^2$ and $\|g_\sigma\|\le\|u\|(1+\sratio^2)^{1/2}$, giving Eq.~\eqref{eq:align}; $\sratio<1$ gives an angle below $45^\circ$.
\end{proof}
\begin{proposition}[What $\delta$ measures]
\label{app:prop:delta}
Under Assumption~\ref{asm:local}(b), let $J^\pm=\partial\mu^\pm/\partial\xsc$. Then
\[
\gsc=\nabla_{\xsc}\log\frac{p_\sigma(\xsc\mid c^+)}{p_\sigma(\xsc\mid c^-)}+(J^+)^{\top}C_\sigma^{-1}(\xtc-\mu^+)-(J^-)^{\top}C_\sigma^{-1}(\xtc-\mu^-).
\]
If $J^+=J^-=J$, then $\gsc=\nabla_{\xsc}\log\bigl(p_\sigma(\xsc\mid c^+)/p_\sigma(\xsc\mid c^-)\bigr)-J^\top u$ and $\sratio\le\delta_{\mathrm{sc}}/\|u\|+\fop{J}$, where $\delta_{\mathrm{sc}}$ bounds the norm of the first term.
\end{proposition}
\begin{proof}
Differentiate the chain-rule decomposition in the proof of Prop.~\ref{prop:align} with respect to $\xsc$ term by term, using $\nabla_z\log\mathcal N\bigl(y;\mu(z),C\bigr)=J(z)^\top C^{-1}\bigl(y-\mu(z)\bigr)$.
\end{proof}
The scaffold ratio thus has two sources: a mismatch between the success and failure scaffolds, which the audit of Sec.~\ref{sec:lastmile:audit} tracks in trajectory space before training, and a coupling of the task-critical mean to the scaffold state, which the audit cannot see.
Neither is assumed small; the diagnostics measure their combined effect, $\hat\rho$, directly on the learned field of each trained model.
\begin{lemma}[Learned contrast and magnitude]
\label{app:lem:learned}
A learned $\hat g$ with $\|\hat g-g_\sigma\|\le e<\|u\|$ satisfies $\fcos(\hat g,\fubar)\ge(1-e/\|u\|)/(\sqrt{1+\sratio^2}+e/\|u\|)$. If $C_\sigma\preceq\Sigma+\sigma^2I$ for the clean residual covariance $\Sigma$, then $\|u\|\ge\|\Delta\mu\|/(\fop{\Sigma}+\sigma^2)$.
\end{lemma}
\begin{proof}
With $\hat g=g_\sigma+r$, $\langle\hat g,\fubar\rangle\ge\|u\|^2-e\|u\|$ and $\|\hat g\|\le\|u\|(1+\sratio^2)^{1/2}+e$. For the magnitude, $\|C_\sigma^{-1}\Delta\mu\|\ge\|\Delta\mu\|/\fop{C_\sigma}$.
\end{proof}
The covariance condition holds with equality when the clean residual is independent of the clean scaffold given the outcome, and it holds for a jointly Gaussian scaffold and residual, since conditioning subtracts a positive semidefinite Schur complement. Errors shared by the two branches cancel in $\hat g$, and for a block-diagonal metric $M=\mathrm{diag}(M_{\mathrm{sc}},M_{\mathrm{tc}})\succ0$ both bounds hold in $\langle a,b\rangle_M=a^\top Mb$.
\textbf{Unequal covariances.}\label{app:rem:cov}
If $p_\sigma(\xtc\mid\xsc,c^\pm)=\mathcal N(\mu^\pm,C^\pm)$ with $\fop{(C^\pm)^{-1}-C_\sigma^{-1}}\le\zeta$ and $\|\xtc-\mu^\pm\|\le R$, then $\|\gtc-u\|\le2\zeta R$, and Lemma~\ref{app:lem:learned} holds with $e+2\zeta R$ in place of $e$, so a small covariance gap costs little alignment in practice.
\begin{remark}[What the diagnostics test]
\label{app:rem:diag}
Let $\hat\rho=\|\hat g^{\mathrm{sc}}\|/\|u\|$ and $\hat e=\|\hat g^{\mathrm{tc}}-u\|/\|u\|<1$. Bounding $\langle\hat g,\fubar\rangle$ and $\|\hat g\|$ on both sides, with $\hat g^{\mathrm{tc}}=u+r$ and $\|r\|=\hat e\|u\|$, gives
\[
\frac{1-\hat e}{\sqrt{\hat\rho^2+(1+\hat e)^2}}\;\le\;\fcos(\hat g,\fubar)\;\le\;\frac{1+\hat e}{\sqrt{\hat\rho^2+(1-\hat e)^2}},
\]
with both sides equal to $(1+\hat\rho^2)^{-1/2}$ at $\hat e=0$. The measured cosine thus depends on $\hat\rho$, which tests Assumption~\ref{asm:local}(a), and on $\hat e$, which tests (b). Sec.~\ref{sec:exp} reports $\hat\rho$ and the cosine, which together bound $\hat e$ from below through this inequality: a cosine below $(1+\hat\rho^2)^{-1/2}$ can only come from a deviation of the learned task-critical block from the reference direction $u$, which combines the estimation error of the learned field with the error of the fitted reference.
\end{remark}

\subsection{Contaminated Failure Pools}
\label{app:contam}

Let the failure pool mix \LM and off-scaffold executions, $p^-_\sigma=(1-\alpha)p^{\mathrm{lm}}_\sigma+\alpha p^{\mathrm{off}}_\sigma$.
Then $s_-=(1-\omega)\,s_-^{\mathrm{lm}}+\omega\,s_-^{\mathrm{off}}$ with responsibility $\omega(x)=\alpha\,p^{\mathrm{off}}_\sigma(x)/p^-_\sigma(x)$, so $g_\sigma-g^{\mathrm{lm}}_\sigma=-\omega\,(s_-^{\mathrm{off}}-s_-^{\mathrm{lm}})$ vanishes wherever $\omega$ does, that is, away from the off-scaffold executions.
\begin{remark}[Contamination raises $\sratio$ and dilutes $u$]
\label{rem:contam}
(1)~Off-scaffold executions leave the envelope early, so their score departs from $s_-^{\mathrm{lm}}$ in the scaffold block; where $\omega$ is large, this increases $\delta$ and $\sratio$.
(2)~If both components satisfy Assumption~\ref{asm:local}(b) with the same $C_\sigma$, then $\gtc=(1-\omega)\,u^{\mathrm{lm}}+\omega\,u^{\mathrm{off}}$ with $u^{\mathrm{lm}}=C_\sigma^{-1}(\mu^+-\mu^{\mathrm{lm}})$ and $u^{\mathrm{off}}=C_\sigma^{-1}(\mu^+-\mu^{\mathrm{off}})$, so the \LM direction keeps weight $1-\omega$.
(3)~The null branch also contains the failure pool, so by Prop.~\ref{prop:gain} contamination changes the attraction term $(1-q_\sigma)g_\sigma$ as well, although attraction alone never queries the failure branch.
\end{remark}

\subsection{Boundary Information}
\label{app:info}

The Fisher information of a logistic label, the classical argument behind uncertainty sampling~\citep{mackay1992information,settles2009active}, explains why labels near the success boundary carry the information that the contrast uses.
Let $d_\theta(z)=d_0(z)-\theta$ be the signed distance of a trajectory embedding $z$ to a local outcome boundary with offset $\theta$, negative on the success side, and $P(c^+\mid z;\theta)=\fsig(-\beta d_\theta(z))$ with sharpness $\beta>0$.
\begin{lemma}[Boundary information]
\label{app:lem:info}
One outcome label carries Fisher information $\mathcal I(d)=\beta^2/\bigl(4\cosh^2(\beta d/2)\bigr)\le\min\{\beta^2/4,\;\beta^2e^{-\beta|d|}\}$ about $\theta$. If all labels are successes, the log-likelihood is strictly increasing in $\theta$ and has no finite maximizer.
\end{lemma}
\begin{proof}
With $q_\theta=\fsig(-\beta d_\theta)$, $\partial_\theta q_\theta=\beta q_\theta(1-q_\theta)$, so $\mathcal I=(\partial_\theta q_\theta)^2/[q_\theta(1-q_\theta)]=\beta^2q_\theta(1-q_\theta)=\beta^2/\bigl(4\cosh^2(\beta d/2)\bigr)$, and $(1+e^{a})^2\ge e^{2a}$ gives the tail. With successes only, $\sum_i\log\fsig\bigl(\beta(\theta-d_0(z_i))\bigr)$ increases in $\theta$.
\end{proof}
\begin{remark}[Scope]
\label{app:rem:info}
Information adds over trajectories, and failures carry most of it because successes lie mostly inside the success region. Under Assumption~\ref{asm:local}(b) with $C_\sigma=C_0+\sigma^2I$, the posterior logit at $\sigma\to0$ has gradient $u_0=C_0^{-1}\Delta\mu$, so $\beta=\|u_0\|$: sharp boundaries make labels informative and, by lowering $\sratio$, keep the contrast aligned. App.~\ref{app:experiments} fits $\beta$ on held-out robot outcomes.
\end{remark}

\subsection{Long-Horizon Extension}
\label{app:stage}

This extension explains why CALM, trained with trajectory labels only, still acts on the stage where a failure begins. Split a trajectory latent into stages $x=(x^{(1)},\dots,x^{(S)})$ with prefix $h_k=(x^{(1)},\dots,x^{(k-1)})$. The stage-local contrast $g^{\mathrm{loc}}_k=s^+_k-s^-_{k,k}$ compares, under the same prefix, the stage-$k$ score of successes with that of failures whose onset is stage $k$; if Assumption~\ref{asm:local} holds for $x^{(k)}$ given $h_k$, Prop.~\ref{prop:align} applies to it with ratio $\sratio_k=\delta_k/\|u_k\|$. Trajectory labels never expose onset-conditioned densities, so $g^{\mathrm{loc}}_k$ is only a target, and the proposition bounds how close the trajectory-level contrast comes to this stage-local target.
\begin{proposition}[What the trajectory-level contrast sees in stage $k$]
\label{app:prop:fulltraj}
Let $G=\nabla_x\log(p^+_\sigma/p^-_\sigma)$ under trajectory labels and $s^-_{\mathrm{mix},k}$ the stage-$k$ failure score with unknown onset. The stage-$k$ block of $G$ is $g^{\mathrm{loc}}_k+a_k+b_k$, with latent-onset term $a_k=s^-_{k,k}-s^-_{\mathrm{mix},k}$ and suffix coupling $b_k=\nabla_{x^{(k)}}\log\bigl(p_\sigma(x^{>k}\mid x^{\le k},c^+)/p_\sigma(x^{>k}\mid x^{\le k},c^-)\bigr)$. If the onset posterior puts weight at least $1-\nu$ on stage $k$ and other onsets change the stage-$k$ score by at most $B_k$, then $\|a_k\|\le\nu B_k$. Let $\eta_k<\|u_k\|$ bound the task-critical part of $a_k+b_k$, $\bar\delta_k$ the scaffold part of the stage-$k$ block, and $\delta_{<k},\delta_{>k}$ the blocks of the other stages. With $\tilde u_k$ equal to $u_k$ in the task-critical coordinates of stage $k$ and zero elsewhere,
\[
\fcos(G,\tilde u_k)\;\ge\;\frac{\|u_k\|-\eta_k}{\sqrt{\|u_k\|^2+\bar\delta_k^2+\delta_{<k}^2+\delta_{>k}^2}+\eta_k}.
\]
\end{proposition}
\begin{proof}
Differentiate $\log p_\sigma(x\mid c)=\log p_\sigma(x^{<k}\mid c)+\log p_\sigma(x^{(k)}\mid h_k,c)+\log p_\sigma(x^{>k}\mid x^{\le k},c)$ in $x^{(k)}$: the prefix term vanishes, the middle terms give $g^{\mathrm{loc}}_k+a_k$, and the suffix terms give $b_k$. The failure density is a mixture over onsets, so $s^-_{\mathrm{mix},k}$ is the responsibility-weighted average of the $s^-_{j,k}$, and terms with $j\ne k$ carry total weight at most $\nu$. The angle bound follows as in Lemma~\ref{app:lem:learned}, with $a_k+b_k$ as the error and the blocks of the other stages in the norm.
\end{proof}
The bound makes two predictions, which App.~\ref{app:sim} tests on RoboCasa composites with oracle and shuffled stage masks.
(1)~Stages that a failure shares with successes contribute small blocks, so the stage-agnostic contrast already points at the onset stage.
(2)~Masking $G$ to the correct stage removes $\delta_{<k}$ and $\delta_{>k}$ and tightens the bound, whereas a mask on a wrong stage discards $u_k$.


\section{Last-Mile Audit Protocol}
\label{app:measurement}\label{app:measure}

This appendix specifies the audit of Sec.~\ref{sec:lastmile:audit} and applies it to our corpus (Tab.~\ref{tab:prevalence}), to constructed off-scaffold executions, and to public real-robot and simulated data.

\begin{table}[ht]
  \centering
  \caption{\textbf{\Lm audit of our real-robot failures.} \Lm over procedure-complete failures under task-specification tolerances, and mean pre-retract coverage; App.~\ref{app:public} gives REASSEMBLE.}
  \label{tab:prevalence}
  \vspace{-3mm}
  \small
  \setlength{\tabcolsep}{4pt}
  \begin{tabularx}{\linewidth}{>{\raggedright\arraybackslash}X *{7}{>{\centering\arraybackslash}p{0.075\linewidth}}}
    \toprule
    & Tube & Peg & Card & Cup-H & Block & Cup-S & \textbf{All} \\
    \midrule
    \multicolumn{8}{l}{\textbf{Ours: teleoperated failures}} \\
    \Lm{} / procedure-complete
      & \res{prev.teleop.def.tube.k}/\res{prev.teleop.def.tube.n}
      & \res{prev.teleop.def.peg.k}/\res{prev.teleop.def.peg.n}
      & \res{prev.teleop.def.card.k}/\res{prev.teleop.def.card.n}
      & \res{prev.teleop.def.cuph.k}/\res{prev.teleop.def.cuph.n}
      & \res{prev.teleop.def.blks.k}/\res{prev.teleop.def.blks.n}
      & \res{prev.teleop.def.cups.k}/\res{prev.teleop.def.cups.n}
      & \textbf{\res{prev.teleop.def.all.k}/\res{prev.teleop.def.all.n}} \\
    Pre-retract coverage (\%)
      & \res{cov.teleop.def.tube.mean} & \res{cov.teleop.def.peg.mean} & \res{cov.teleop.def.card.mean}
      & \res{cov.teleop.def.cuph.mean} & \res{cov.teleop.def.blks.mean} & \res{cov.teleop.def.cups.mean}
      & \textbf{\res{cov.teleop.def.all.mean}} \\
    \bottomrule
  \end{tabularx}
\end{table}

\subsection{Audit Algorithm}
\label{app:measure:algo}

The same algorithm scores our teleoperated failures, the constructed executions, and every public corpus, per task and per tolerance rule.
Positions are in centimeters, and a rotation residual is the rotation vector of $\bar R_k^{\top}R_k$ in degrees, in the scaffold's tool frame.

\begin{center}
\fbox{\begin{minipage}{\dimexpr\linewidth-2\fboxsep-2\fboxrule\relax}
\small
\textbf{Audit of one task.}
\emph{Input:} successes $\mathcal S$, procedure-complete failures $\mathcal F$, and optional control executions, each with poses $x_{0:T}=(p_t,R_t)_{t\le T}$ and anchors $t_1<t_2$. Constants: $K{=}400$, $W{=}10$, threshold $0.6$.
\begin{enumerate}[leftmargin=*,itemsep=1pt,parsep=0pt,topsep=3pt,partopsep=0pt]
  \item \emph{Resampling.} Split each trajectory into approach $[0,t_1)$, interaction $[t_1,t_2)$, and retract $[t_2,T]$. Resample each phase to a fixed number of steps set by the median phase fractions of $\mathcal S$: $K$ steps in total, $K_{t_2}$ of them before release.
  \item \emph{Scaffold.} At each step $k$, $\bar p_k$ is the mean success position and $\bar R_k$ the chordal mean success rotation; the residual is $e_k(x)=\bigl(p_k-\bar p_k,\ \log(\bar R_k^{\top}R_k)^{\vee}\bigr)\in\mathbb R^{6}$.
  \item \emph{Tolerance} $\sigma_k\in\mathbb R^6$, from one of three rules.
  \emph{Specification} (our tasks): fixed per task, phase, and degree of freedom (Tab.~\ref{tab:residuals}).
  \emph{stepwise95} (public corpora): per-step RMS of $e_k$ over $\mathcal S$, smoothed over $\pm10$ steps within the phase, floored at $0.05$\,cm and $0.25^\circ$, and scaled per phase so that 95\% of success samples lie inside.
  \emph{joint95} (comparison): as stepwise95 with one shape per phase.
  \item \emph{Distance and divergence.} $d_k(x)=\|e_k(x)\oslash\sigma_k\|$, so $d_k\le1$ inside the envelope; $k_{\mathrm{div}}$ is the first $k\le K_{t_2}{-}W$ with $d_{k'}>1$ for all $k\le k'<k{+}W$, and $K_{t_2}$ if there is none.
  \item \emph{Scores.} $\cint=k_{\mathrm{div}}/K_{t_2}$ (Eq.~\eqref{eq:cint}); a procedure-complete trajectory is \LM if $\cint\ge0.6$. The terminal residual is $\|p_k-\bar p_k\|$ at the last pre-retract step, and the pre-retract RMS distance is $d_{\mathrm{traj}}=\bigl(K_{t_2}^{-1}\sum_{k\le K_{t_2}}d_k^2\bigr)^{1/2}$ in tolerance units.
  \item \emph{Held-out successes} (success-defined rules). For each $s\in\mathcal S$, refit scaffold and tolerance on $\mathcal S\setminus\{s\}$ and score $s$. The conformance ratio is $\cratio=\Pr[\cint\ge0.6\mid\mathcal F]\,/\,\Pr[\cint\ge0.6\mid\text{held-out }\mathcal S]$. Controls are scored against the task's scaffold and envelope, and the conservative rate also counts the screened-out failures as not \LM.
\end{enumerate}
\end{minipage}}
\end{center}

\textbf{Anchors and stages.}
On our tasks and on REASSEMBLE, $t_1$ is the onset of the final gripper closure on the object and $t_2$ the onset of its release. In simulation, public object predicates define the windows, and successes still define the tolerances. A multi-stage task gets anchors, a scaffold, and an envelope per stage, and the audit runs per stage.

\textbf{Tolerance sources and intervals.}
Task specifications fix what a task tolerates, so on our tasks the \LM rate is read directly. A success-defined envelope passes a share of successes set by how tightly they agree, and $\cratio$ removes this dependence by scoring held-out successes under the same rule. We fixed stepwise95 from the spread of successes before computing any failure statistic and apply it unchanged to every public source, including the controls.
Rates carry Wilson 95\% intervals; intervals for $\cratio$ come from a percentile bootstrap with \res{prev.cfg.def.all.boot_b} replicates, which resamples recordings on REASSEMBLE, where failures cluster within a session, and trajectories within each task elsewhere.

\subsection{Our Corpus}
\label{app:measure:collection}

\textbf{Collection and procedure screen.}
Experienced operators teleoperate the Franka FR3 with a leader arm. Each task follows one fixed procedure: approach, grasp, carry, insert, slot, hang, or stack, release, and retract. Every attempt receives a terminal success or failure label under success criteria fixed before collection, and this label is the only supervision that CALM uses.
Four event rules remove attempts without a complete procedure; they read the logged events and never the audit metric: an \emph{early drop} (the object leaves the gripper before the target), a \emph{missed target}, an \emph{interruption} of the recording before release, and a \emph{reset} of the scene before release.
Of \res{corpus.teleop.def.all.n_raw} attempts (\res{corpus.teleop.def.all.n_succ} successes and \res{corpus.teleop.def.all.n_fail} failures), the screen removes \res{corpus.teleop.def.all.n_excl}: \res{corpus.teleop.def.all.excl_drop} early drops, \res{corpus.teleop.def.all.excl_miss} missed targets, \res{corpus.teleop.def.all.excl_int} interruptions, and \res{corpus.teleop.def.all.excl_reset} resets. The retained \res{corpus.teleop.def.all.n_ret} trajectories hold \res{corpus.teleop.def.all.n_retf} procedure-complete failures. Training draws 40S+10F per task from them by fixed trajectory lists; no audit statistic enters this selection.

\textbf{Tolerances.}
Tab.~\ref{tab:residuals} lists the specification tolerances, fixed per task and phase before any failure was inspected: loose during the approach and tight at contact, down to a few millimeters and degrees on the tightest tasks. It also lists the largest residual of the failures after divergence, the worst departure inside the task-critical window, which Fig.~\ref{fig:teaser}b draws normalized by the cross-task maxima.

\begin{table}[t]
  \centering
  \caption{\textbf{Specification tolerances and residuals of our tasks.} Tolerances per phase in $(x,y,z)$ and (roll, pitch, yaw). Residuals: largest deviation after divergence; bold: cross-task maximum.}
  \label{tab:residuals}
  \vspace{-3mm}
  \small
  \setlength{\tabcolsep}{3.5pt}
  \begin{tabularx}{\linewidth}{l *{4}{>{\centering\arraybackslash}X} l c c}
\toprule
\multirow{2}{*}{Task} & \multicolumn{4}{c}{Max.\ residual (cm, $^\circ$)} & \multicolumn{3}{c}{Stage tolerance} \\
\cmidrule(lr){2-5}\cmidrule(lr){6-8}
 & Pos & Roll & Pitch & Yaw & Phase & $\sigma_{\mathrm{pos}}$ (cm) & $\sigma_{\mathrm{rot}}$ ($^\circ$) \\
\midrule
\multirow{2}{*}{Tube} & \multirow{2}{*}{\res{resid.max.def.tube.pos}} & \multirow{2}{*}{\textbf{\res{resid.max.def.tube.roll}}} & \multirow{2}{*}{\textbf{\res{resid.max.def.tube.pitch}}} & \multirow{2}{*}{\res{resid.max.def.tube.yaw}} & Approach & \res{tol.approach.def.tube.pos} & \res{tol.approach.def.tube.rot} \\
 & & & & & Transit/interact & \res{tol.interact.def.tube.pos} & \res{tol.interact.def.tube.rot} \\
\addlinespace[2pt]
\multirow{2}{*}{Peg} & \multirow{2}{*}{\res{resid.max.def.peg.pos}} & \multirow{2}{*}{\res{resid.max.def.peg.roll}} & \multirow{2}{*}{\res{resid.max.def.peg.pitch}} & \multirow{2}{*}{\res{resid.max.def.peg.yaw}} & Approach & \res{tol.approach.def.peg.pos} & \res{tol.approach.def.peg.rot} \\
 & & & & & Transit/interact & \res{tol.interact.def.peg.pos} & \res{tol.interact.def.peg.rot} \\
\addlinespace[2pt]
\multirow{2}{*}{Card} & \multirow{2}{*}{\res{resid.max.def.card.pos}} & \multirow{2}{*}{\res{resid.max.def.card.roll}} & \multirow{2}{*}{\res{resid.max.def.card.pitch}} & \multirow{2}{*}{\textbf{\res{resid.max.def.card.yaw}}} & Approach & \res{tol.approach.def.card.pos} & \res{tol.approach.def.card.rot} \\
 & & & & & Transit/interact & \res{tol.interact.def.card.pos} & \res{tol.interact.def.card.rot} \\
\addlinespace[2pt]
\multirow{2}{*}{Cup-H} & \multirow{2}{*}{\res{resid.max.def.cuph.pos}} & \multirow{2}{*}{\res{resid.max.def.cuph.roll}} & \multirow{2}{*}{\res{resid.max.def.cuph.pitch}} & \multirow{2}{*}{\res{resid.max.def.cuph.yaw}} & Approach & \res{tol.approach.def.cuph.pos} & \res{tol.approach.def.cuph.rot} \\
 & & & & & Transit/interact & \res{tol.interact.def.cuph.pos} & \res{tol.interact.def.cuph.rot} \\
\addlinespace[2pt]
\multirow{2}{*}{Block} & \multirow{2}{*}{\res{resid.max.def.blks.pos}} & \multirow{2}{*}{\res{resid.max.def.blks.roll}} & \multirow{2}{*}{\res{resid.max.def.blks.pitch}} & \multirow{2}{*}{\res{resid.max.def.blks.yaw}} & Approach & \res{tol.approach.def.blks.pos} & \res{tol.approach.def.blks.rot} \\
 & & & & & Transit/interact & \res{tol.interact.def.blks.pos} & \res{tol.interact.def.blks.rot} \\
\addlinespace[2pt]
\multirow{2}{*}{Cup-S} & \multirow{2}{*}{\textbf{\res{resid.max.def.cups.pos}}} & \multirow{2}{*}{\res{resid.max.def.cups.roll}} & \multirow{2}{*}{\res{resid.max.def.cups.pitch}} & \multirow{2}{*}{\res{resid.max.def.cups.yaw}} & Approach & \res{tol.approach.def.cups.pos} & \res{tol.approach.def.cups.rot} \\
 & & & & & Transit/interact & \res{tol.interact.def.cups.pos} & \res{tol.interact.def.cups.rot} \\
\bottomrule
\end{tabularx}%

\end{table}

\textbf{Sensitivity.}
Scaling every specification tolerance by $\times0.5$, $\times1$, and $\times1.5$ barely changes the \LM count (Sec.~\ref{sec:lastmile:audit}).
Mean pre-retract coverage is then \res{cov.teleop.x050.all.mean}, \res{cov.teleop.x100.all.mean}, and \res{cov.teleop.x150.all.mean}\% for natural failures against \res{cov.offown.x050.all.mean}, \res{cov.offown.x100.all.mean}, and \res{cov.offown.x150.all.mean}\% for constructed executions: the tolerances set the absolute numbers, and natural failures keep roughly twice the coverage of constructed executions at every scale.

\subsection{Constructed Off-Scaffold Executions}
\label{app:measure:constructed}

Constructed executions are a stress set whose membership is fixed by how they were produced, before any metric is computed; the audit never selects or removes a member.
Ours are \res{dist.offown.def.all.n} executions, 10 per task, each a scripted replay of a held-out success of the same task. The replay is unchanged until the gripper closes; a fixed offset in translation, height, or rotation, of 3 to 9 times the interaction tolerance of the task, is then ramped in and held until release. All \res{dist.offown.def.all.n} executions fail under the success criterion of their task. They enter training only in the failure-source and contamination experiments (Sec.~\ref{sec:exp:data}).
Their pre-retract distance has an interquartile range of \res{dist.offown.def.all.q1}--\res{dist.offown.def.all.q3} tolerance units, against \res{dist.teleop.def.all.q1}--\res{dist.teleop.def.all.q3} for procedure-complete failures, so the two interquartile ranges do not overlap.
A \LM failure with a short terminal miss can combine high coverage with a $d_{\mathrm{traj}}$ slightly above one, since $d_{\mathrm{traj}}$ averages the whole window.
Two public control sets play the same role in App.~\ref{app:public}: \emph{wrong-target successes}, successful REASSEMBLE insertions into the nearest other hole scored against the scaffold and envelope of the task, and the \res{prev.toss.meta.all.n} \emph{tosses} of robomimic Can-Paired, in which the operator grasps the can and deliberately tosses it out of the workspace.

\subsection{Public-Data Audit}
\label{app:public}

We apply the audit, with the thresholds used on our corpus, to public corpora whose failures we did not produce: REASSEMBLE~\citep{sliwowski2025reassemble}, haptic teleoperation of insertions on a real Franka FR3, where \res{prev.rea.sw95.all.k} of \res{prev.rea.sw95.all.n} failed insertions pass against \res{prev.rea.sw95.all.loo_k} of \res{prev.rea.sw95.all.loo_n} held-out successes ($\cratio={}$\res{prev.rea.sw95.all.gamma}), and, as the exploration contrast, the robomimic Can-MG rollouts of a reinforcement-learning agent at several points of its training~\citep{mandlekar2021matters}.

\textbf{REASSEMBLE units and anchors.}
We read the proprioceptive streams from a public LeRobot port of the dataset at \res{prev.rea.meta.all.fps} frames per second, in the frame of the assembly board registered per recording; successful release points scatter by a median of \res{prev.rea.meta.all.regmm}\,mm around their task median, which bounds operator variation and registration error together.
A unit is a successful pick followed directly by the insertion of the same object, and the insertion label is its outcome; $t_1$ is the onset of the final gripper closure of the pick, and $t_2$ the onset of release, when the gripper opens by more than \res{prev.cfg.def.all.relmm}\,mm.
Each of the \res{prev.rea.meta.all.ntask} tasks has enough successes to fit its own scaffold and envelope.

\textbf{Screening and released failures.}
Of the \res{prev.rea.meta.all.nfail_all} failed insertions, \res{prev.rea.meta.all.nexcl} lack a complete procedure: \res{prev.rea.meta.all.excl_retry} are retries without a new grasp, \res{prev.rea.meta.all.excl_nopick} have no preceding pick, and \res{prev.rea.meta.all.excl_pickfail} follows a failed pick.
The same rules remove \res{prev.rea.meta.all.nexcl_s} successes, and conservative accounting leaves \res{prev.rea.sw95.all.cons_k} of \res{prev.rea.sw95.all.cons_n} failed insertions \LM (\res{prev.rea.sw95.all.cons}\%).
In \res{prev.rea.meta.all.norel} of the \res{prev.rea.sw95.all.n} procedure-complete failures the operator keeps holding the object and retries in a new segment, so $t_2$ falls at the annotated end of the attempt.
Without these units, and with every envelope refit, \res{prev.rea.sw95rel.all.k} of \res{prev.rea.sw95rel.all.n} released failures are \LM (\res{prev.rea.sw95rel.all.rate}\%) against \res{prev.rea.sw95rel.all.loo}\% of held-out successes ($\cratio={}$\res{prev.rea.sw95rel.all.gamma}, 95\% CI [\res{prev.rea.sw95rel.all.gamma_lo}, \res{prev.rea.sw95rel.all.gamma_hi}]).
They end \res{prev.rea.sw95.all.resid_rel}\,cm from the scaffold, as close as held-out successes (\res{prev.rea.sw95.all.resid_s}\,cm): each released failure misses at contact, after an otherwise correct motion.

\textbf{A per-step envelope.}
Successes grasp each object wherever it lies and converge on one hole: the per-task spread of the grasp location has a median of \res{prev.rea.meta.all.grasp_x} and \res{prev.rea.meta.all.grasp_y}\,cm in $x$ and $y$, against \res{prev.rea.meta.all.rel_x} and \res{prev.rea.meta.all.rel_y}\,cm at release.
The stepwise95 envelope follows this spread step by step.
A phase-constant envelope (joint95) carries the grasp spread into the interaction phase, where its semi-axes of \res{prev.rea.meta.all.tol_min} to \res{prev.rea.meta.all.tol_max}\,cm far exceed the \res{prev.rea.meta.all.nn_min} to \res{prev.rea.meta.all.nn_max}\,cm between neighboring holes; it gives a similar ratio for failed insertions ($\cratio={}$\res{prev.rea.j95.all.gamma}) but also passes \res{prev.wrongtgt.j95.all.rate}\% of wrong-target successes.

\textbf{Wrong-target control and per-task results.}
Wrong-target successes (App.~\ref{app:measure:constructed}) have a median $\cint$ of \res{prev.wrongtgt.sw95.all.cint_med_f}, against \res{prev.rea.sw95.all.cint_med_f} for failed insertions, so they leave the envelope early in the approach, and they end \res{prev.wrongtgt.sw95.all.resid_f}\,cm from the scaffold.
Tab.~\ref{tab:rea-task} lists every insertion task; per-task failure counts are small, so the finding rests on the pooled rate, whose recording-level bootstrap over \res{prev.rea.meta.all.nrec} recordings bounds the failure-minus-success difference to [\res{prev.rea.sw95.all.dlo}, \res{prev.rea.sw95.all.dhi}] points.
Failed peg insertions pass at least as often as held-out successes in seven of the eight peg tasks, whereas connector and bolt insertions account for the largest failure residuals of the corpus.

\begin{table}[t]
  \centering
  \caption{\textbf{REASSEMBLE audit per insertion task.} Passing over scored trajectories (stepwise95); median terminal residuals of failures (F) and held-out successes (S); gap to the nearest other hole.}
  \label{tab:rea-task}
  \vspace{-3mm}
  \small
  \setlength{\tabcolsep}{3.5pt}
  \begin{tabularx}{\linewidth}{l *{7}{>{\centering\arraybackslash}X}}
\toprule
\multirow{2}{*}{Insert task} & \multirow{2}{=}{\centering $n_S$} & \multirow{2}{=}{\centering $n_F$} & \multicolumn{3}{c}{stepwise95, passing\,/\,scored} & \multirow{2}{=}{\centering Resid.\ F\,/\,S (cm)} & \multirow{2}{=}{\centering Nearest hole (cm)} \\
\cmidrule(lr){4-6}
 & & & \Lm{} failures & Held-out successes & Wrong-target successes & & \\
\midrule
BNC & 47 & 23 & 15/23 & 28/47 & 0/46 & 3.61\,/\,1.23 & 6.9 \\
Bolt 4 & 45 & 23 & 9/23 & 30/45 & 0/48 & 4.93\,/\,1.02 & 10.8 \\
D-SUB & 50 & 8 & 7/8 & 30/50 & 4/39 & 3.10\,/\,1.16 & 8.2 \\
Ethernet & 47 & 18 & 10/18 & 31/47 & 8/50 & 3.94\,/\,1.51 & 10.2 \\
Large gear & 57 & 6 & 1/6 & 43/57 & 4/50 & 2.34\,/\,1.33 & 4.5 \\
Medium gear & 50 & 8 & 6/8 & 41/50 & 0/47 & 3.19\,/\,1.32 & 3.7 \\
Round peg 1 & 46 & 10 & 9/10 & 32/46 & 0/47 & 1.42\,/\,1.16 & 6.9 \\
Round peg 2 & 47 & 10 & 10/10 & 35/47 & 5/45 & 1.30\,/\,1.23 & 7.4 \\
Round peg 3 & 45 & 13 & 8/13 & 34/45 & 8/46 & 1.43\,/\,1.35 & 7.6 \\
Round peg 4 & 48 & 7 & 7/7 & 40/48 & 7/50 & 1.30\,/\,0.98 & 8.2 \\
Small gear & 47 & 6 & 5/6 & 41/47 & 1/50 & 2.24\,/\,1.14 & 3.7 \\
Square peg 1 & 39 & 17 & 15/17 & 27/39 & 26/55 & 1.01\,/\,1.15 & 7.6 \\
Square peg 2 & 50 & 11 & 7/11 & 30/50 & 0/47 & 2.26\,/\,1.20 & 7.7 \\
Square peg 3 & 46 & 12 & 9/12 & 33/46 & 13/55 & 2.25\,/\,1.33 & 6.8 \\
Square peg 4 & 45 & 14 & 13/14 & 34/45 & 10/47 & 1.70\,/\,1.36 & 7.4 \\
USB & 47 & 18 & 11/18 & 38/47 & 7/45 & 4.87\,/\,1.10 & 8.6 \\
Waterproof & 55 & 8 & 5/8 & 40/55 & 1/46 & 4.33\,/\,0.90 & 6.8 \\
\midrule
All & 811 & 212 & 147/212 & 587/811 & 94/813 & 2.47\,/\,1.20 & 3.7\textendash10.8 \\
\bottomrule
\end{tabularx}

\end{table}

\textbf{Exploration failures conform less than successes.}
Can-MG holds \res{prev.canmg.meta.all.nroll} rollouts of a SAC agent saved at 13 checkpoints, grouped in training order into blocks of \res{prev.canmg.meta.all.blocksize}.
The agent's gripper commands switch a median of \res{prev.canmg.meta.all.gsw} times per rollout, so object predicates set the anchors: $t_1$ when the can is lifted at least \res{prev.canmg.meta.all.lift_cm}\,cm and held within \res{prev.canmg.meta.all.hold_cm}\,cm of the end effector, and $t_2$ when it is next more than \res{prev.canmg.meta.all.rel_cm}\,cm away.
Of the \res{prev.canmg.meta.all.nfail_all} failures, \res{prev.canmg.sw95.all.n} are procedure-complete (the others never lift the can, hold it until the horizon, or have degenerate anchors), and held-out successes are a fixed random \res{prev.canmg.meta.all.loo_sub} of the \res{prev.canmg.meta.all.nsucc} procedure-complete successes.
These failures are \LM at \res{prev.canmg.sw95.all.rate}\% against \res{prev.canmg.sw95.all.loo}\% for held-out successes ($\cratio={}$\res{prev.canmg.sw95.all.gamma}, 95\% CI [\res{prev.canmg.sw95.all.gamma_lo}, \res{prev.canmg.sw95.all.gamma_hi}]) and end \res{prev.canmg.sw95.all.resid_f}\,cm from the scaffold, against \res{prev.canmg.sw95.all.resid_s}\,cm.
Over training, successes rise from none in the earliest \res{prev.canmg.meta.all.nzero} blocks to \res{prev.canmg.meta.all.last_rate}\% in the last, and the median $\cint$ of failures rises with them, yet the \LM share of every block stays below the pooled held-out success rate: as the agent improves, its failures move toward the scaffold.

\textbf{Can-Paired tosses and sensitivity.}
\label{app:measure:secondary}
Coverage records \emph{when} a trajectory leaves the envelope, and the terminal residual \emph{where} it ends. On Can-Paired the approach fills \res{prev.toss.meta.all.approach}\% of the pre-retract window, so \res{prev.toss.sw95.all.k} of the \res{prev.toss.sw95.all.n} tosses still reach $\cint\ge0.6$, but none ends within the 95\% quantile of the terminal residuals of held-out successes (\res{prev.toss.sw95.all.resid_f} against \res{prev.toss.sw95.all.resid_s}\,cm).
Scaling every tolerance by $\times$\res{prev.cfg.def.all.scale_lo} to $\times$\res{prev.cfg.def.all.scale_hi} and setting $W$ between \res{prev.cfg.def.all.w_lo} and \res{prev.cfg.def.all.w_hi} steps moves the absolute rates, since the envelope sits at a fixed quantile of the success spread, but in every setting and under both rules REASSEMBLE failures conform more than Can-MG failures and more than wrong-target successes.

\section{Implementation Details}
\label{app:implementation}

This appendix gives the configuration of CALM, the implementation of every baseline, control, and variant, and the protocol of the latent diagnostics.
\label{app:impl:face}%
Tab.~\ref{tab:hyper} lists the default configuration; the Cosmos-based baselines and controls share its backbone and optimizer.

\begin{table}[ht]
  \centering
  \caption{\textbf{CALM configuration.} Settings of the default real-robot model; backbone and recipe follow \citet{agarwal2025cosmos} and \citet{kim2026cosmos}.}
  \label{tab:hyper}
  \vspace{-3mm}
  \small
  \setlength{\tabcolsep}{3pt}
  \begin{tabularx}{\linewidth}{l >{\raggedright\arraybackslash}X l >{\raggedright\arraybackslash}X}
    \toprule
    Setting & Value & Setting & Value \\
    \midrule
    \multicolumn{2}{l}{\textbf{Model and data}} & \multicolumn{2}{l}{\textbf{Optimization}} \\
    Backbone & Cosmos-Predict2-2B, Cosmos Policy recipe & Objective & EDM loss, Eq.~\eqref{eq:ocg} only \\
    Outcome tokens & $c^+$, $c^-$, \texttt{[NULL]}, all learned & Iterations & 40K \\
    Outcome dropout & $p_{\mathrm{drop}}{=}0.15$, to \texttt{[NULL]} & Learning rate & $1{\times}10^{-4}$, 1000 warm-up steps \\
    Data per task & 40S+10F, screened pool & Schedule & cosine over 30K steps, then flat \\
    Mini-batch & successes : failures 2:1 & Effective batch size & 192 \\
    Target routing & 70/30, action chunk / future frame & Hardware & 4 NVIDIA H200 \\
    \midrule
    \multicolumn{4}{l}{\textbf{Inference}} \\
    Sampler & EDM, 5 steps, action horizon $H{=}10$ & Guidance & $(2,1)$, two branches \\
    Control & executes two of $H$ waypoints at 10\,Hz; replans at 5\,Hz & Hardware & RTX 4090; timing also on RTX 5090 \\
    \bottomrule
  \end{tabularx}
\end{table}

\subsection{Baselines, Controls, and Variants}
\label{app:impl:baselines}

\textbf{Success-only and imitation.}
Every method draws its 50S or 40S+10F from the same per-task corpus, with failures from the procedure-screened pool (App.~\ref{app:measurement}).
Cosmos Policy~\citep{kim2026cosmos} is the configuration of Tab.~\ref{tab:hyper} without outcome tokens, and $\pi_{0.5}$~\citep{black2025pi_05} is fine-tuned on the same 50S.
Cosmos Policy on 40S trains on the successes of the 40S+10F set and isolates the success count.
The mixed-imitation rows train both policies on the pooled 40S+10F and imitate every failure as a demonstration, with no outcome label.

\textbf{Preference.}
Best-of-$N$ samples $N{=}5$ candidate action chunks per call from Cosmos Policy on 40S+10F and executes the one scored highest by an outcome predictor learned from the same trajectories.
DPO starts from $\pi_{0.5}$ fine-tuned on the 40 successes of the same 40S+10F set, which also serves as the frozen reference policy, and optimizes it on success--failure pairs of the same task, with the successful trajectory preferred~\citep{rafailov2023direct,zhang2024grape}.

\textbf{Controls without failure data.}
Degenerate outcome-CFG trains on 50S with every trajectory labeled $c^+$ and the outcome dropout of \OCT, and samples outcome guidance toward $c^+$.
Both branches then model the same data, so $q_\sigma\equiv1$ and $s_+-s_\fnull=\nabla_x\log q_\sigma=0$: the row measures what an extra outcome branch adds by itself.
Context-CFG drops the task context to a null context during training on 50S and samples classifier-free guidance on it~\citep{ho2022classifier}, which sharpens the success distribution without any failure.

\textbf{Outcome-classifier control.}
A noise-conditional classifier $q_\phi(c^+\mid x_\sigma,\sigma,\mathrm{ctx})$ on the Cosmos backbone is trained with binary cross-entropy on noised latents of the same 40S+10F.
It guides a Cosmos Policy denoiser $\epsilon_\fnull$ of the pooled 40S+10F with the potential of CALM at $(2,1)$, $\hat\epsilon=\epsilon_\fnull-\sigma\nabla_x[\lambda_+\log q_\phi-\lambda_-\log(1-q_\phi)]=\epsilon_\fnull-\sigma\kappa(x)\nabla_x\hat\ell_\phi$, with classifier logit $\hat\ell_\phi$ and the gain $\kappa$ of Prop.~\ref{prop:gain} at $q_\phi$.
At the population optimum this is the rule of CALM (App.~\ref{app:std}); in practice the two differ in how they estimate it, a classifier on top of a pooled denoiser versus the two conditional branches of a single outcome-conditioned denoiser.

\textbf{Guidance rules and contrast forms.}
Every rule in Tabs.~\ref{tab:family} and~\ref{tab:sweep} reuses the CALM checkpoints and changes only $(\lambda_+,\lambda_-)$ in Eq.~\eqref{eq:cdg}. The action-only variant of Tab.~\ref{tab:wam} routes every training sample to the action target and keeps all other settings of Tab.~\ref{tab:hyper}.
Four variants change how the contrast enters.
(1)~\emph{Without \texttt{[NULL]}}: \OCT trains on $c^+$ and $c^-$ only and samples $2\epsilon_+-\epsilon_-$, which needs no null branch.
(2)~\emph{Hinge} rectifies the contrast element-wise, $\hat\epsilon=\epsilon_\fnull+\lambda\max(0,\epsilon_+-\epsilon_-)$.
(3)~\emph{KL-regularized} and (4)~\emph{reverse-KL} training add $D_{\mathrm{KL}}(p_+\,\|\,p_-)$ or $D_{\mathrm{KL}}(p_-\,\|\,p_+)$ to the \OCT loss, approximated at the current noisy sample in each training step of \OCT.

\subsection{Latent Diagnostics}
\label{app:impl:diag}

\textbf{Field and reference.}
Every diagnostic reads the learned field of the model it describes, $\hat g=(\epsilon_--\epsilon_+)/\sigma$, an estimate of $g_\sigma=s_+-s_-$.
A fixed linearization $J_E$ of the encoder maps the signed physical residual between the success and failure means in the task-critical window to latent tokens, $\Delta\mu_z=J_Er_{\mathrm{phys}}$.
An uncontaminated calibration split, held out from training, fixes $C_\sigma=\Sigma_z+\sigma^2I$ from the clean residual covariance $\Sigma_z$ of the task-critical tokens, $u=C_\sigma^{-1}\Delta\mu_z$, and the scaffold and task-critical token masks shared by all diagnostics.

\textbf{Queries and metrics.}
Queries $(x_\sigma,\sigma,\mathrm{ctx})$ come from trajectories disjoint from the calibration split, with fixed noise draws, at a fixed low-to-mid noise level unless a table names the band.
Each query gives the scaffold ratio $\hat\rho=\|\hat g^{\mathrm{sc}}\|/\|u\|$ and the angle between $\hat g$ and $\fubar=(0,u)$.
Per-task diagnostics use the native Euclidean metric on latent tokens, in which the scaffold and task-critical blocks are orthogonal.
The contamination study uses the covariance metric $\|v\|^2_{C_\sigma}=v^\top C_\sigma v$ with its matching cosine, in which $\|u\|^2=\Delta\mu_z^\top C_\sigma^{-1}\Delta\mu_z$ is the squared Mahalanobis separation of the outcome means, and reports the mean over the six real-robot tasks; both metrics give $\hat\rho<1$ on the natural pool.
Across contamination levels, $u$, $C_\sigma$, the masks, the queries, the noise draws, and the evaluation initializations stay fixed, so each row measures its own learned field against one reference.

\section{Simulation Benchmarks}
\label{app:sim}
\label{app:exp:bench}

This appendix tests whether the gain carries over to public simulation suites, whose contact is cleaner and whose success rates are higher, under matched data, recipe, and compute.

\begin{table}[ht]
  \RawFloats
  \small
  \setlength{\tabcolsep}{3pt}
  \begin{minipage}[t]{0.555\textwidth}
    \caption{\textbf{LIBERO-Spatial.} Success (\%). Controlled rows train on Spatial only with matched recipe, compute, and episodes; the published row is not controlled.}
    \label{tab:bench}
    \vspace{-3mm}
    \renewcommand{\arraystretch}{1.127}
    \begin{tabularx}{\linewidth}{>{\raggedright\arraybackslash}X c c}
\toprule
Method & Data & Succ.\ (\%) \\
\midrule
\multicolumn{3}{l}{\textbf{Controlled}\quad\emph{Spatial-only training}} \\
Cosmos Policy & 450S & \res{lib.cosmos.s450.all.avg} \\
Cosmos Policy & 500S & \res{lib.cosmos.s500.all.avg} \\
Mixed imitation & 450S+50F & \res{lib.mix.s450f50.all.avg} \\
Best-of-$N$ & 450S+50F & \res{lib.bon.s450f50.all.avg} \\
\textbf{CALM} & 450S+50F & \res{lib.face.s450f50.all.avg} \\
\textbf{CALM} & 500S+50F & \textbf{\res{lib.face.s500f50.all.avg}} \\
\midrule
\multicolumn{3}{l}{\textbf{Published}\quad\emph{not controlled}} \\
Cosmos Policy & all four suites & 98.1 \\
\midrule
\multicolumn{3}{l}{\textbf{Low budget}\quad\emph{100 demonstrations}} \\
Cosmos Policy & demos only & \res{lib.cosmos.s100.all.avg} \\
\textbf{CALM} & + policy failures & \textbf{\res{lib.face.s100pf.all.avg}} \\
\bottomrule
\end{tabularx}%

  \end{minipage}\hfill
  \begin{minipage}[t]{0.42\textwidth}
    \caption{\textbf{RoboCasa-24.} Success (\%) over the \res{rc.face.s40f10.all.ntask} atomic tasks, 50 demonstrations per task.}
    \label{tab:robocasa}
    \vspace{-3mm}
    \begin{tabularx}{\linewidth}{>{\raggedright\arraybackslash}X c c}
      \toprule
      Method & Data & Succ.\ (\%) \\
      \midrule
      Cosmos Policy, ours & 50S & \res{rc.cosmos.s50.all.avg} \\
      \rowcolor{slGreen!10}
      \textbf{CALM} & 40S+10F & \textbf{\res{rc.face.s40f10.all.avg}} \\
      Cosmos Policy, published & 50S & 67.1 \\
      \bottomrule
    \end{tabularx}
    \vspace{2mm}
    \caption{\textbf{RoboCasa composites.} Success (\%) by stage count, \res{lhc.cosmos.def.g23.n} episodes per group; oracle and shuffled masks.}
    \label{tab:robocasa-comp}
    \vspace{-3mm}
    \begin{tabularx}{\linewidth}{>{\raggedright\arraybackslash}X c c c c}
\toprule
Stages & Cosmos & CALM & Oracle & Shuffled \\
\midrule
2\textendash3 & \res{lhc.cosmos.def.g23.avg} & \res{lhc.face.def.g23.avg} & \res{lhc.oracle.def.g23.avg} & \res{lhc.shuf.def.g23.avg} \\
4\textendash5 & \res{lhc.cosmos.def.g45.avg} & \res{lhc.face.def.g45.avg} & \res{lhc.oracle.def.g45.avg} & \res{lhc.shuf.def.g45.avg} \\
$\geq$6 & \res{lhc.cosmos.def.g6.avg} & \res{lhc.face.def.g6.avg} & \res{lhc.oracle.def.g6.avg} & \res{lhc.shuf.def.g6.avg} \\
\midrule
\textbf{All} & \res{lhc.cosmos.def.all.avg} & \res{lhc.face.def.all.avg} & \res{lhc.oracle.def.all.avg} & \res{lhc.shuf.def.all.avg} \\
\bottomrule
\end{tabularx}%

  \end{minipage}
\end{table}

\textbf{LIBERO-Spatial.}
On LIBERO-Spatial~\citep{liu2023libero} with equal demonstrations (Tab.~\ref{tab:bench}), CALM on 450S+50F reaches \res{lib.face.s450f50.all.avg}\%, \res{lib.face.s450f50.all.dtot} points above Cosmos Policy on 500S, and adding the same 50 failures to 500S gives \res{lib.face.s500f50.all.avg}\% (\ensuremath{+}\res{lib.face.s500f50.all.dsucc}).
Mixed imitation falls to \res{lib.mix.s450f50.all.avg}\% and Best-of-$N$ reaches \res{lib.bon.s450f50.all.avg}\%, the same ordering as on the real robot.
The published Cosmos Policy reaches 98.1\% with co-training on all four suites and more data and compute~\citep{kim2026cosmos}. The gain is larger where success is lower: at the low budget, the policy's own failures raise success from \res{lib.cosmos.s100.all.avg}\% to \res{lib.face.s100pf.all.avg}\%.

\textbf{RoboCasa-24.}
On RoboCasa~\citep{nasiriany2024robocasa}, CALM trains on 40 successes and 10 policy failures per task.
It gains \res{rc.face.s40f10.all.delta} points over our reproduction of Cosmos Policy and improves success on \res{rc.face.s40f10.all.npos} of the \res{rc.face.s40f10.all.ntask} tasks (Tab.~\ref{tab:robocasa}); the published Cosmos Policy reports 67.1\%~\citep{kim2026cosmos}.

\textbf{RoboCasa composites.}
Tab.~\ref{tab:robocasa-comp} groups twelve composite RoboCasa tasks by their number of stages.
Default CALM, with one label per trajectory, improves over Cosmos Policy in every group, from \res{lhc.cosmos.def.all.avg}\% to \res{lhc.face.def.all.avg}\% overall and from \res{lhc.cosmos.def.g6.avg}\% to \res{lhc.face.def.g6.avg}\% with six or more stages.
Oracle stage masks add a smaller further gain (\res{lhc.oracle.def.all.avg}\%), and masks on shuffled stages fall back to the level of Cosmos Policy (\res{lhc.shuf.def.all.avg}\%).
Both results match the two predictions of App.~\ref{app:stage}: the stage-agnostic contrast gives most of the gain, and the extra gain needs the correct stage.

\textbf{Simulated policy failures are \LM.}
With tolerances set by LIBERO successes and windows set by object predicates (App.~\ref{app:measurement}), a frozen low-budget Cosmos Policy checkpoint produces \res{prev.libero.def.all.n} procedure-complete failures on initializations disjoint from evaluation, of which \res{prev.libero.def.all.k} are \LM, with median $d_{\mathrm{traj}}={}$\res{dist.libero.def.all.med} and \res{dist.libero.def.all.cov}\% coverage; scripted off-scaffold executions give \res{dist.liboff.def.all.med} and \res{dist.liboff.def.all.cov}\%, and \res{prev.liboff.def.all.k} of \res{prev.liboff.def.all.n} pass.
On RoboCasa-24, \res{prev.robocasa.def.all.k} of the \res{prev.robocasa.def.all.n} policy failures used for training are \LM, so in both suites most policy failures lie in the regime where CALM improves over matched controls.

\section{Additional Real-Robot Results}
\label{app:experiments}
\setcounter{topnumber}{3}\setcounter{bottomnumber}{2}\setcounter{totalnumber}{5}
\renewcommand{\bottomfraction}{0.6}\renewcommand{\floatpagefraction}{0.8}

This appendix describes the real-robot tasks and gives the full results behind Sec.~\ref{sec:exp}, together with the latent diagnostics, the inference cost, and the data budget.

\subsection{Tasks and Rollouts}
\label{app:exp:protocol}

\begin{wrapfigure}[15]{r}{0.30\linewidth}
  \vspace{-7.5mm}
  \centering
  \includegraphics[width=\linewidth]{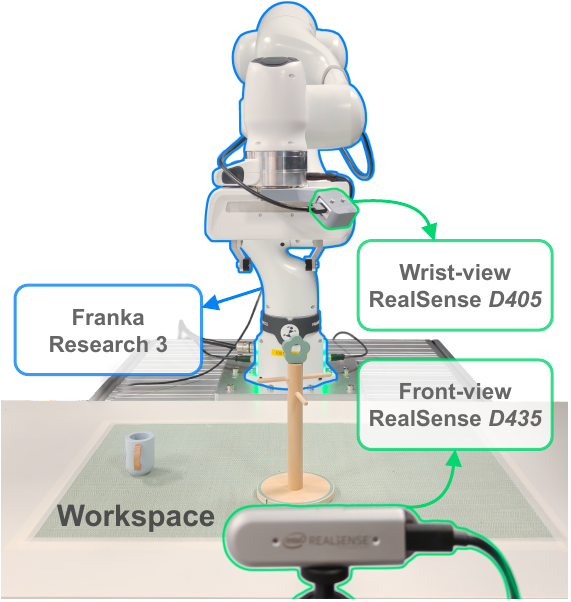}
  \vspace{-5.5mm}
  \caption{\textbf{Setup.} Franka Research 3 with wrist D405 and front D435 cameras.}
  \label{fig:setup}
\end{wrapfigure}
\begin{figure}[t]
  \centering
  \includegraphics[width=\linewidth]{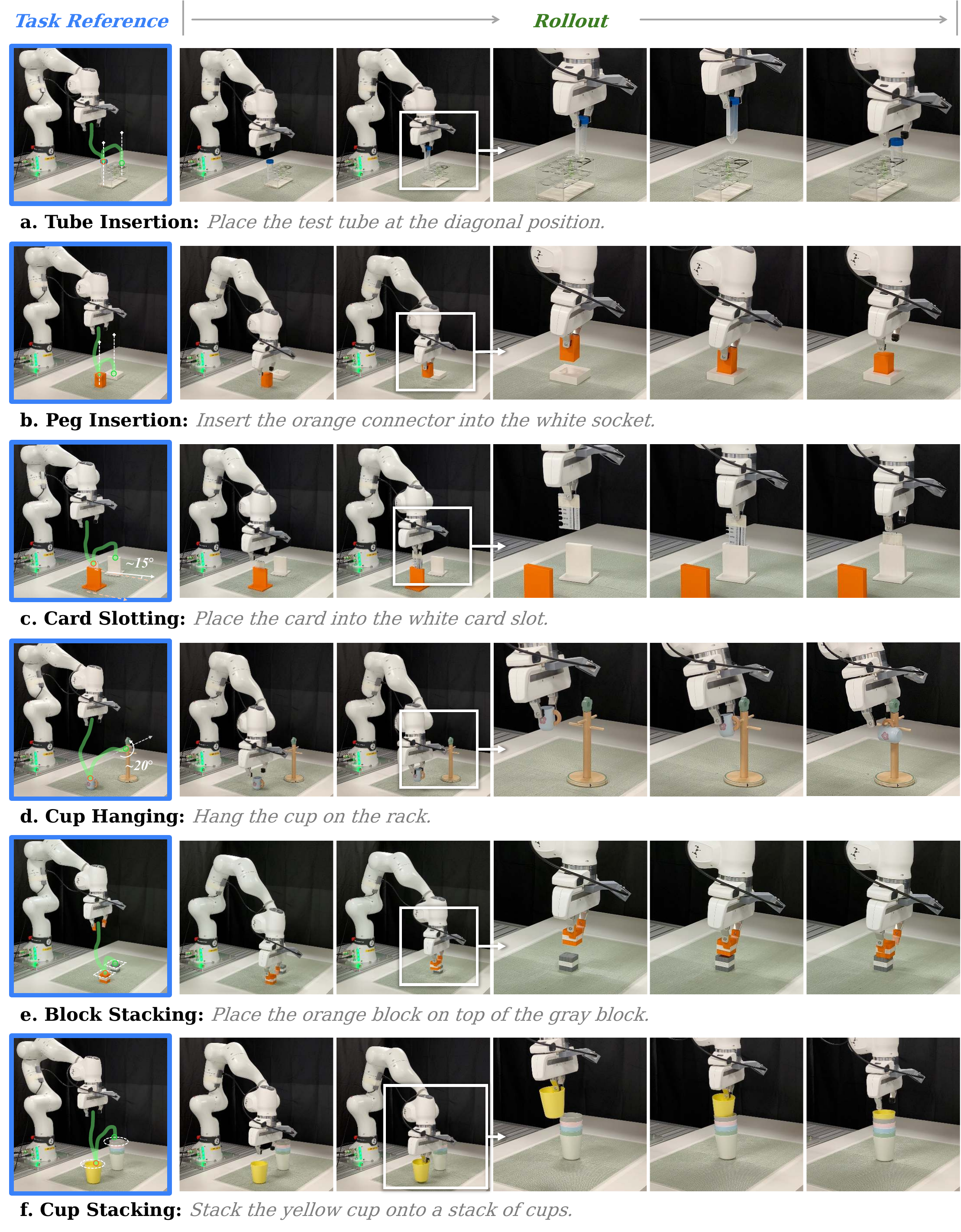}
  \caption{\textbf{Real-robot tasks.} Goal configuration, CALM rollout frames, and instruction per task.}
  \label{fig:tasks}
\end{figure}

\textbf{Tasks.}
All experiments run on the 7-DoF Franka Research 3 arm of Fig.~\ref{fig:setup}, observed by a wrist-mounted RealSense D405 and a front-view RealSense D435.
Four experienced operators teleoperate the arm with a leader--follower interface, follow a fixed procedure per task, and give every attempt a terminal label defined before collection.
Fig.~\ref{fig:tasks} shows the six tasks. A rollout succeeds when the object ends in the instructed configuration after release, and each method is evaluated with 30 rollouts per task on matched initial configurations.
The \LM failures of each category share one mode: a small pose error blocks the insertion, a small orientation or contact mismatch prevents the placement in the slot or rack, or a small release or support deviation leaves the completed stack unstable.

\FACEifshown{tests}{}{%
\begin{table}[t]
  \centering
  \caption{\textbf{Predictions and their tests.} Rows P3 to P7 test the four predictions of Sec.~\ref{sec:analysis:pred}; P1 tests the audit on public data and P2 the label information, and all rows but P1 use our real-robot data. \ok{}: the measured result shows the predicted direction of change.}
  \label{tab:tests}\label{app:exp:tests}
  \vspace{-3mm}
  \small
  \setlength{\tabcolsep}{4pt}
  \begin{tabularx}{\linewidth}{l >{\raggedright\arraybackslash}X >{\raggedright\arraybackslash}p{0.27\linewidth} l c}
\toprule
\# & Prediction (source) & Test & Result & Observed \\
\midrule
P1 & Natural failures conform like successes (Sec.~\ref{sec:lastmile}) & $\cratio$: REASSEMBLE vs.\ robomimic & \res{prev.rea.sw95.all.gamma} vs.\ \res{prev.canmg.sw95.all.gamma} & \ok \\
P2 & Label information peaks at the boundary (Lem.~\ref{app:lem:info}) & Held-out logistic fit & $\beta{=}\res{fit.bnd.def.all.beta}{\pm}\res{fit.bnd.def.all.beta_pm}$; NLL \res{fit.bnd.def.all.nll} vs.\ \res{fit.bnd.def.all.nll0} & \ok \\
P3 & Scaffold contrast stays below task-critical separation (Prop.~\ref{prop:align}) & Native scaffold ratio, six tasks & $\hat\rho\le\res{diag.pc.mid.all.rho_max}$ & \ok \\
P4 & Off-scaffold failures break alignment and success (Rem.~\ref{rem:contam}) & Replace 0 to 50\% of failures & $\hat\rho$ \res{diag.r00.mid.all.rho}$\to$\res{diag.r50.mid.all.rho}; \res{con.face.r00.all.avg}$\to$\res{con.face.r50.all.avg}\% & \ok \\
P5 & Both gains matter (Prop.~\ref{prop:gain}) & $(2,0)$, $(0,1)$ vs.\ $(2,1)$ & $\Delta$ \ensuremath{-}\res{fam.face.p200m000.all.delta}, \ensuremath{-}\res{fam.face.p000m100.all.delta} & \ok \\
P6 & Guidance is inert without failures (Prop.~\ref{prop:gain}) & Degenerate outcome-CFG vs.\ Cosmos & $\Delta$ \ensuremath{+}\res{main.degcfg.def.all.gaincos} & \ok \\
P7 & Trajectory labels suffice (Prop.~\ref{prop:align}) & Trajectory vs.\ step-wise labels & \res{lab.face.traj.all.recov}\% of the gain & \ok \\
\bottomrule
\end{tabularx}%

\end{table}}

\subsection{Guidance Rules, Training Forms, and Data Budget}
\label{app:exp:rules}
\label{app:exp:sweep}

\begin{table}[t]
  \centering
  \caption{\textbf{Guidance rules as points of one family.} Every rule samples the same CALM checkpoints with $\hat\epsilon=(1{-}\lambda_+{+}\lambda_-)\epsilon_\fnull+\lambda_+\epsilon_+-\lambda_-\epsilon_-$; \res{fam.face.p200m100.all.n} rollouts per rule. $\Delta$: default minus row.}
  \label{tab:family}
  \vspace{-3mm}
  \small
  \setlength{\tabcolsep}{4pt}
  \begin{tabularx}{\linewidth}{>{\raggedright\arraybackslash}X c c c c c}
\toprule
Rule & $(\lambda_+,\lambda_-)$ & Null coef. & Prediction $\hat\epsilon$ & Succ.\ (\%) & $\Delta$ \\
\midrule
Null branch only & $(0,0)$ & $1$ & $\epsilon_\fnull$ & \res{fam.face.p000m000.all.avg} & \ensuremath{+}\res{fam.face.p000m000.all.delta} \\
Success branch only & $(1,0)$ & $0$ & $\epsilon_+$ & \res{fam.face.p100m000.all.avg} & \ensuremath{+}\res{fam.face.p100m000.all.delta} \\
Attraction-only & $(2,0)$ & $-1$ & $2\epsilon_+-\epsilon_\fnull$ & \res{fam.face.p200m000.all.avg} & \ensuremath{+}\res{fam.face.p200m000.all.delta} \\
Repulsion-only & $(0,1)$ & $2$ & $2\epsilon_\fnull-\epsilon_-$ & \res{fam.face.p000m100.all.avg} & \ensuremath{+}\res{fam.face.p000m100.all.delta} \\
Balanced & $(1,1)$ & $1$ & $\epsilon_\fnull+\epsilon_+-\epsilon_-$ & \res{fam.face.p100m100.all.avg} & \ensuremath{+}\res{fam.face.p100m100.all.delta} \\
\rowcolor{slGreen!10}
Default (two-branch, $w{=}1$) & $(2,1)$ & $0$ & $2\epsilon_+-\epsilon_-$ & \textbf{\res{fam.face.p200m100.all.avg}} & \emph{ref.} \\
Strong attraction & $(3,1)$ & $-1$ & $3\epsilon_+-\epsilon_\fnull-\epsilon_-$ & \res{fam.face.p300m100.all.avg} & \ensuremath{+}\res{fam.face.p300m100.all.delta} \\
Two-branch, $w{=}2$ & $(3,2)$ & $0$ & $3\epsilon_+-2\epsilon_-$ & \res{fam.face.p300m200.all.avg} & \ensuremath{+}\res{fam.face.p300m200.all.delta} \\
\bottomrule
\end{tabularx}%

\end{table}

\textbf{All rules lie on one family.}
The two-branch rule $(1{+}w)\epsilon_+-w\epsilon_-$ of prior work~\citep{ban2024understanding,liang2026dichotomous,zheng2026failing} is the null-free line $\lambda_-=w$: its $w{=}1$ case is the default $2\epsilon_+-\epsilon_-$, so the two share one measurement (\res{fam.face.nullfree.all.k}/\res{fam.face.nullfree.all.n}), and its $w{=}2$ case is $(3,2)$.
Attraction-only is the rule of optimality-token guidance~\citep{frans2025diffusion,intelligence2025pi}, repulsion-only that of negative guidance~\citep{ban2024understanding}, and the balanced rule the negation of composable diffusion~\citep{liu2022compositional}; evaluating all of them on one checkpoint compares the rules themselves, not the training pipelines of those methods.
The balanced rule $(1,1)$ reaches \res{fam.face.p100m100.all.avg}\%, strong attraction $(3,1)$ \res{fam.face.p300m100.all.avg}\%, and $(3,2)$ \res{fam.face.p300m200.all.avg}\%; all three stay well above every single-gain rule, so combining both gains matters more than the exact value of either weight.
The success branch alone, $(1,0)$, samples the default checkpoint without guidance and reaches \res{fam.face.p100m000.all.avg}\%, against \res{main.cosmos40.def.all.avg}\% for Cosmos Policy on the same 40 successes; attraction-only guidance then adds \res{fam.face.p200m000.all.gain10} points and the default a further \res{fam.face.p200m000.all.delta}.

\begin{table}[t]
  \centering
  \caption{\textbf{Full two-network reproduction.} Every row trains on the same 40S+10F per task and is evaluated on the same \res{main.face.def.all.n} initializations. Success (\%) with successes/rollouts.}
  \label{tab:dipole}
  \vspace{-3mm}
  \small
  \setlength{\tabcolsep}{4pt}
  \begin{tabularx}{\linewidth}{>{\raggedright\arraybackslash}X l c}
    \toprule
    Method & Trained networks & Succ.\ (\%) \\
    \midrule
    $\pi_{0.5}$ + DPO & one policy & \res{main.dpo.def.all.avg} (\res{main.dpo.def.all.k}/\res{main.dpo.def.all.n}) \\
    DIPOLE-style reproduction~\citep{liang2026dichotomous} & two policies and a critic & \res{main.dipole.def.all.avg} (\res{main.dipole.def.all.k}/\res{main.dipole.def.all.n}) \\
    Outcome classifier & one policy and a classifier & \res{main.clf.def.all.avg} (\res{main.clf.def.all.k}/\res{main.clf.def.all.n}) \\
    \rowcolor{slGreen!10}
    CALM & one policy & \textbf{\res{main.face.def.all.avg}} (\res{main.face.def.all.k}/\res{main.face.def.all.n}) \\
    \bottomrule
  \end{tabularx}
\end{table}
\textbf{A full two-network reproduction.}\label{app:exp:dipole}
Tab.~\ref{tab:family} evaluates the two-branch rule of DIPOLE~\citep{liang2026dichotomous} on the CALM checkpoint; Tab.~\ref{tab:dipole} also reproduces its training on the robot.
Two Cosmos Policy networks are trained for 40K steps each with the loss of the official code, the critic uses the backbone of the outcome classifier with the terminal outcome as return, $\beta$ keeps the DIPOLE default, and $\omega\in\{0.5,1,2\}$ is selected on five held-out initializations per task that are never used for evaluation.
The reproduction reaches \res{main.dipole.def.all.avg}\%, against \res{main.clf.def.all.avg}\% for the outcome classifier and \res{main.face.def.all.avg}\% for CALM; it trains two policy networks and a critic, about twice the compute of CALM.

\begin{table}[t]
  \setlength{\columnsep}{0.03\textwidth}
  \floatsetup{heightadjust=all, valign=t, floatrowsep=columnsep}
  \small
  \setlength{\tabcolsep}{2pt}%
  \EqualHeightPair{\begin{minipage}{0.505\textwidth}\begin{tabularx}{\linewidth}{*{5}{>{\centering\arraybackslash}X}}
\toprule
$\lambda_+$ & $\lambda_-$ & Null coef. & Successes & Succ.\ (\%) \\
\midrule
\multicolumn{5}{l}{$\lambda_+$ sweep at $\lambda_-{=}1$} \\
$1$ & $1$ & $1$ & \res{sweep.face.p100m100.all.k}/\res{sweep.face.p100m100.all.n} & \res{sweep.face.p100m100.all.avg} \\
$1.5$ & $1$ & $0.5$ & \res{sweep.face.p150m100.all.k}/\res{sweep.face.p150m100.all.n} & \res{sweep.face.p150m100.all.avg} \\
$2$ & $1$ & $0$ & \res{sweep.face.p200m100.all.k}/\res{sweep.face.p200m100.all.n} & \res{sweep.face.p200m100.all.avg} \\
$2.5$ & $1$ & $-0.5$ & \res{sweep.face.p250m100.all.k}/\res{sweep.face.p250m100.all.n} & \res{sweep.face.p250m100.all.avg} \\
$3$ & $1$ & $-1$ & \res{sweep.face.p300m100.all.k}/\res{sweep.face.p300m100.all.n} & \res{sweep.face.p300m100.all.avg} \\
$4$ & $1$ & $-2$ & \res{sweep.face.p400m100.all.k}/\res{sweep.face.p400m100.all.n} & \res{sweep.face.p400m100.all.avg} \\
$6$ & $1$ & $-4$ & \res{sweep.face.p600m100.all.k}/\res{sweep.face.p600m100.all.n} & \res{sweep.face.p600m100.all.avg} \\
\midrule
\multicolumn{5}{l}{$\lambda_-$ sweep at $\lambda_+{=}2$} \\
$2$ & $0.5$ & $-0.5$ & \res{sweep.face.p200m050.all.k}/\res{sweep.face.p200m050.all.n} & \res{sweep.face.p200m050.all.avg} \\
$2$ & $1$ & $0$ & \res{sweep.face.p200m100.all.k}/\res{sweep.face.p200m100.all.n} & \res{sweep.face.p200m100.all.avg} \\
$2$ & $1.5$ & $0.5$ & \res{sweep.face.p200m150.all.k}/\res{sweep.face.p200m150.all.n} & \res{sweep.face.p200m150.all.avg} \\
$2$ & $2$ & $1$ & \res{sweep.face.p200m200.all.k}/\res{sweep.face.p200m200.all.n} & \res{sweep.face.p200m200.all.avg} \\
$2$ & $2.5$ & $1.5$ & \res{sweep.face.p200m250.all.k}/\res{sweep.face.p200m250.all.n} & \res{sweep.face.p200m250.all.avg} \\
$2$ & $3$ & $2$ & \res{sweep.face.p200m300.all.k}/\res{sweep.face.p200m300.all.n} & \res{sweep.face.p200m300.all.avg} \\
$2$ & $4$ & $3$ & \res{sweep.face.p200m400.all.k}/\res{sweep.face.p200m400.all.n} & \res{sweep.face.p200m400.all.avg} \\
\bottomrule
\end{tabularx}%
\end{minipage}}{\begin{minipage}{0.465\textwidth}\begin{tabularx}{\linewidth}{>{\raggedright\arraybackslash}X c c}
\toprule
Variant & Successes & Succ.\ (\%) \\
\midrule
\multicolumn{3}{l}{\textbf{\texttt{[NULL]} in training}} \\
With \texttt{[NULL]} (default) & \res{abl.face.def.all.k}/\res{abl.face.def.all.n} & \textbf{\res{abl.face.def.all.avg}} \\
Without \texttt{[NULL]} & \res{abl.face.nonull.all.k}/\res{abl.face.nonull.all.n} & \res{abl.face.nonull.all.avg} \\
\midrule
\multicolumn{3}{l}{\textbf{Contrast form}} \\
Linear (default) & \res{abl.face.def.all.k}/\res{abl.face.def.all.n} & \textbf{\res{abl.face.def.all.avg}} \\
KL-regularized & \res{abl.face.kl.all.k}/\res{abl.face.kl.all.n} & \res{abl.face.kl.all.avg} \\
Hinge & \res{abl.face.hinge.all.k}/\res{abl.face.hinge.all.n} & \res{abl.face.hinge.all.avg} \\
Reverse KL & \res{abl.face.rkl.all.k}/\res{abl.face.rkl.all.n} & \res{abl.face.rkl.all.avg} \\
\bottomrule
\end{tabularx}%
\par\vspace{3mm}\begin{tabularx}{\linewidth}{>{\raggedright\arraybackslash}X c c}
\toprule
Method & $N{=}30$ & $N{=}50$ \\
\midrule
\multicolumn{3}{l}{\textbf{Baselines}\quad\emph{two-backbone means}} \\
Success-only & \res{bud.succonly.n30.all.avg} & \res{bud.succonly.n50.all.avg} \\
Mixed imitation & \res{bud.mix.n30.all.avg} & \res{bud.mix.n50.all.avg} \\
Trajectory preference & \res{bud.pref.n30.all.avg} & \res{bud.pref.n50.all.avg} \\
\rowcolor{slGreen!10}
\textbf{CALM} & \textbf{\res{bud.face.n30.all.avg}} & \textbf{\res{bud.face.n50.all.avg}} \\
\bottomrule
\end{tabularx}%
\end{minipage}}%
  \begin{floatrow}
    \ttabbox[0.505\textwidth]{%
      \caption{\textbf{Guidance sweep.} One weight varies around the default $(2,1)$ on the same checkpoints.}
      \label{tab:sweep}}{\usebox\EqLeftBox}
    \ttabbox[0.465\textwidth]{%
      \caption{\textbf{Training and contrast form (top); data budget (bottom).}}
      \label{tab:null-forms}}{\usebox\EqRightBox}
  \end{floatrow}
\end{table}

\textbf{Attraction limits itself; repulsion must stay moderate.}
In Tab.~\ref{tab:sweep}, even $\lambda_+={}$6 keeps \res{sweep.face.p600m100.all.avg}\%: a sample pushed across the boundary leaves the reach of $\lambda_+$. In contrast, $\lambda_-={}$4 falls to \res{sweep.face.p200m400.all.avg}\%, because the success residual shifts by $\lambda_-$ displacements and moves past the success mode (App.~\ref{app:gain}).

\textbf{The null token is a training device; the linear contrast works best.}
\label{app:exp:null}
Both \texttt{[NULL]} rows of Tab.~\ref{tab:null-forms} sample $2\epsilon_+-\epsilon_-$, whose null coefficient is zero, so they differ only in the classifier-free-guidance dropout of training~\citep{ho2022classifier}, and their gap of \res{abl.face.nonull.all.delta} points is within evaluation noise.
Hinge clips the contrast element-wise, and the two KL forms turn it into a scalar training penalty (App.~\ref{app:impl:baselines}); all three replace the linear contrast that Prop.~\ref{prop:gain} places along one direction, which Prop.~\ref{prop:align} ties to the task-critical correction at contact.

\textbf{Fewer trajectories suffice with CALM.}
\label{app:exp:budget}
The bottom block of Tab.~\ref{tab:null-forms} trains every method with $N$ trajectories per task and reports each baseline family as the mean of its two backbones.
With $N{=}30$, CALM reaches \res{bud.face.n30.all.avg}\%, above every baseline family trained with $N{=}50$ (at most \res{bud.pref.n50.all.avg}\%), and it leads every family at both budgets.
Small budgets cover the outcome boundary sparsely, and \LM failures add labels where label information peaks (App.~\ref{app:exp:diag}).

\begin{table}[t]
  \centering
  \caption{\textbf{Future-observation target.} Action-only routing (100/0) trains only the action target; all other settings as in Tab.~\ref{tab:hyper}. Success (\%) with successes/rollouts; $\Delta$: action only minus both targets.}
  \label{tab:wam}
  \vspace{-3mm}
  \small
  \setlength{\tabcolsep}{4pt}
  \begin{tabularx}{\linewidth}{>{\raggedright\arraybackslash}X c c c}
    \toprule
    Model and rule & Action + observation (70/30) & Action only (100/0) & $\Delta$ \\
    \midrule
    \rowcolor{slGreen!10}
    CALM, default $(2,1)$ & \textbf{\res{main.face.def.all.avg}} (\res{main.face.def.all.k}/\res{main.face.def.all.n}) & \res{abl.face.actonly.all.avg} (\res{abl.face.actonly.all.k}/\res{abl.face.actonly.all.n}) & \res{abl.face.actonly.all.drow} \\
    CALM, success branch $(1,0)$ & \res{fam.face.p100m000.all.avg} (\res{fam.face.p100m000.all.k}/\res{fam.face.p100m000.all.n}) & \res{abl.face.actonly10.all.avg} (\res{abl.face.actonly10.all.k}/\res{abl.face.actonly10.all.n}) & \res{abl.face.actonly10.all.drow} \\
    Cosmos Policy (50S) & \res{main.cosmos.def.all.avg} (\res{main.cosmos.def.all.k}/\res{main.cosmos.def.all.n}) & \res{abl.cosmos.actonly.all.avg} (\res{abl.cosmos.actonly.all.k}/\res{abl.cosmos.actonly.all.n}) & \res{abl.cosmos.actonly.all.drow} \\
    \bottomrule
  \end{tabularx}
\end{table}
\textbf{The future-observation target.}\label{app:exp:wam}
With every training sample routed to the action target, CALM reaches \res{abl.face.actonly.all.avg}\% against \res{main.face.def.all.avg}\% with both targets (Tab.~\ref{tab:wam}), and its success branch $(1,0)$ \res{abl.face.actonly10.all.avg}\% against \res{fam.face.p100m000.all.avg}\%; success-only Cosmos Policy reaches \res{abl.cosmos.actonly.all.avg}\% against \res{main.cosmos.def.all.avg}\%.
Action-only CALM reaches \res{abl.face.actonly.all.avg}\% against \res{main.best.def.all.avg}\% for the strongest standard baseline, \res{main.best.def.all.name}, and \res{abl.cosmos.actonly.all.avg}\% for action-only Cosmos Policy.
Each pair shares data, backbone, training budget, and evaluation initializations, so each difference isolates the future-observation target of the world action model.

\subsection{Contamination and the Audit Gate}
\label{app:exp:contam}

\begin{table}[t]
  \centering
  \caption{\textbf{Contamination, full.} $\hat\rho$ and $\cos$ in the covariance metric, averaged over tasks; $d_{\mathrm{traj}}$ and within-tolerance share over the \res{con.face.r00.all.n} executions of each row; $+$\,gate: CALM on the gated pool.}
  \label{tab:contam-full}
  \vspace{-3mm}
  \small
  \setlength{\tabcolsep}{4pt}
  \begin{tabularx}{\linewidth}{>{\centering\arraybackslash}X c c c c c c}
\toprule
Replaced & $\hat\rho$ & $\cos$ & Median $d_{\mathrm{traj}}$ & Within tol.\ (\%) & CALM (\%) & $+$\,gate (\%) \\
\midrule
\rowcolor{slGreen!10}
\res{con.face.r00.all.nrep}/60 (\res{con.face.r00.all.prep}\%) & \res{diag.r00.mid.all.rho} & \res{diag.r00.mid.all.cos} & \res{con.face.r00.all.dtraj} & \res{con.face.r00.all.intol} & \res{con.face.r00.all.avg} & \res{gate.face.r00.all.avg} \\
\res{con.face.r10.all.nrep}/60 (\res{con.face.r10.all.prep}\%) & \res{diag.r10.mid.all.rho} & \res{diag.r10.mid.all.cos} & \res{con.face.r10.all.dtraj} & \res{con.face.r10.all.intol} & \res{con.face.r10.all.avg} & \res{gate.face.r10.all.avg} \\
\res{con.face.r25.all.nrep}/60 (\res{con.face.r25.all.prep}\%) & \res{diag.r25.mid.all.rho} & \res{diag.r25.mid.all.cos} & \res{con.face.r25.all.dtraj} & \res{con.face.r25.all.intol} & \res{con.face.r25.all.avg} & \res{gate.face.r25.all.avg} \\
\res{con.face.r50.all.nrep}/60 (\res{con.face.r50.all.prep}\%) & \res{diag.r50.mid.all.rho} & \res{diag.r50.mid.all.cos} & \res{con.face.r50.all.dtraj} & \res{con.face.r50.all.intol} & \res{con.face.r50.all.avg} & \res{gate.face.r50.all.avg} \\
\midrule
\multicolumn{7}{l}{\footnotesize Success-only Cosmos: median $d_{\mathrm{traj}}$ \res{con.cosmos.def.all.dtraj}, \res{con.cosmos.def.all.intol}\% of steps within tolerance.} \\
\multicolumn{7}{l}{\footnotesize The optional gate keeps \res{gate.stat.def.all.keep_nat}\% of natural failures and rejects \res{gate.stat.def.all.rej_off}\% of constructed executions.} \\
\bottomrule
\end{tabularx}%

\end{table}

\textbf{Contaminated models move toward success-only behavior.}
On the robot (Tab.~\ref{tab:contam-full}), the median distance of executed trajectories to the scaffold grows from \res{con.face.r00.all.dtraj} to \res{con.face.r50.all.dtraj}, and the share of pre-retract steps within tolerance falls from \res{con.face.r00.all.intol}\% to \res{con.face.r50.all.intol}\%.
Both approach the values of success-only Cosmos Policy (\res{con.cosmos.def.all.dtraj} and \res{con.cosmos.def.all.intol}\%), so contamination reduces the correction that clean failures provide. On the clean pool, \res{con.face.r00.all.etc}\% of the contrast energy of the learned field lies on task-critical blocks and \res{con.face.r00.all.esc}\% on scaffold blocks, with the token masks of App.~\ref{app:impl:diag}.
The optional gate keeps only failures that pass the \LM test of Sec.~\ref{sec:lastmile:audit}; it reads training trajectories and labels only, before training, and the last column of Tab.~\ref{tab:contam-full} trains CALM on the gated pool.

\subsection{Latent Diagnostics}
\label{app:exp:diag}

\begin{table}[t]
  \setlength{\columnsep}{0.03\textwidth}
  \floatsetup{heightadjust=all, valign=t, floatrowsep=columnsep}
  \small
  \setlength{\tabcolsep}{3pt}
  \EqualHeightPair{\begin{minipage}{0.47\textwidth}%
    \begin{tabularx}{\linewidth}{>{\raggedright\arraybackslash}X c c c c}
      \toprule
      Task & Cov.\ gap & Sep.\ (SD) & $\hat\rho$ & Angle ($^\circ$) \\
      \midrule
      Tube & \res{diag.pc.mid.tube.covgap} & \res{diag.pc.mid.tube.sep} & \res{diag.pc.mid.tube.rho} & \res{diag.pc.mid.tube.angle} \\
      Peg & \res{diag.pc.mid.peg.covgap} & \res{diag.pc.mid.peg.sep} & \res{diag.pc.mid.peg.rho} & \res{diag.pc.mid.peg.angle} \\
      Card & \res{diag.pc.mid.card.covgap} & \res{diag.pc.mid.card.sep} & \res{diag.pc.mid.card.rho} & \res{diag.pc.mid.card.angle} \\
      Cup-H & \res{diag.pc.mid.cuph.covgap} & \res{diag.pc.mid.cuph.sep} & \res{diag.pc.mid.cuph.rho} & \res{diag.pc.mid.cuph.angle} \\
      Block & \res{diag.pc.mid.blks.covgap} & \res{diag.pc.mid.blks.sep} & \res{diag.pc.mid.blks.rho} & \res{diag.pc.mid.blks.angle} \\
      Cup-S & \res{diag.pc.mid.cups.covgap} & \res{diag.pc.mid.cups.sep} & \res{diag.pc.mid.cups.rho} & \res{diag.pc.mid.cups.angle} \\
      \bottomrule
    \end{tabularx}\end{minipage}}{\begin{minipage}{0.5\textwidth}\begin{tabularx}{\linewidth}{>{\raggedright\arraybackslash}X c c c}
\toprule
\multicolumn{4}{l}{\textbf{Fitted local reference}} \\
Noise band & Low & Mid & High \\
\midrule
Relative score error & \res{fit.ref.low.all.err} & \res{fit.ref.mid.all.err} & \res{fit.ref.high.all.err} \\
Score/residual angle ($^\circ$) & \res{fit.ref.low.all.angle} & \res{fit.ref.mid.all.angle} & \res{fit.ref.high.all.angle} \\
\midrule
\multicolumn{4}{l}{\textbf{Outcome boundary}} \\
Distance bin & Near & Mid & Far \\
\midrule
Median $|d_b|$ & \res{fit.bnd.near.all.db} & \res{fit.bnd.mid.all.db} & \res{fit.bnd.far.all.db} \\
Outcome variance (norm.) & \res{fit.bnd.near.all.var} & \res{fit.bnd.mid.all.var} & \res{fit.bnd.far.all.var} \\
\midrule
\multicolumn{4}{l}{$\beta=\res{fit.bnd.def.all.beta}\pm\res{fit.bnd.def.all.beta_pm}$; NLL \res{fit.bnd.def.all.nll} vs.\ \res{fit.bnd.def.all.nll0} (intercept only)} \\
\bottomrule
\end{tabularx}%
\end{minipage}}%
  \begin{floatrow}
    \ttabbox[0.47\textwidth]{%
      \caption{\textbf{Latent diagnostics on the real-robot tasks.} Default model per task, native coordinates, low-to-mid noise.}
      \label{tab:diag-task}}{\usebox\EqLeftBox}
    \ttabbox[0.5\textwidth]{%
      \caption{\textbf{Score fit and outcome boundary.} Local reference fitted on the calibration split; five-fold held-out logistic fit on $d_b$.}
      \label{tab:score-fit}}{\usebox\EqRightBox}
  \end{floatrow}
\end{table}

\textbf{Alignment holds on every task.}
On the learned field of each default model, the native scaffold ratio stays between \res{diag.pc.mid.all.rho_min} and \res{diag.pc.mid.all.rho_max}, and the learned contrast lies within \res{diag.pc.mid.all.angle_min}$^\circ$ to \res{diag.pc.mid.all.angle_max}$^\circ$ of the task-critical residual (Tab.~\ref{tab:diag-task}).
By Remark~\ref{app:rem:diag}, each measured angle combines the scaffold ratio with the deviation $\hat e$ of the learned task-critical block from the reference direction, which includes the estimation error of the learned field and the error of the fitted reference; this explains why it exceeds the exact-field value $\arctan\hat\rho$ by several degrees on every task, and all angles stay below $45^\circ$.
The outcome separation of \res{diag.pc.mid.card.sep} to \res{diag.pc.mid.peg.sep} local SDs keeps the residual means apart, and the success/failure covariance gap stays at or below \res{diag.pc.mid.card.covgap}, as the local model of Prop.~\ref{prop:align} requires.
Card Slotting, the hardest task for every method in Tab.~\ref{tab:main}, has the largest ratio and the largest angle.

\textbf{The local model fits late steps.}
The local reference, fitted on the calibration split and distinct from the learned field, agrees with the learned field on held-out queries with relative error \res{fit.ref.low.all.err} and \res{fit.ref.mid.all.err} at low and mid noise and \res{fit.ref.high.all.err} at high noise (Tab.~\ref{tab:score-fit}).
Its angle to the residual grows accordingly, from \res{fit.ref.low.all.angle}$^\circ$ to \res{fit.ref.high.all.angle}$^\circ$, so the local analysis describes the low-noise steps that set the final action.

\textbf{Label information peaks at the boundary.}
The held-out boundary fit gives a slope $\beta={}$\res{fit.bnd.def.all.beta}${}\pm{}$\res{fit.bnd.def.all.beta_pm} and a negative log-likelihood of \res{fit.bnd.def.all.nll}, against \res{fit.bnd.def.all.nll0} for the intercept-only model, and the outcome variance is largest in the bin nearest the boundary (Tab.~\ref{tab:score-fit}), where \LM failures sit (App.~\ref{app:info}).

\FACEifshown{latency}{}{%
\subsection{Inference Cost}
\label{app:exp:latency}

\begin{table}[t]
  \centering
  \caption{\textbf{Inference cost per action call.} One open-loop action call runs 5 EDM steps; mean $\pm$ SD. The default needs only the success and failure branches, so the three-branch time is an upper bound.}
  \label{tab:latency}
  \vspace{-3mm}
  \small
  \setlength{\tabcolsep}{4pt}
  \begin{tabularx}{\linewidth}{>{\raggedright\arraybackslash}X c c c c}
\toprule
\multicolumn{5}{l}{\textbf{Per-call time}\quad\emph{BF16, $H{=}10$, one action call of 5 EDM steps; \res{lat.proto.def.all.ncalls} calls after \res{lat.proto.def.all.nwarm} warm-ups}} \\
GPU & \multicolumn{2}{c}{Cosmos, one branch (ms)} & \multicolumn{2}{c}{CALM, three branches batched (ms)} \\
\midrule
RTX 4090 & \multicolumn{2}{c}{\res{lat.one.g4090.h10.ms}\,$\pm$\,\res{lat.one.g4090.h10.sd}} & \multicolumn{2}{c}{\res{lat.three.g4090.h10.ms}\,$\pm$\,\res{lat.three.g4090.h10.sd}} \\
RTX 5090 & \multicolumn{2}{c}{\res{lat.one.g5090.h10.ms}\,$\pm$\,\res{lat.one.g5090.h10.sd}} & \multicolumn{2}{c}{\res{lat.three.g5090.h10.ms}\,$\pm$\,\res{lat.three.g5090.h10.sd}} \\
\midrule
\multicolumn{5}{l}{\footnotesize Frame to command (RTX 4090): \res{lat.f2c.g4090.h10.ms}\,$\pm$\,\res{lat.f2c.g4090.h10.sd} ms, including capture \res{lat.cap.g4090.h10.ms}\,$\pm$\,\res{lat.cap.g4090.h10.sd} ms and decoding \res{lat.dec.g4090.h10.ms}\,$\pm$\,\res{lat.dec.g4090.h10.sd} ms.} \\
\bottomrule
\end{tabularx}%

\end{table}

\textbf{CALM runs in real time on consumer GPUs.}
CALM batches its branches into one forward pass at each of the 5 EDM steps (Tab.~\ref{tab:latency}), so three branches add about a third to the single-branch cost on both GPUs, within \res{lat.three.g4090.h10.mem}\,GB of memory.
For $H$ from 5 to 20, horizon-matched checkpoints take \res{lat.three.g4090.h05.ms} to \res{lat.three.g4090.h20.ms}\,ms per call and succeed in \res{lat.succ.g4090.h20.k} to \res{lat.succ.g4090.h10.k} of \res{lat.succ.g4090.h10.n} matched rollouts.}

\FloatBarrier

\section{Extended Related Work}\label{app:related}

\noindent\textbf{Guidance theory.}
Guidance rests on conditional-score identities~\citep{song2021score,dhariwal2021diffusion} and extends to products and ratios of scores~\citep{du2023reduce}, and a negative condition that overlaps the positive one also removes their shared content~\citep{armandpour2023reimagine}. Theory describes what guidance samples~\citep{chidambaram2024does,wu2024theoretical,li2025towards,bradley2024classifier,lehmanpavasovic2026overshoot}.
Our analysis adds a condition specific to outcome labels: the scaffold ratio states when the contrast, which does not depend on the class prior~\citep{saerens2002adjusting} and whose task-critical block is Fisher's discriminant~\citep{fisher1936use}, points at the task-critical correction of a failed trial.

\noindent\textbf{Imperfect data, reinforcement learning, and preferences.}
Imperfect demonstrations are weighted, ranked, or filtered~\citep{wu2019imitation,zhang2021confidence,brown2019extrapolating,hejna2025robot,agia2025cupid,chen2025curating}, negative demonstrations mark what to avoid~\citep{grollman2011donut,kalinowska2021ergodic}, and interventions supply corrective labels~\citep{ross2011reduction,kelly2019hg,mandlekar2020human,luo2024rlif}.
Reinforcement learning fine-tunes diffusion and flow policies online~\citep{ren2024diffusion,zhang2025reinflow,mcallister2026flow,luo2025precise} or guides them offline with learned values, advantages, or preferences~\citep{peng2019advantage,wang2023diffusion,hansenestruch2023idql,lu2023contrastive,zhao2026pave,wallace2024diffusion,hejna2024contrastive,chen2025fdpp}. A single outcome advantage also penalizes the correct early actions of a failed rollout~\citep{zhou2026temporal}; the \LM contrast leaves them intact.

\noindent\textbf{Failure data.}
Vision-language models and runtime monitors detect and explain failures~\citep{liu2023reflect,duan2025aha,agia2024unpacking}, yet barely separate success from failure at millimeter scale~\citep{sudhakar2026robot,navasardyan2026failbench}. Public corpora release labeled failures~\citep{sliwowski2025reassemble,khazatsky2024droid,ofori2026reboot,mandlekar2021matters}; failures made by perturbing successes~\citep{duan2025aha} are not evidence for our audit.

\end{document}